%% file: main_arxiv.tex
\documentclass[10pt,twocolumn,letterpaper]{article}

\usepackage[pagenumbers]{cvpr}

\input{preamble}
\usepackage{booktabs}
\usepackage{multirow}
\usepackage{xspace}
\usepackage{microtype}
\usepackage{placeins}
\usepackage{tcolorbox}

\definecolor{cvprblue}{rgb}{0.21,0.49,0.74}
\usepackage[pagebackref,breaklinks,colorlinks,allcolors=cvprblue]{hyperref}

\usepackage{fancyhdr}
\makeatletter
\fancypagestyle{firstpage}{%
  \fancyhf{}%
  \lhead{\includegraphics[height=20pt]{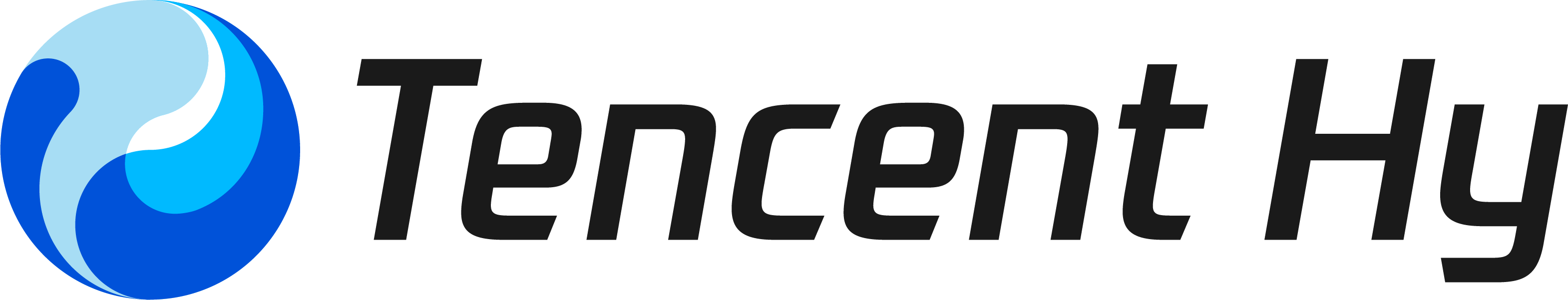}}%
  \cfoot{\thepage}%
  \renewcommand{\headrulewidth}{1pt}%
  \renewcommand{\headrule}{{\color[HTML]{4D4D4D}%
    \hrule\@height\headrulewidth\@width\headwidth\vskip-\headrulewidth}}%
}
\makeatother

\newcommand{\revnew}[1]{#1}
\newcommand{\revmark}{}

\title{MeasureTwin: Diagnosing the Knowing--Doing Gap of Multimodal LLMs\\in Scientific Figure Measurement}

\author{
Wanhao Liu$^{1,2}$ \quad
Jue Wang$^{1}$ \quad
Weida Wang$^{3}$ \quad
Bo Liang$^{1}$ \quad
Zonglin Yang$^{4}$ \quad
Zhaoxu Wu$^{5}$ \\
Wanli Ouyang$^{2}$ \quad
Guohua Wang$^{1}$ \quad
Zhichao Hu$^{1}$ \quad
Yuqiang Li$^{2}$ \quad
Maxm Pan$^{1}$ \\[0.6em]
{\normalsize
$^{1}$Tencent Hunyuan \quad
$^{2}$Shanghai Artificial Intelligence Laboratory \quad
$^{3}$Fudan University} \\
{\normalsize
$^{4}$Nanyang Technological University \quad
$^{5}$Peking University}
}

\begin{document}
\maketitle

\input{sec/0_abstract}
\thispagestyle{firstpage}
\input{sec/1_intro}
\input{sec/2_related}
\input{sec/3_benchmark_rev1117}
\input{sec/4_experiments_rev1117}
\input{sec/5_discussion_rev1117}

{
    \small
    \bibliographystyle{ieeenat_fullname}
    \bibliography{main_arxiv}
}

\clearpage
\setcounter{section}{0}
\setcounter{table}{0}
\setcounter{figure}{0}
\setcounter{equation}{0}
\renewcommand{\thesection}{S\arabic{section}}
\renewcommand{\thetable}{S\arabic{table}}
\renewcommand{\thefigure}{S\arabic{figure}}
\renewcommand{\theequation}{S\arabic{equation}}
\renewcommand{\theHsection}{S\arabic{section}}
\renewcommand{\theHtable}{S\arabic{table}}
\renewcommand{\theHfigure}{S\arabic{figure}}
\renewcommand{\theHequation}{S\arabic{equation}}

\renewcommand{\topfraction}{0.92}
\renewcommand{\bottomfraction}{0.85}
\renewcommand{\textfraction}{0.06}
\renewcommand{\floatpagefraction}{0.80}
\renewcommand{\dbltopfraction}{0.92}
\renewcommand{\dblfloatpagefraction}{0.80}
\setcounter{topnumber}{4}
\setcounter{bottomnumber}{3}
\setcounter{totalnumber}{6}
\setcounter{dbltopnumber}{3}
\setlength{\textfloatsep}{12pt plus 2pt minus 3pt}
\setlength{\dbltextfloatsep}{12pt plus 2pt minus 3pt}
\clubpenalty=10000
\widowpenalty=10000

\maketitlesupplementary

\section{Dataset Composition and Domains}
\label{sec:s1-taxonomy}

MeasureTwin comprises $1{,}863$ questions in total: $1{,}245$ scored figure-measurement items ($286$ on real open-access published figures and $959$ on controlled rendered figures) alongside $618$ diagnostic probes excluded from the headline benchmark score ($483$ staged-chain reasoning probes across interpretation, application, and end-to-end decision stages, $86$ caption-conflict probes, and $49$ image-free domain-rule and tool-semantics checks).
As shown in Figure~\ref{fig:composition}a of the main paper, the benchmark is organized along two complementary axes summarized in \cref{tab:stats,tab:supp-31-tasks}:
\begin{enumerate}
\item \textbf{Measurement operations (\cref{tab:stats}; $4$ operations, $23$ reading constructions):}
  \emph{Contour} ($232$ scored items: contact-point, tilted-baseline, through-water, and through-oil angles),
  \emph{Spacing} ($282$ items: calibrated fringe period, reciprocal-space radius, semi-logarithmic ladder interpolation, and space--time slope),
  \emph{Peak} ($432$ items: peak position, baseline-referenced height and width, isotope separation, derivative zero crossing, charge-reference shift, target-peak selection, and chromatographic resolution), and
  \emph{Curve} ($299$ items: curve extremum and endpoint, offset-yield intersection, extrapolated thermal onset, Nyquist-arc intercept, linear band-edge extrapolation, half-maximum and plateau, Arrhenius log-slope, and median survival time).
\item \textbf{Chemistry and materials divisions (\cref{tab:supp-31-tasks}; $6$ divisions, $24$ scientific figure types):}
  The $1{,}245$ scored items provide broad coverage across physical chemistry ($132$ items), surface and colloid chemistry ($232$), crystal chemistry ($268$), materials and polymer science ($373$), analytical chemistry ($112$), and chemical biology ($128$), matching the $24$ scientific figure types in Figure~\ref{fig:composition}a of the main paper.
\end{enumerate}

\paragraph{\revnew{Mapping to dataset category IDs.}}
\revnew{\Cref{tab:supp-category-map} gives the full mapping from the $31$ dataset category IDs to the $24$ scientific figure types, four measurement operations, $23$ reading constructions, and six divisions.}

\paragraph{Condition-switch pairs within the rendered partition.}
Within the $959$ rendered scored items (alongside $286$ one-to-one matched twins and $173$ extended and chain-measurement items), $500$ figures form $250$ matched condition-switch pairs across $25$ documented measurement scenarios (\cref{tab:supp-25-switches}; main Sec.~\ref{sec:switch}).
Under a balanced matched-pair design, every scenario contributes $20$ paired rendered items (equal standard and switched counterparts) across two complementary cue regimes: $130$ \emph{purely visual} pairs (\textrm{S01--S13}; $260$ items evaluated in main Tab.~\ref{tab:unmarked-notool}), where boundary-condition shifts must be recognized directly from the image, and $120$ \emph{figure-annotated} pairs (\textrm{S14--S25}; $240$ items evaluated in \cref{tab:contrast}), where modified axis scales, units, scan directions, polarity labels, or instrumental corrections are indicated on the plot.
We analyze both regimes together with a controlled physical-condition specification ablation in \cref{sec:s5-unmarked}.

\input{tab/stats}
\input{tab/supp_31_tasks}
\input{tab/supp_25_switches}
\input{tab/supp_category_map}

\section{Curation, Synthesis, and Tolerances}
\label{sec:s2-generators}

\input{supp_sec/s2_curation}
\input{supp_sec/s2_forward}

\input{supp_sec/s2_tolerance}

\section{Pixel Degradation and Ablations}
\label{sec:s3-degradation}

\input{supp_sec/s3_degradation}

\section{MCP Pixel Tools and Reference}
\label{sec:s4-tools}

\input{supp_sec/s4_tools}

\section{Additional Results and Expert Study}
\label{sec:s5-results}

\subsection{Overall, Rule Checks, and Staged Chains}
\Cref{tab:supp-micro} compares the main paper's equal-weight $\mathrm{Overall}$ composite against the item-weighted micro-average over all $1{,}245$ scored items, confirming near-identical rankings across all $11$ MLLMs (Spearman $\rho = 0.99$, with identical ordering across the top five and bottom four models).

\input{tab/supp_micro_overall}

\paragraph{Prerequisite rule-inventory census ($49$ checks).}
Unlike image items that require multi-instance sampling over visual variation, our image-free knowledge checks verify deterministic physical definitions, boundary conditions, formulas, and pixel-tool specifications (main Secs.~\ref{sec:diagnostics} and~\ref{sec:exp-when}).
\Cref{tab:supp-kcheck-overview} details this $49$-item rule census ($14$ core definition and procedure checks across all four operations, $25$ boundary-rule checks mapped one-to-one to all $25$ switch scenarios \textrm{S01--S25}, and $10$ MCP tool-semantics checks covering all nine primitives and multi-call composition), graded deterministically by exact structured-JSON match against the canonical answer key across three independent runs ($147$ trials per model; $1{,}617$ total judgments).
On the single-run benchmark protocol (Run~1), every one of the $11$ MLLMs scores $49/49$ ($100.0\%$); across all three runs, eight models remain at $147/147$ ($100.0\%$) and the 11-model mean is $99.2\%$ ($94.6\%$--$98.6\%$ for the remaining three due to isolated single-run formatting or timeout glitches), confirming that rule recall is not the bottleneck.

\input{tab/supp_kcheck_overview}

\paragraph{Four-stage chains and decision-margin masking.}
\Cref{tab:supp-kcheck-chains} reports all four stages across the $161$ diagnostic reasoning chains (main Sec.~\ref{sec:diagnostics}).
Supplying the ground-truth reading in Stage~2 yields $96.9\%$--$100.0\%$ interpretation accuracy ($99.6\%$ mean) and supplying the ground-truth interpretation in Stage~3 yields $97.5\%$--$100.0\%$ decision accuracy ($99.4\%$ mean), whereas Stage~1 visual measurement drops to $35.4\%$--$73.8\%$ item score ($14.9\%$--$58.4\%$ strict all-target pass).
Although pooled end-to-end ($\mathrm{E2E}$) accuracy reaches $80.0\%$ ($68.9\%$--$92.5\%$), stratifying by decision margin reveals why coarse downstream choices mask large reading errors: on wetting chains where the true contact angle sits far from the binary threshold ($\ge 20^\circ$), even $10^\circ$--$15^\circ$ errors preserve the decision ($94.7\%$ 11-model $\mathrm{E2E}$), whereas $\mathrm{E2E}$ falls monotonically to $78.1\%$ at intermediate margins ($10^\circ$--$20^\circ$) and $65.0\%$ near the threshold ($<10^\circ$).
On tight-tolerance crystal phase identification, where no wide binary cushion exists ($\pm 3\%$--$7\%$ spacing discrimination), Stage~1 is $11.5\%$ while Stage~2 and Stage~3 remain $100.0\%$, causing $\mathrm{E2E}$ to collapse to $46.1\%$ ($70.0\%$ for GPT-6~Astra, $43.3\%$ for Claude Opus~5.5, and $50.0\%$ for GPT-5.6~Sol) and underscoring why direct quantitative reading rather than coarse end-to-end QA is essential for metrological evaluation.

\input{tab/supp_kcheck_chains}

\subsection{Visual, Textual, and Annotated Cues}
\label{sec:s5-unmarked}

\input{supp_sec/s5_tool_switch}

\input{supp_sec/s5_traj_1124}

\subsection{Lattice Priors on 174 HRTEM Figures}
\label{sec:s5-hrtem}

Main Sec.~\ref{sec:exp-prior} illustrates textbook-constant recall using eight extended nanocrystals sampled continuously over $[0.18, 0.40]\,\mathrm{nm}$ rather than from discrete crystal lookup cards ($d = 0.216,\allowbreak 0.252,\allowbreak 0.258,\allowbreak 0.266,\allowbreak 0.271,\allowbreak 0.284,\allowbreak 0.309,\allowbreak 0.390\,\mathrm{nm}$; Case~2 in main Fig.~\ref{fig:cases}).
While none of these eight values coincides within $\pm 3\%$ with standard $\mathrm{Cu/Pt/Au/Ag\,(111)}$ or graphite $(002)$ reference cards, under the contiguous interval indicator of main Sec.~\ref{sec:exp-prior} ($d \in [0.20, 0.24]\,\mathrm{nm}$ or $0.335\,\mathrm{nm} \pm 3\%$) seven of the eight probes ($0.252$--$0.390\,\mathrm{nm}$) lie strictly \emph{out-of-band} ($3/77 = 3.9\%$ direct-reading accuracy, with $41/77 = 53.2\%$ of predictions pulled into the textbook intervals) whereas one ($0.216\,\mathrm{nm}$) falls inside $[0.20, 0.24]\,\mathrm{nm}$ ($2/11 = 18.2\%$ accuracy, $9/11$ in-band).
To test this mechanism across the entire benchmark under a uniform model cohort, \cref{tab:supp-hrtem-priors} evaluates all $8$ MLLMs with complete direct-reading and tool runs across all $174$ HRTEM micrographs in MeasureTwin: $68$ real published micrographs, their $68$ one-to-one matched twins, and $38$ controlled nanocrystal micrographs ($30$ Stage-1 chain items plus the $8$ extended probes, classifying $0.216\,\mathrm{nm}$ into the $14$ in-band items and the other $7$ into the $24$ out-of-band items).
Across all $174$ micrographs ($62$ in-band, $112$ out-of-band), $95\%$ cluster-bootstrap confidence intervals ($B=2{,}000$) resample standalone figures within each partition and preserve the $68$ real--twin pairs together ($106$ independent clusters in total) for the combined $174$-figure row.

\input{tab/supp_hrtem_priors}

Under direct visual reading across these $8$ MLLMs, accuracy is more than twice as high when the true crystal spacing falls inside the familiar textbook intervals: $64.7\%$ versus $28.6\%$ on the $68$ real micrographs ($\Delta_{\mathrm{band}} = +36.1$ points, $95\%$ CI $[+21.1, +51.0]$), $60.7\%$ versus $28.2\%$ on the $68$ matched twins ($+32.5$, CI $[+20.0, +44.9]$), and $51.6\%$ versus $24.2\%$ across all $174$ micrographs ($+27.3$, pair-preserving cluster $95\%$ CI $[+15.0, +38.4]$; pooling all $11$ direct-reading MLLMs gives virtually identical values of $52.2\%$ vs.\ $24.5\%$ and $36.1\%$ prior pull).
Meanwhile, $34.7\%$ of direct-reading predictions on the $112$ out-of-band micrographs ($52.6\%$ on controlled nanocrystals) land inside those narrow textbook intervals.
Enabling the MCP pixel-tool suite across the exact same $8$ MLLMs shifts behavior from constant recall to pixel fringe measurement, cutting out-of-band textbook-band attraction nearly threefold ($34.7\% \to 12.8\%$) and eliminating the statistically significant textbook-band advantage across every partition ($\Delta_{\mathrm{band}} = +5.2$ with $95\%$ CI $[-0.8, +11.0]$ across all $174$ micrographs, spanning zero in all four rows).
On clean twins, out-of-band accuracy rises from $28.2\%$ to $48.9\%$ ($28.1\% \to 70.8\%$ across the four frontier proprietary models, narrowing their band gap to $75.0\%$ vs.\ $70.8\%$).
On noisy real micrographs, however, replacing fortunate constant recall with manual fringe picking lowers in-band accuracy from $64.7\%$ down to $30.5\%$ while out-of-band accuracy shifts from $28.6\%$ to $19.2\%$, directly accounting across all $68$ real micrographs for the opposite real-versus-twin tool effects noted in main Sec.~\ref{sec:exp-prior}.

\raggedbottom
\subsection{Repeatability and Reproducibility}
\label{sec:s5-runs}

\input{supp_sec/s5_runs}

\subsection{Tool Breakdown and Expert Evaluation}
\label{sec:s5-experts}

\input{tab/supp_tool_breakdown}

\paragraph{Complete standalone partition and completion breakdown.}
Main Tab.~\ref{tab:tool_budget} evaluates autonomous tool use across all $1{,}167$ standalone benchmark questions: $286$ real published figures and $881$ standalone rendered figures (comprising the $286$ one-to-one matched twins, $500$ condition-switch items, and $95$ extended rendered items; the remaining $78$ scored items in main Tab.~\ref{tab:all} are standalone Stage-1 chain measurements for HRTEM, HPLC, and gel chains, whereas wetting chains link Stage~1 directly to existing scored contact-angle figures without duplicating scored items).
While main Tab.~\ref{tab:tool_budget} highlights paired real ($286$) and matched-twin ($286$) scores alongside the equal-weight standalone composite $\mathrm{Ovr.} = \tfrac{1}{2}(\mathrm{Acc}_{\mathrm{real}} + \mathrm{Acc}_{\mathrm{rend}})$, \cref{tab:supp-tool-breakdown} provides the full $881$-item rendered partition scores, the matched $1{,}167$-item direct-reading baseline underlying $\Delta$, and completion-conditioned accuracy ($\mathrm{Ans.\ Ovr.}$) restricted to items answered within the $40$-round ($900$\,s) budget.
On the $286$ real figures, tool impact depends on agentic control: frontier models with $100\%$ completion change modestly (GPT-6~Astra $67.6\% \to 68.4\%$, Claude Opus~5.5 $65.0\% \to 68.8\%$; GPT-5.6~Sol's minor $63.2\% \to 60.4\%$ shift reflects the real-HRTEM prior effect in \cref{sec:s5-hrtem}, while improving across the remaining operations) and Gemini~4~Argon rises by $+8.0$ points ($58.4\% \to 66.4\%$) to reach the same $66\%$--$69\%$ real-figure plateau.
Trajectory logs also explain the negative overall $\Delta$ values in \cref{tab:supp-tool-breakdown} via two distinct failure modes:
(i)~\emph{interaction-budget exhaustion} for Qwen3.8~Max ($86\%$ answered, $13.1\%$ timeouts) and open-weight Hy4 ($42\%$ answered, $32.8\%$ round-cap exhaustion, $24.0\%$ timeouts), whose unanswered items score zero on raw totals whereas accuracy on their answered subsets ($\mathrm{Ans.\ Ovr.}$) is $69.9\%$ and $62.5\%$, respectively; and
(ii)~\emph{coordinate mis-scaling and geometric mis-composition} in lightweight GLM-5.3~Flash, which remains at $29.6\%$ even on answered items because its calls frequently pass normalized ($0$--$1000$) coordinates outside image bounds ($3.4\%$ tool-call error rate, highest among all evaluated models), mis-index axis ticks in two-point calibration, or report the angle between a fitted circle's radius and the baseline rather than the perpendicular tangent, overriding its coarser direct visual estimates.

\paragraph{Doubled-budget ($2\times$: $80$ rounds, $1{,}800$\,s) control diagnostic.}
To test whether the $40$-round ($900$\,s) interaction budget constrains performance, two complementary observations rule out budget tightness as the primary bottleneck.
First, GPT-6~Astra, Claude Opus~5.5, and GPT-5.6~Sol already achieve $100.0\%$ completion with zero timeouts or round-cap hits ($99.1\%$ for Gemini~4~Argon), yet still remain at $60.4\%$--$68.8\%$ on real figures and suffer $-7.7$ to $-23.1$-point drops on visual condition switches ($-21.5$ for GPT-6~Astra and $-23.1$ for GPT-5.6~Sol; \cref{tab:supp-s52-tools}).
Second, for open-weight Hy4 (lowest standard completion at $42.3\%$, leaving $673$ of $1{,}167$ standalone items unanswered), we re-evaluated all $673$ unanswered items under a doubled budget of $80$ rounds and $1{,}800$\,s per item while retaining its completed standard-budget runs.
Doubling the budget raises Hy4's overall completion from $42.3\%$ to $64.1\%$ ($748/1{,}167$) and lifts raw $\mathrm{Ovr.}$ from $26.3\%$ to $38.5\%$ ($26.2\% \to 37.1\%$ real, $26.4\% \to 40.0\%$ rendered), yet $419$ standalone items ($35.9\%$) still spiral past $80$ rounds or $1{,}800$\,s without terminating ($79/97$ items also continue looping on the stated-procedure contact-angle subset).
Extra budget thus improves completion and overall scores while still leaving substantial non-terminating tool loops; combined with the $100\%$-completing frontier models above, this indicates that visual condition recognition, procedure selection, and agentic loop control rather than the $40$-round cap govern current MLLM performance.

\paragraph{Human domain-expert benchmark protocol.}
To establish an empirical domain-expert reference under the exact same tool interface provided to the models (main Sec.~\ref{sec:protocol} and main Tab.~\ref{tab:tool_budget}), three independent PhD researchers specializing in chemistry and materials characterization (none of whom participated in dataset curation, de-annotation, or reference-value verification) evaluated a stratified subset of real published figures and their matched rendered twins sampled across all four measurement operations (Contour, Spacing, Peak, and Curve), all of whom routinely perform quantitative figure analysis in their doctoral research.
Each expert worked independently in blind sessions, viewing the identical de-annotated benchmark images, task prompts, and structured output specifications without access to reference values, source publications, or hidden generative states, and interacted strictly through the nine MCP pixel-space primitives specified in \cref{sec:s4-tools}.
Predictions were graded by the identical deterministic tolerance rules of \cref{sec:s2-tolerance}.

\paragraph{Ethics and participant consent.}
All participating experts provided informed consent before the evaluation sessions.
Only anonymous technical measurements and tool-call counts were recorded; no personally identifying or sensitive information was collected.
No institutional ethics review was sought because the evaluation was limited to routine technical measurements of open-access published scientific figures and their rendered twins by professional researchers, with only anonymous task-performance data recorded.

\input{tab/supp_expert}

\paragraph{Expert step efficiency and accuracy vs.\ agentic MLLMs.}
Across the sampled items, the three PhD domain experts complete measurements concisely in an average of $6$--$7$ primitive tool calls per question, typically inspecting image dimensions or coordinate grids, zooming into the target feature and scale bar or axis ticks, applying two-point calibration or edge-snapped local geometry, and visually verifying the rendered overlay before submitting.
This concise workflow directly motivated setting our MLLM agentic ceiling roughly six times higher ($40$ interaction rounds and $900$\,s per item) so multi-panel exploration and iterative zoom refinement are never truncated prematurely.
On accuracy (\cref{tab:supp-expert}), domain experts achieve $92.4\%$ on real published figures and $97.5\%$ on matched rendered twins, indicating that the de-annotated items are solvable under the shared tolerances and that the nine MCP primitives suffice for accurate measurement.
The residual error on exact-geometry twins aligns directly with the intrinsic precision of the pixel-tool chain itself: on exact rendered contact-angle contours, sub-pixel edge snapping reaches $95.4\%$ within tolerance (\cref{tab:supp-s4-sensitivity}) and the automated image-picked scripted reference reaches $98.6\%$ (\cref{sec:s4-oracle}).
We therefore treat $92.4\%$ as a single-pass human reference rather than a theoretical upper bound.

By contrast, across all $1{,}167$ standalone questions (main Tab.~\ref{tab:tool_budget} and \cref{tab:supp-tool-breakdown}), MLLMs exhibit sharply divergent tool policies (reported as median calls when tools are invoked) and remain substantially below the expert reference on real figures: GPT-6~Astra invokes tools selectively ($48\%$ of items, median $3$ calls when invoked, $100\%$ completion, $68.4\%$ real) and Claude Opus~5.5 matches expert step economy ($97\%$ use, median $6$ calls, $100\%$ completion, $68.8\%$ real), whereas Gemini~4~Argon invests heavy multi-crop verification (median $26$ calls, lifting matched-twin accuracy to $92.6\%$ near the $97.5\%$ expert twin reference, full rendered accuracy to $94.1\%$, and equal-weight $\mathrm{Ovr.}$ by $+18.6$ to $80.3\%$, yet still reaching only $66.4\%$ on real figures, $26.0$ points below the expert real reference).
Although the single-pass expert reference ($92.4\%$ real, $97.5\%$ twin in an average of $6$--$7$ calls) is measured on a sampled subset rather than the full $1{,}167$-item partition, because experts reach this reference with the exact same primitives and far fewer calls while models already approach expert accuracy on clean twins ($92.6\%$ vs.\ $97.5\%$) yet even the top three models trail by $23.6$--$26.0$ points on real figures ($66.4\%$--$68.8\%$), current limitations do not stem from missing geometric primitives or tight interaction budgets; together with the condition-switch and physical-condition specification results (\cref{sec:s5-unmarked}), this points to recognizing visual boundary conditions and selecting the appropriate domain procedure on real experimental figures as the main bottleneck.

\input{supp_sec/s6_training}

\section{Limitations and Future Directions}
\label{sec:s7-discussion}

\emph{Dataset scale and expert-curation cost.} Because every real benchmark item requires open-access CC~BY licensing, cross-checked source-data consistency, clean unoccluded target regions (retaining $286$ figures from $17{,}936$ extracted figures after rejecting $93.3\%$ of $4{,}273$ measurement candidates), independent verification by domain experts, and paired physical forward-model twinning, MeasureTwin prioritizes metrological ground-truth precision and analytical auditability ($1{,}863$ questions, including $286$ curated real figures) over web-scraped volume. While our cluster-bootstrap confidence intervals confirm clear statistical power to separate model capabilities and failure mechanisms, scaling semi-automated source-data pairing to larger multi-thousand-figure collections across broader STEM disciplines (\eg physics, earth sciences, and engineering) is an important direction for future work.

\emph{Modality scope.} MeasureTwin focuses on quantitative measurement from single static two-dimensional characterization figures; extending paired real--twin diagnostics to volumetric imaging (\eg three-dimensional tomography), time-resolved video microscopy, and multi-figure cross-referencing remains a valuable next step.

\emph{Simulation scope.} While rendered twins preserve model rankings ($\rho = 0.91$), isolate procedural errors under exact geometry, and can supply verifiable training signals (\cref{sec:s6-training}), mathematical forward models cannot capture every coupled sample-preparation or optical artifact of experimental photography; we therefore anchor real-world capability claims directly on curated real figures.

\emph{Attribution scope.} Analytical trap matching provides candidate procedural attributions across tasks and is corroborated directly via coordinate-level tool trajectories across contour (sessile-drop local tangent vs.\ whole-circle fit; \cref{sec:s4-oracle}), spectroscopic peak (FTIR $\mathrm{CO_2}$-residue vs.\ sample-band localization; \cref{sec:s5-traj}), and mechanical curve (re-zeroed vs.\ origin-anchored offset construction; \cref{sec:s5-traj}) measurements; extending trajectory-level behavioral verification to the remaining condition-switch scenarios, as well as systematically sweeping synthetic lattice periods decoupled from scale-bar labels across broader crystal systems, are natural extensions.

\end{document}

%% file: preamble.tex
\usepackage{cuted} 

\usepackage{currfile} 

\usepackage{caption} 
\usepackage{colortbl}
\definecolor{tabhead}{HTML}{F2F4F7}
\definecolor{tabovr}{HTML}{F6F8FB}
\definecolor{tabbest}{HTML}{DCE8F7}
\definecolor{tabsec}{HTML}{EDF3FB}
\definecolor{tabdrop}{HTML}{B42318}



%% file: sec/0_abstract.tex
\begin{abstract}
Reading quantitative values from scientific figures is fundamental to experimental analysis in the natural sciences and a key capability when applying multimodal large language models (MLLMs) to research.
While human researchers adapt how they read a figure to its experimental conditions, current models often falter on real figures, and existing benchmarks mostly judge only whether the final answer is right or wrong, obscuring where a measurement breaks down.
To fill this gap, we introduce \textbf{MeasureTwin}, a fine-grained diagnostic benchmark of 1,863 questions, comprising 1,245 scored figure-measurement items and 618 diagnostic probes for rule knowledge, staged reasoning and caption priors.
Across 24 scientific figure types in chemistry and materials science, the scored items span four common measurement operations, namely contour, spacing, peak and curve readings.
Real figures from open-access papers are paired one-to-one with rendered twins of exactly known geometry, so the reading implied by each candidate procedure can be computed and tool actions audited against the exact geometry, while condition-switch pairs test whether models adapt their procedure when routine assumptions no longer hold.
Evaluations on frontier proprietary and open-weight MLLMs, including tool-calling agents, show that the evaluated models achieve 46--68\% accuracy on real figures.
Although every model answers questions about the measurement rules accurately, models frequently miss visual boundary conditions where the usual procedure ceases to apply, revealing a systematic knowing--doing gap between recalling domain rules and applying them with precise visual localization.
MeasureTwin provides a diagnostic basis for visually grounded scientific measurement in MLLMs.
\end{abstract}

%% file: sec/1_intro.tex
\section{Introduction}
\label{sec:intro}

\begin{figure*}[t]
\centering
\includegraphics[width=\textwidth]{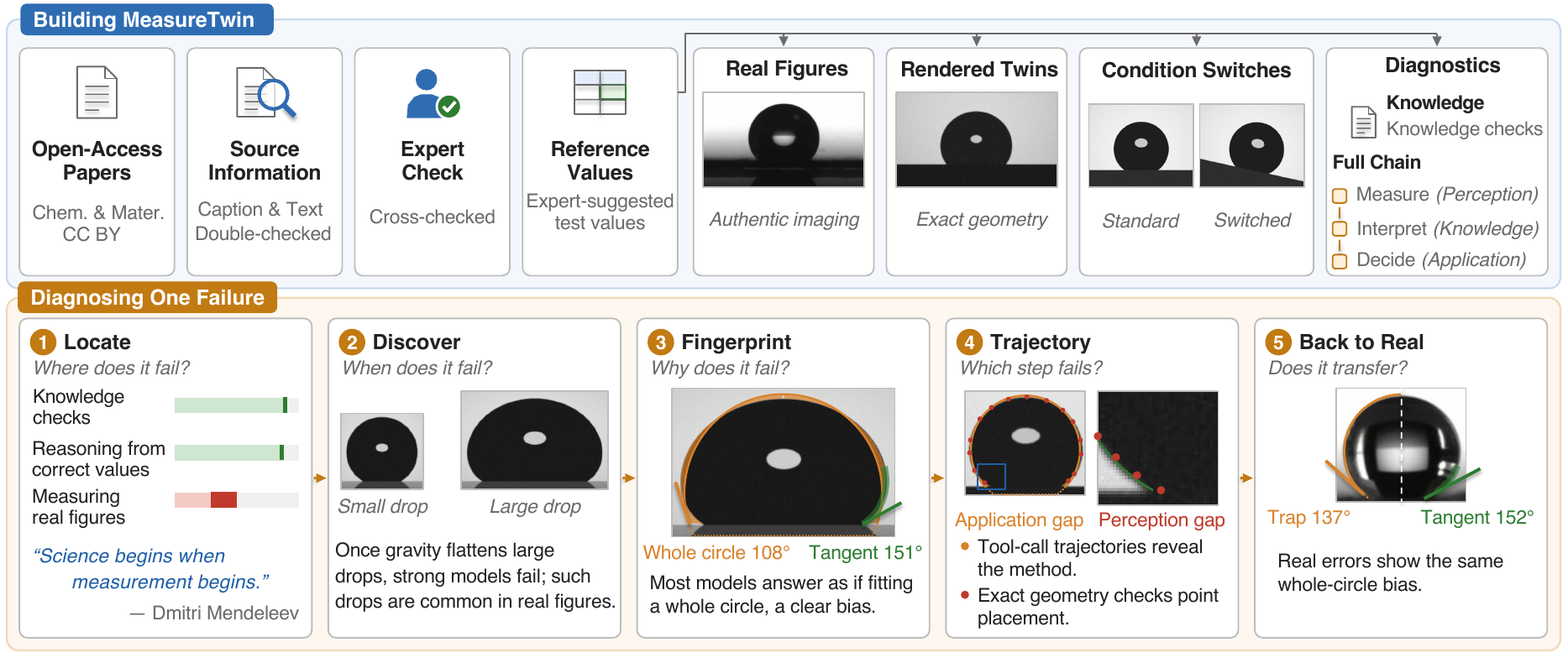}
\caption{\textbf{Overview of MeasureTwin.}
\emph{Top:} pairing real open-access figures with exact-geometry twins, condition-switch pairs, and staged diagnostics.
\emph{Bottom:} five-step contact-angle diagnosis separating application and perception gaps.}
\label{fig:teaser}
\end{figure*}

\emph{``Science begins when they begin to measure; exact science is inconceivable without measure,''} wrote Mendeleev~\cite{mendeleev1876}.
Chemistry and materials science still speak through numbers read from figures: a water contact angle above $150^\circ$ identifies a superhydrophobic coating, a periodic fringe spacing identifies a crystal phase, a yield strength decides whether an alloy meets its specification, and a dominant absorption peak assigns a chemical bond.
A misread number becomes a wrong conclusion and propagates into downstream work.
Multimodal large language models (MLLMs) are increasingly used to read such figures, for data extraction, literature mining and laboratory assistance~\cite{macbench,labopbench,see,matcurvs,moosechem,thermocells}.

Existing benchmarks show that MLLMs struggle with fine-grained measurement~\cite{macbench,visonlyqa,blind,mmvp2024,measurebench}, yet they primarily evaluate final-answer accuracy.
The same wrong reading can arise from distinct causes: the model may misperceive the image, lack domain knowledge, or misapply familiar textbook knowledge—retaining a routine procedure where its assumptions no longer hold, or recalling a typical value instead of measuring.
Aggregate accuracy cannot tell them apart.
MeasureTwin systematically disentangles these failure modes, exposing a pervasive knowing--doing gap~\cite{potemkin,greedyagents2025,moosechem2} in visual measurement.

Real figures alone show that a model fails, not why: with unknown pixel geometry and co-varying imaging factors, neither wrong-procedure readings nor tool precision can be computed, whereas purely synthetic plots drift from real scientific figures~\cite{charxiv,measurebench}.
Inspired by Virtual KITTI~\cite{virtualkitti}, MeasureTwin anchors controlled synthesis in real data (\cref{fig:teaser}, top): expert-verified open-access figures are paired with exact-geometry \emph{twins}, \emph{condition-switch pairs} grounded in documented pitfalls alter one condition so the routine procedure yields a computable wrong value, and diagnostic probes test rule knowledge, staged reasoning and caption priors.

\Cref{fig:teaser} (bottom) traces one diagnosis on contact angles, defined by the tangent at the three-phase contact point~\cite{huhtamaki2018} rather than a whole-drop circle fit valid only under negligible gravity~\cite{degennes2004}.
Models pass knowledge checks yet measure real drops poorly (step~1); on a gravity-flattened twin, exact geometry separates the whole-circle shortcut ($108^\circ$) from the true tangent ($151^\circ$; steps~2--3).
Tool logs separate two barriers (step~4): models fit the whole outline by default despite knowing the tangent rule (\emph{knowledge application gap}), and given the local procedure still place points off the true contour (\emph{visual perception gap}).
Real photos lack exact contours to isolate this misapplied assumption or audit point placement; back on real flattened drops (step~5), readings still underestimate, matching the whole-circle error.

Using MeasureTwin across the 24 scientific figure types systematically reveals three findings.
\emph{(i)~Models possess domain knowledge, yet fail to apply it properly to scientific figures.}
Every model passes the knowledge checks, yet real-figure accuracy reaches only $67.6\%$ for GPT-6~Astra, $65.0\%$ for Claude Opus~5.5, and $46.3$--$63.2\%$ for the remaining nine models.
To test flexible application on scientific images, domain experts designed 500 condition-switch questions (250 pairs) contrasting a default setting where the routine method holds against a switched setting where it breaks down: when the boundary condition must be recognized visually, GPT-6~Astra drops by $21.5$ points ($95.4\%$ to $73.8\%$) and Opus~5.5 by $11.5$ points ($91.5\%$ to $80.0\%$), revealing a clear deficit in adapting known rules to visual evidence.
\emph{(ii)~Expectations displace visual evidence.}
Reversing the wettability claim in a figure caption while keeping the image unchanged pulls GPT-5.6~Sol's readings by $30.6^\circ$ toward the false claim ($-21.7$ accuracy points) and induces significant claim-aligned drift in ten models (only Opus~5.5 shows no significant shift), while non-standard crystal spacings are pulled toward familiar textbook constants.
\emph{(iii)~Two-stage tool auditing separates wrong measurement procedures from imprecise spatial localization.}
We provide elementary pixel tools to separate choosing a wrong method from imprecise localization: given basic tools alone, models still apply an incorrect measurement procedure; when further given the step-by-step procedure, models target the right region yet lack fine spatial precision to localize structural boundaries until aided by edge snapping.
Our contributions:
\begin{itemize}
\item \textbf{A real-and-simulated benchmark for scientific figure measurement.} We build MeasureTwin, comprising 1,863 questions (1,245 scored items and 618 diagnostics) across 24 scientific figure types, four measurement operations and 23 reading constructions, providing a shared basis for real-figure evaluation and controlled error analysis.
\item \textbf{A multi-faceted, tool-verifiable diagnostic framework.} Combining knowledge checks, staged chains, condition switches and caption-conflict probes with elementary pixel tools and exact twin geometry, MeasureTwin isolates rule knowledge, reasoning and prior bias, and verifies autonomous procedure choice and boundary localization.
\item \textbf{Systematic evaluation exposing the knowing--doing gap and prior bias.} Evaluating 11 proprietary and open-weight MLLMs reveals that models possess domain knowledge yet fail to adapt flexibly to visual boundary conditions, allow textual claims and textbook priors to override objective visual evidence, and exhibit separable method-selection and spatial-localization errors.
\end{itemize}

%% file: sec/2_related.tex
\section{Related Work}
\label{sec:related}

\paragraph{Scientific image and measurement benchmarks.}
Prior benchmarks evaluate MLLMs across chemistry and materials figures~\cite{macbench,matcha,omnimatbench,matvqa}, general charts and scientific plots~\cite{scifibench2024,charxiv,matcurvs,plotchain,paperunplot}, microscopy and laboratory workflows~\cite{spur,microvqa,labbench,labopbench,polyreal,see}, geometric perception~\cite{visonlyqa,blind,mmvp2024,blink2024}, and gauge reading~\cite{measurebench}.
Because they evaluate final answers or unpaired synthetic sets, they cannot tell why a reading fails; anchored in real figures like Virtual KITTI~\cite{virtualkitti}, MeasureTwin pairs each real figure with an exact-geometry twin so wrong-procedure readings are computable on every item.

\paragraph{Priors, knowing--doing gaps, and visual tools.}
Models often favor language priors or false caption claims over visual evidence~\cite{vqacp2018,vlindbench2024,hallusionbench2024,pixelsvspriors2025,vlmsbiased2025,scifigbench}; we expose numerical measurement priors that usually coincide with real-sample labels via atypical truth values and conflicting captions.
Unlike controlled synthetic variants~\cite{clevr,superclevr,spatial457,dynamath}, text-replacement probes~\cite{prism,lostinperception}, or abstract rule-binding tests~\cite{potemkin,metacog2024,greedyagents2025,moosechem3,stembind}, we test recognizing \emph{when} domain procedures apply~\cite{krathwohl2002} on scientific figures, and audit visual tool calls~\cite{vipergpt2023,vstar2024,sketchpad,thinkingimages,visualtoolbench,illusion} against exact twin geometry.

%% file: sec/3_benchmark_rev1117.tex
\section{MeasureTwin}
\label{sec:benchmark}

\begin{figure*}[t]
\centering
\includegraphics[width=\textwidth]{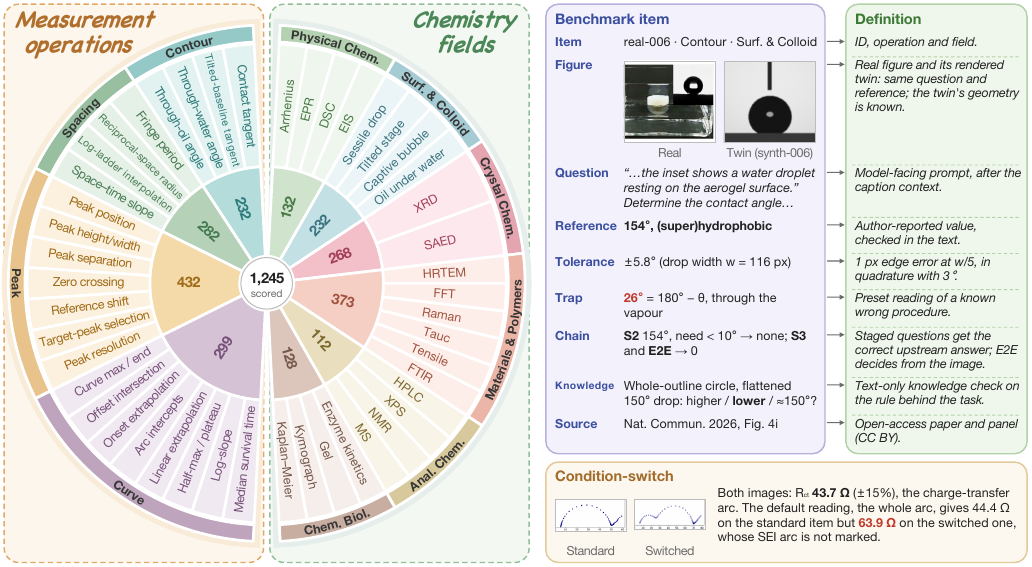}
\caption{\textbf{Composition of MeasureTwin.}
\emph{(a)~Left:} the 1,245 scored items by measurement operation and chemistry field.
\emph{(b)~Right:} format, example and field definitions of a benchmark item, with a condition-switch pair.}
\label{fig:composition}
\end{figure*}

MeasureTwin evaluates quantitative reading of scientific figures and attributes errors to the underlying measurement steps.
It comprises 1,245 scored image questions (286 on real published figures and 959 on controlled rendered figures) alongside 618 diagnostic probes excluded from the headline benchmark score (\cref{fig:composition}; full breakdown in Supp.~\ref{sec:s1-taxonomy}).

\subsection{Real figures and their twins}
\label{sec:twins}

\paragraph{Real figures.}
We collected 17,936 figures from 2,249 open-access (CC~BY) research articles and screened 4,273 measurement candidates down to 286 figures from 260 papers ($93.3\%$ rejection; \cref{fig:composition}b, top) through a strict filtering pipeline as follows:
(i)~preferentially selecting figures accompanied by author-deposited raw source data in supplementary files;
(ii)~cross-checked numerical consistency between the figure caption and the main text or deposited source data;
(iii)~independent verification of every reference value and reading convention by domain experts;
(iv)~unobstructed, high-clarity measurement boundaries, fringes or curves; and
(v)~clean removal of printed numerical annotations away from the measured pixels, leaving target regions unaltered.

\paragraph{Twins.}
Each real figure $i$ is paired one-to-one with a rendered \emph{twin} posing the identical question on the same target quantity and reference value (\cref{fig:composition}b).
For each characterization family $k$, twin synthesis decouples physical or geometric state $z_i = F_k(\phi_i)$ from rendering $I_i^{\mathrm{twin}} = R_k(z_i;\psi_i)$, with exact reference quantity $y_i = M_k(z_i)$ derived directly from $z_i$: axisymmetric Young--Laplace numerical integration~\cite{huhtamaki2018} for resting droplets, parameterized diffraction profiles, reciprocal-space rings and calibrated lattice fringes for XRD, SAED and HRTEM, and source-derived mechanical and electrochemical response curves.
All generative models and parameter ranges were validated with domain experts.
Building on real-figure failure patterns and expert guidance, we further synthesize controlled extended items for scientific figures.
Because $z_i$ is stored exactly, scored items also carry analytical \emph{trap values}—the exact readings produced by documented wrong procedures (\eg measuring a droplet angle through the vapor phase, as shown in \cref{fig:composition}b, or reading a thermal peak maximum instead of its extrapolated onset).

\subsection{Condition-switch pairs}
\label{sec:switch}

To further verify flexible application of domain knowledge, we examine boundary conditions in scientific measurement—testing whether models apply the right measurement rule when its physical assumptions hold and adapt when they break down.
We render 500 figures forming 250 \emph{condition-switch pairs} across 25 switch scenarios, grounded in documented measurement pitfalls~\cite{dropsnake2006,lbadsa2010,astmd638,makula2018,holzwarth2011,vivier2022} and vetted with domain experts (\cref{fig:composition}; full list in Supp.~\ref{sec:s1-taxonomy}).
Within each pair, both figures share the exact same prompt and underlying target value: the \emph{standard} item satisfies routine assumptions, whereas the \emph{switched} item introduces one physical boundary change so that blindly applying the routine formula yields a computable wrong \emph{default reading} separated from ground truth by at least two tolerances.
As illustrated by the electrochemical impedance pair at the bottom of \cref{fig:composition}b, both Nyquist plots share the identical charge-transfer resistance ($R_{\mathrm{ct}} = 43.7\,\Omega$).
On the standard plot containing a single semicircle, reading the total arc span recovers the answer ($44.4\,\Omega$); on the switched plot, an additional high-frequency surface-film (SEI) semicircle precedes the charge-transfer arc, so a model that applies domain knowledge flexibly isolates the second semicircle ($43.7\,\Omega$), whereas mechanical whole-arc reading lands directly on the computable trap ($63.9\,\Omega$).

\subsection{Diagnostic probes}
\label{sec:diagnostics}

Three unscored probe families isolate and diagnose the causes of model errors:
\emph{Staged reasoning chains} (161 four-stage chains across wetting selection, phase identification, chromatographic suitability and gel screening) query measurement, interpretation given the \emph{correct} reading, decision given the \emph{correct} interpretation, and end-to-end decision from the image in separate sessions.
\emph{Knowledge checks} use image-free text questions to test whether models master the definitions, applicable boundary conditions, core measurement procedures, formulas and tool semantics underlying every task.
\emph{Caption-conflict probes} (86 items) hold the image, reference and tolerance fixed while reversing only the caption context to observe how model responses shift.

\subsection{Operations, tolerances and diagnostic metrics}
\label{sec:scoring}

Questions are organized along two axes (\cref{fig:composition}a; full mapping to dataset category IDs in Supp.~\ref{sec:s1-taxonomy}): four measurement operations spanning 23 reading constructions—\emph{Contour} (angles and tangents along phase boundaries),
\emph{Spacing} (calibrated periodicities, radii and slopes),
\emph{Peak} (positions, splittings and baseline-referenced heights or widths in 1-D spectra), and
\emph{Curve} (extrapolated onsets, offset intersections, intercepts and plateaus on plotted curves)—and six chemistry fields comprising 24 scientific figure types (encompassing characterization techniques, measurement configurations and derived representations).
Each answer field is scored within a physically motivated tolerance (\eg one pixel of edge shift at $w/5$ plus $3^\circ$ reading allowance for contact angles; Supp.~\ref{sec:s2-generators}), and question accuracy $a(x)\in[0,1]$ is the fraction of correct fields.
Let $Q_{\mathrm{real}}$ ($|Q_{\mathrm{real}}|{=}286$) and $Q_{\mathrm{rend}}$ ($|Q_{\mathrm{rend}}|{=}959$) denote the scored real and rendered question sets; we report each partition's mean accuracy alongside their equal-weight benchmark composite (item-weighted micro-averages in Supp.~\ref{sec:s5-results}):
\begin{equation}
\label{eq:overall_metric}
\begin{aligned}
\mathrm{Acc}_S &= \tfrac{1}{|Q_S|}\textstyle\sum_{x\in Q_S} a(x)\ \ (S\in\{\mathrm{real},\mathrm{rend}\}), \\
\mathrm{Overall} &= \tfrac{1}{2}\bigl(\mathrm{Acc}_{\mathrm{real}}+\mathrm{Acc}_{\mathrm{rend}}\bigr).
\end{aligned}
\end{equation}

\paragraph{Diagnostic metrics.}
Following paired control-group and robustness formulations~\cite{hallusionbench2024,dynamath,spatial457}, for condition-switch pairs $p\in P$ with standard item $s_p$, switched item $w_p$, binary correctness $c(\cdot)\in\{0,1\}$, and $d(w_p)\in\{0,1\}$ indicating agreement with the unadapted default reading within tolerance, we define joint pair accuracy, conditional switch failure rate, and default-reading rate:
\begin{equation}
\label{eq:switch_metrics}
\begin{aligned}
\mathrm{Acc}_{\mathrm{pair}} &= \tfrac{1}{|P|}\textstyle\sum_{p\in P} c(s_p)\,c(w_p),\quad
\mathrm{Def} = \tfrac{1}{|P|}\textstyle\sum_{p\in P} d(w_p), \\
\mathrm{Flip} &= \frac{\sum_{p\in P} c(s_p)\bigl(1-c(w_p)\bigr)}{\sum_{p\in P} c(s_p)}.
\end{aligned}
\end{equation}
Over the one-to-one real--twin pairs $R=\{(r_i,t_i)\}$, and over the set $D^*$ of scored caption-probe items with observed readings $(\hat{y}_j,\tilde{y}_j)$ under the original and conflicting captions and nonzero claim direction $\sigma_j\in\{-1,+1\}$ ($+1$ when the altered caption claims a larger value, $-1$ smaller; neutral middle items in odd-count trend panels have $\sigma_j{=}0$), we define the twin gap and signed caption shift:
\begin{equation}
\label{eq:twin_caption_metrics}
\begin{aligned}
\Delta_{\mathrm{twin}} &= \mathrm{Acc}_{\mathrm{twin}}-\mathrm{Acc}_{\mathrm{real}}=\tfrac{1}{|R|}\textstyle\sum_{(r,t)\in R}\bigl(a(t)-a(r)\bigr), \\
\mathrm{Shift} &= \tfrac{1}{|D^*|}\textstyle\sum_{j\in D^*}\sigma_j(\tilde{y}_j-\hat{y}_j).
\end{aligned}
\end{equation}
All metrics carry 95\% bootstrap confidence intervals clustered by figure, pair or chain.

\subsection{Models and tool-augmented protocol}
\label{sec:protocol}

We evaluate seven proprietary MLLMs (GPT-6~Astra~\cite{openai2026gpt6astra}, Claude Opus~5.5~\cite{anthropic2026opus55}, GPT-5.6~Sol~\cite{openai2026gpt56}, Qwen3.8~Max~\cite{qwen2026qwen38max}, Gemini~4~Argon~\cite{google2026gemini4argon}, GPT-5.2~\cite{openai2025gpt52}, Claude Sonnet~5~\cite{anthropic2026sonnet5}) and four open-weight MLLMs (Hy4~\cite{tencent2026hy4}, Kimi~K3.1~Pro~\cite{moonshot2026kimik31pro,kimi2026k3}, Qwen3.8~Flash~\cite{qwen2026design}, GLM-5.3~Flash~\cite{zai2026glm53flash,glm5team2026glm5vibecodingagentic}).
Every question is evaluated in an independent session.
To audit how models measure, our \emph{tool} condition decomposes domain image-analysis workflows (\eg ImageJ, DropSnake and scientific plot digitizers) into elementary pixel-space primitives exposed via the Model Context Protocol (MCP), covering viewport inspection and coordinate overlays, two-point axis calibration, geometric primitives (distances, angles, least-squares circles), and sub-pixel edge snapping (complete specifications in Supp.~\ref{sec:s4-tools}).
Models must compose elementary calls step by step to build each measurement construction.
Although domain experts typically finish using the same tools in $6$--$7$ steps, we grant models a generous budget of $40$ interaction rounds ($900$\,s) per test item so that multi-panel inspection and iterative zoom refinement are not prematurely truncated.
In the \emph{procedure} condition, the prompt additionally states the applicable measurement steps, while our deterministic scripted reference likewise invokes only these MCP primitives.

%% file: sec/4_experiments_rev1117.tex
\section{Results and Discussion}
\label{sec:experiments}

\input{tab/all_results_rev1117}

\begin{figure*}[t]
\centering
\includegraphics[width=\textwidth]{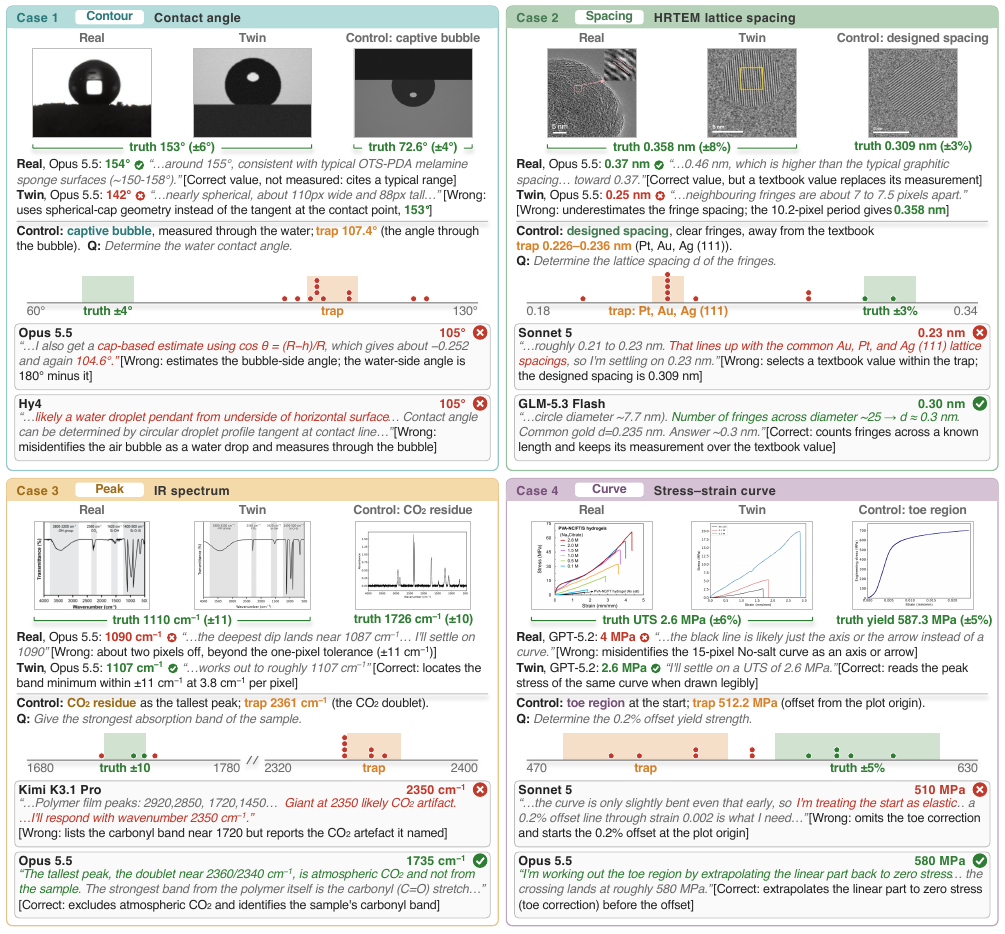}
\caption{\textbf{Diagnostic case studies across the four measurement operations.}
Each case pairs a real figure, its exact-geometry twin, and a controlled switch or non-textbook item, plotting the 11 models' answers (green within tolerance, red outside) against truth and trap values.}
\label{fig:cases}
\end{figure*}

\subsection{Measurement is the weak link}
\label{sec:exp-overall}

\paragraph{Real figures remain challenging.}
Even the strongest frontier MLLMs—GPT-6~Astra ($67.6\%$), Claude Opus~5.5 ($65.0\%$), and GPT-5.6~Sol ($63.2\%$)—leave roughly a third of the 286 real figures unsolved, while the remaining eight models span $46.3$--$58.4\%$ (\cref{tab:all}).
Across the 959 controlled rendered questions (matched twins, condition-switch pairs, extended tasks and chain measurement stages), accuracy reaches $83.5\%$ for GPT-6~Astra and $77.6\%$ for Opus~5.5, yielding equal-weight $\mathrm{Overall}$ scores of $47.2$--$75.5\%$ across the 11 models; ten of the eleven models score lower on real figures than on rendered ones (only GLM-5.3~Flash is flat at $47.8\%$ vs.\ $46.5\%$).
Spacing tasks (\eg calibrating periodic fringes against a scale bar) are the hardest real-figure operation ($38.5$--$51.0\%$), whereas clean rendered Peak and Curve plots approach saturation for top models.

\input{tab/degradation_rev1117}

\subsection{Validating twins and simulated noise}
\label{sec:exp-twins}

\paragraph{Rankings transfer across the real--twin gap.}
Across the 286 one-to-one pairs (572 figures), model rankings on real figures and twins agree closely (Spearman $\rho = 0.91$ across all 11 models).
Difficulty, however, is systematically lower on twins: GPT-6~Astra rises from $67.6\%$ on real figures to $78.6\%$ on twins ($\Delta_{\mathrm{twin}} = +11.0$), Opus~5.5 from $65.0\%$ to $73.4\%$ ($+8.3$), and GPT-5.6~Sol from $63.2\%$ to $71.3\%$ ($+8.0$), with a positive $\Delta_{\mathrm{twin}}$ for ten models averaging $+8.1$ points.
We therefore base claims about real-world reading capability on real-figure accuracy: matched twins serve as controlled diagnostic counterfactuals rather than difficulty proxies, while $\mathrm{Overall}$ balances real-world reading with controlled procedural evaluation.

\paragraph{Forward pixel-degradation model vs.\ physical imaging.}
To test whether pixel-level image quality explains $\Delta_{\mathrm{twin}}$, we apply a five-stage forward degradation operator $\mathcal{D}_\theta$ while holding the underlying contour, prompt and tolerance fixed:
\begin{equation}
\label{eq:degradation}
I_{\theta}=\mathcal{C}_8\!\Bigl[\mathcal{Q}_q\!\Bigl(\mathcal{G}_{\sigma_b}*\mathcal{L}_{\alpha,\beta}\!\bigl(\mathcal{S}_s(I_{\mathrm{twin}})\bigr)+\eta\Bigr)\Bigr],
\end{equation}
where $\mathcal{S}_s$ is area downsampling by factor $s$, $\mathcal{L}_{\alpha,\beta}(J)=\operatorname{clip}_{[0,255]}(\alpha J+\beta)$ rescales contrast around the mean intensity $\mu_t$, $\mathcal{G}_{\sigma_b}$ is an isotropic Gaussian blur kernel, $\eta\sim\mathcal{N}(0,\sigma_n^2)$ is i.i.d.\ per-pixel sensor noise, $\mathcal{Q}_q$ applies optional $8{\times}8$ JPEG compression at quality $q$, and $\mathcal{C}_8$ quantizes to 8-bit intensity.
We evaluate two regimes on the 92 paired sessile drops across GPT-6~Astra, Opus~5.5 and GPT-5.6~Sol (\cref{tab:degradation}):
(i)~per-pair \emph{real-calibrated} parameters $\theta_i$ estimated from each real photograph's drop-width ratio, $5$th/$95$th intensity percentiles, Sobel edge-step blur, Immerk\ae r flat-region noise and blockiness; and
(ii)~a \emph{joint parametric sweep} $t\in\{0.4,0.6,0.8\}$ setting $s(t)=1-0.6t$, $\alpha(t)=1-0.7t$, $\beta(t)=[1-\alpha(t)]\mu_t$, $\sigma_b(t)=2.5t$\,px and $\sigma_n(t)=20t$ gray levels (calibration details and JPEG ablation in Supp.~\ref{sec:s3-degradation}).
Calibrating twins to measured real-image statistics leaves three-model accuracy unchanged ($72.5\% \to 73.9\%$, paired difference $+1.4$, 95\% CI $[-4.3,+7.4]$), whereas increasing the joint degradation strength $t$ from $0.4$ to $0.8$ lowers accuracy markedly ($73.9\% \to 64.9\% \to 51.8\%$).
In principle, a sufficiently strong degradation path could thus lower twin accuracy to the real-figure level.
After in-depth discussion, however, domain experts regard such a path as a theoretical idealization: post-rendering pixel noise is a mathematical parameterization, whereas real experimental images reflect coupled physical phenomena such as pinned or asymmetric contact lines, substrate roughness and uneven backlighting.
The path from twin to real image therefore remains unknown in practice, leaving a residual gap; twins nonetheless remain informative, because the mechanisms they expose recur on real photographs: across the 39 flattened real drops where scripted whole-circle and local-tangent references diverge beyond tolerance, $72\%$ of the three strongest models' readings fall nearer the whole-circle shortcut ($90\%$ on twins).

\input{tab/unmarked_notool_rev1117}

\subsection{Finding 1: knowledge misapplied to figures}
\label{sec:exp-when}

\paragraph{Deficit in recognizing visual boundary conditions.}
Using our 500 condition-switch questions (250 pairs), we examine whether models adapt their measurement procedure when a changed boundary condition must be recognized visually from the image (\cref{tab:unmarked-notool}).
Although every model passes the corresponding knowledge checks, accuracy drops sharply on switched figures: GPT-6~Astra falls by $21.5$ points ($95.4\%$ to $73.8\%$, $\mathrm{Acc}_{\mathrm{pair}} = 73.1\%$, $\mathrm{Flip} = 23.4\%$), GPT-5.6~Sol by $22.3$ points ($85.4\%$ to $63.1\%$, $\mathrm{Flip} = 30.6\%$), and Claude Opus~5.5—the most resilient model—by $11.5$ points ($91.5\%$ to $80.0\%$, $\mathrm{Acc}_{\mathrm{pair}} = 76.9\%$, $\mathrm{Flip} = 16.0\%$).
Accuracy declines across all 11 models, significantly so for ten ($-10.8$ to $-23.1$ points; only Qwen3.8~Max's $-3.1$ CI spans zero), with $16.0$--$50.6\%$ of solved standard items flipping to wrong on their switched counterpart and $2.3$--$22.3\%$ landing directly on the unadapted default reading.

\paragraph{Visual boundary failures across operations.}
\Cref{fig:cases} illustrates how models pass every task's knowledge check yet miss visual boundary conditions across three operations:
\begin{itemize}
\item \emph{Inverted phase boundary (Case~1, Contour).} Standard contact-angle images show a liquid drop resting in air, measured through the liquid interior; in the captive-bubble control, an air bubble is pressed beneath a submerged solid, so the angle through the liquid lies \emph{outside} the bubble contour ($72.6^\circ$). Opus~5.5, Hy4 and Kimi~K3.1~Pro all measure inside the bubble as if it were a drop, clustering around $105^\circ$ near the unadapted default trap ($107.4^\circ$).
\item \emph{Non-sample background artifact (Case~3, Peak; illustrative FTIR pair outside the scored set).} When asked for a polymer film's strongest infrared absorption band, residual atmospheric $\mathrm{CO_2}$ inside the spectrometer produces a characteristic sharp doublet near $2350$--$2360\,\mathrm{cm}^{-1}$ that is not part of the sample. On standard spectra without this residue, GPT-6~Astra is correct on all ten items; when the residue is present, GPT-6~Astra and GPT-5.6~Sol report the $\mathrm{CO_2}$ artifact ($2361\,\mathrm{cm}^{-1}$) on all ten switched items, and Kimi~K3.1~Pro explicitly notes the $\mathrm{CO_2}$ band yet still selects it ($2350\,\mathrm{cm}^{-1}$) over the true sample band ($1726\,\mathrm{cm}^{-1}$, correctly chosen by Opus~5.5 at $1735\,\mathrm{cm}^{-1}$).
\item \emph{Initial slack regime (Case~4, Curve).} Standard tensile curves rise linearly from the origin, so the $0.2\%$ offset line starts at zero strain; when initial specimen slack introduces a flat ``toe'' region, standards require shifting the zero-strain origin to the extrapolated linear slope ($587.3\,\mathrm{MPa}$). Sonnet~5 anchors its offset at $(0,0)$ and lands on the uncompensated trap ($510\,\mathrm{MPa}$ vs.\ $512.2\,\mathrm{MPa}$), whereas Opus~5.5 re-zeros the baseline ($580\,\mathrm{MPa}$).
\end{itemize}
\paragraph{Stating the procedure restores accuracy.}
Adding pixel tools alone does not eliminate these boundary-condition failures (significant drops across all eight tool models, \eg GPT-6~Astra $-21.5$, Sol $-23.1$; Supp.~\ref{sec:s5-results}), whereas explicitly stating the switched procedure in the prompt lifts tool accuracy on switched items from $78.5\%$ to $94.6\%$ for GPT-6~Astra and from $71.5\%$ to $80.0\%$ for GPT-5.6~Sol ($10/10$ on the $\mathrm{CO_2}$ switch for GPT-6~Astra). Models can execute the adapted procedure once told, but fail to recognize visually when routine assumptions break.

\input{tab/caption_conflict_rev1117}

\subsection{Finding 2: priors displace visual evidence}
\label{sec:exp-prior}

\paragraph{Conflicting captions pull numerical readings.}
On the 86 caption-conflict probes (\cref{tab:caption}), the image is identical to the benchmark item while the caption claims the opposite wettability or spatial trend.
Claude Opus~5.5 resists the false text ($\mathrm{Shift} = +1.2^\circ$, CI spanning zero; $+2.1$ accuracy points, $2.8\%$ class flips) and GPT-6~Astra exhibits only a minor $+3.5^\circ$ drift without significant accuracy loss ($-3.2$ points).
By contrast, GPT-5.6~Sol—nearly as accurate as Opus~5.5 under original captions ($40.7\%$ vs.\ $42.3\%$)—shifts by $+30.6^\circ$ toward the false claim, losing $21.7$ accuracy points and flipping wettability classes on $48.7\%$ of droplets; Kimi~K3.1~Pro shifts by $+21.3^\circ$ ($-13.8$ points) and GPT-5.2 by $+37.3^\circ$ ($51.1\%$ class flips).
In total, ten of the eleven models exhibit a statistically significant positive $\mathrm{Shift}$ and six suffer significant accuracy drops, demonstrating that visual grounding robustness is distinct from baseline accuracy.

\paragraph{Familiar textbook constants attract lattice readings.}
In high-resolution electron microscopy (\cref{fig:cases}, Case~2, Spacing), published nanocrystals predominantly feature noble metals or graphitic carbon whose lattice spacings cluster tightly around textbook constants ($0.20$--$0.24\,\mathrm{nm}$ for $\mathrm{Au/Pt/Ag\,(111)}$; $0.335\,\mathrm{nm}$ for graphite $(002)$).
When we test eight controlled nanocrystals rendered with non-textbook spacings ($0.216$--$0.390\,\mathrm{nm}$, $3\%$ tolerance; \eg $0.309\,\mathrm{nm}$ in Case~2), models score only $0$--$12.5\%$ ($5/88$ total answers), while $50/88$ predictions land inside those textbook bands.
Reasoning traces expose prior recall directly: Sonnet~5 discards visual fringe counting and writes, \emph{``That lines up with the common Au, Pt, and Ag (111) lattice spacings, so I'm settling on 0.23\,nm,''} whereas GLM-5.3~Flash counts fringes against the scale bar ($0.30\,\mathrm{nm}$).
This explains a striking divergence on real HRTEM micrographs ($36.3$--$47.5\%$ accuracy): enabling pixel tools \emph{lowers} real-HRTEM accuracy for all eight tool-evaluated models, yet substantially \emph{raises} accuracy on their clean twins for capable tool users.
On common materials, a memorized constant often matches the label while noisy fringe measurement misses it; non-textbook twins can effectively reveal this shortcut.

\input{tab/tool_budget_rev1117}

\subsection{Finding 3: tool audits separate two gaps}
\label{sec:exp-tools}

\paragraph{Stage 1 (tools alone): auditing autonomous method selection.}
We provide elementary pixel tools to separate choosing a wrong method from imprecise spatial localization.
Auditing every call on gravity-flattened drops where a whole-circle fit misses the contact tangent beyond tolerance (\cref{fig:teaser}, steps~2--4), we find basic tools alone leave accuracy at $6.5$--$16.1\%$, as $95$--$100\%$ of circle fits span the whole cap rather than the contact region (\emph{knowledge application gap}).

\paragraph{Stage 2 (tools + stated procedure): testing fine-grained spatial localization.}
Given the step-by-step local-tangent procedure without edge snapping, models move $96$--$100\%$ of fits to the contact region yet still misplace boundary points; because short-arc tangents amplify small offsets (Supp.~\ref{sec:s4-tools}), accuracy improves only for GPT-6~Astra.
Adding edge snapping closes both gaps: flattened-drop accuracy rises to $93.5$--$96.8\%$ (exact-contour ceiling $100\%$), and whole-circle proximity on 39 flattened real drops falls from $71$--$72\%$ to $18\%$.
Yet tools barely change real-figure accuracy (\cref{tab:tool_budget}; \eg GPT-6~Astra $67.6\% \to 68.4\%$, Sol $63.2\% \to 60.4\%$): they sharpen geometry on clean twins but cannot tell a model \emph{which} procedure a real image requires.

%% file: tab/all_results_rev1117.tex
\begin{table*}[t]
\centering
\caption{\textbf{Main results on MeasureTwin} (accuracy, \%). \emph{Overall} follows \cref{eq:overall_metric} (micro-averages in Supp.~\ref{sec:s5-results}); gray numbers give question counts, $\uparrow$ indicates higher is better, with best scores \textbf{bolded} (dark blue) and second-best \underline{underlined} (light blue).}
\label{tab:all}
\small
\setlength{\tabcolsep}{4.8pt}
\renewcommand{\arraystretch}{1.10}
\begin{tabular}{lccccccccccc}
\toprule
 & \multicolumn{5}{c}{\textbf{Real figures}} & \multicolumn{5}{c}{\textbf{Rendered figures}} & \\
\cmidrule(lr){2-6}\cmidrule(lr){7-11}
\textbf{Model} & \textbf{Contour} & \textbf{Spacing} & \textbf{Peak} & \textbf{Curve} & \textbf{Ovr~$\uparrow$} & \textbf{Contour} & \textbf{Spacing} & \textbf{Peak} & \textbf{Curve} & \textbf{Ovr~$\uparrow$} & \textbf{Overall~$\uparrow$} \\
 & {\scriptsize\color{gray}(87)} & {\scriptsize\color{gray}(78)} & {\scriptsize\color{gray}(87)} & {\scriptsize\color{gray}(34)} & {\scriptsize\color{gray}(286)} & {\scriptsize\color{gray}(145)} & {\scriptsize\color{gray}(204)} & {\scriptsize\color{gray}(345)} & {\scriptsize\color{gray}(265)} & {\scriptsize\color{gray}(959)} & {\scriptsize\color{gray}(1,245)} \\
\midrule
\multicolumn{12}{c}{\textbf{\textit{Open-weight MLLMs}}} \\
\midrule
GLM-5.3 Flash & 40.7 & 45.1 & 47.8 & 72.1 & 47.8 & 39.1 & 35.6 & 41.1 & 66.0 & 46.5 & 47.2 \\
Qwen3.8 Flash & 40.6 & 38.5 & 50.1 & 69.1 & 46.3 & 36.0 & 35.5 & 52.8 & 68.7 & 51.0 & 48.7 \\
Hy4 & 49.1 & 46.8 & 62.6 & 75.0 & 55.6 & 49.4 & 48.4 & 62.7 & 84.0 & 63.5 & 59.6 \\
Kimi K3.1 Pro & 51.8 & \cellcolor{tabbest}\textbf{51.0} & 61.3 & 70.6 & 56.7 & 63.8 & \cellcolor{tabsec}\underline{54.0} & 62.7 & 74.0 & 64.1 & 60.4 \\
\midrule
\multicolumn{12}{c}{\textbf{\textit{Proprietary MLLMs}}} \\
\midrule
Claude Sonnet 5 & 42.5 & 40.1 & 50.3 & 77.9 & 48.4 & 33.6 & 35.2 & 54.2 & 75.1 & 52.8 & 50.6 \\
GPT-5.2 & 37.3 & 46.8 & 52.2 & 64.7 & 47.7 & 30.7 & 33.3 & 59.2 & 79.8 & 55.1 & 51.4 \\
Gemini 4 Argon & 51.1 & 43.4 & 72.8 & 75.0 & 58.4 & 40.1 & 34.6 & 67.7 & 85.5 & 61.4 & 59.9 \\
Qwen3.8 Max & 44.1 & 44.9 & 70.6 & 79.4 & 56.6 & 47.9 & 47.3 & 72.3 & 79.1 & 65.2 & 60.9 \\
GPT-5.6 Sol & \cellcolor{tabsec}\underline{54.1} & \cellcolor{tabbest}\textbf{51.0} & 76.4 & 80.9 & 63.2 & 61.4 & 43.2 & 81.4 & 89.4 & 72.5 & 67.8 \\
Claude Opus 5.5 & \cellcolor{tabsec}\underline{54.1} & \cellcolor{tabsec}\underline{48.6} & \cellcolor{tabsec}\underline{83.4} & \cellcolor{tabsec}\underline{83.8} & \cellcolor{tabsec}\underline{65.0} & \cellcolor{tabsec}\underline{64.3} & 50.0 & \cellcolor{tabsec}\underline{86.4} & \cellcolor{tabsec}\underline{94.7} & \cellcolor{tabsec}\underline{77.6} & \cellcolor{tabsec}\underline{71.3} \\
GPT-6 Astra & \cellcolor{tabbest}\textbf{65.1} & 43.8 & \cellcolor{tabbest}\textbf{84.6} & \cellcolor{tabbest}\textbf{85.3} & \cellcolor{tabbest}\textbf{67.6} & \cellcolor{tabbest}\textbf{69.3} & \cellcolor{tabbest}\textbf{58.2} & \cellcolor{tabbest}\textbf{93.9} & \cellcolor{tabbest}\textbf{97.2} & \cellcolor{tabbest}\textbf{83.5} & \cellcolor{tabbest}\textbf{75.5} \\
\bottomrule
\end{tabular}
\end{table*}

%% file: tab/degradation_rev1117.tex
\begin{table}[t]
\centering
\caption{\textbf{Forward pixel degradation on 92 paired sessile drops} (accuracy, \%). Columns report the three-model mean and individual scores (GPT-6~Astra, Opus~5.5, Sol).}
\label{tab:degradation}
\footnotesize
\setlength{\tabcolsep}{4pt}
\renewcommand{\arraystretch}{1.08}
\begin{tabular}{@{}lcccc@{}}
\toprule
\textbf{Condition} & \textbf{Mean} & \textbf{GPT-6~Astra} & \textbf{Opus} & \textbf{Sol} \\
\midrule
No extra degrad.\ ($t{=}0$) & 72.5 & 79.3 & 70.7 & 67.4 \\
Real-calibrated ($\theta_i$) & 73.9 & 77.2 & 73.9 & 70.7 \\
\midrule
Sweep $t{=}0.4$ & 73.9 & 77.2 & 70.7 & 73.9 \\
Sweep $t{=}0.6$ & 64.9 & 72.8 & 66.3 & 55.4 \\
Sweep $t{=}0.8$ & 51.8 & 59.8 & 64.1 & 31.5 \\
\bottomrule
\end{tabular}
\end{table}

%% file: tab/unmarked_notool_rev1117.tex
\begin{table}[t]
\centering
\caption{\textbf{Visual boundary-condition recognition on condition-switch pairs}. \emph{Pair} ($\mathrm{Acc}_{\mathrm{pair}}$), \emph{Flip} and \emph{Def.} follow \cref{eq:switch_metrics}; gray $\Delta$ indicates a 95\% CI containing 0.}
\label{tab:unmarked-notool}
\footnotesize
\setlength{\tabcolsep}{2.9pt}
\renewcommand{\arraystretch}{1.08}
\begin{tabular}{@{}lcccccc@{}}
\toprule
\textbf{Model} & \textbf{Std.~$\uparrow$} & \textbf{Sw.~$\uparrow$} & \textbf{Pair~$\uparrow$} & \textbf{$\Delta$} & \textbf{Flip~$\downarrow$} & \textbf{Def.~$\downarrow$} \\
\midrule
\multicolumn{7}{c}{\textbf{\textit{Open-weight MLLMs}}} \\
\midrule
GLM-5.3 Flash & 54.6 & 40.0 & 30.8 & \textcolor{tabdrop}{$-$14.6} & 43.7 & 9.2 \\
Qwen3.8 Flash & 58.5 & 46.2 & 37.7 & \textcolor{tabdrop}{$-$12.3} & 35.5 & 7.7 \\
Hy4 & 66.2 & 55.4 & 44.6 & \textcolor{tabdrop}{$-$10.8} & 32.6 & \cellcolor{tabsec}\underline{6.2} \\
Kimi K3.1 Pro & 67.7 & 44.6 & 33.8 & \textcolor{tabdrop}{$-$23.1} & 50.0 & 17.7 \\
\midrule
\multicolumn{7}{c}{\textbf{\textit{Proprietary MLLMs}}} \\
\midrule
Claude Sonnet 5 & 60.8 & 40.8 & 30.0 & \textcolor{tabdrop}{$-$20.0} & 50.6 & 10.0 \\
GPT-5.2 & 65.4 & 43.1 & 36.9 & \textcolor{tabdrop}{$-$22.3} & 43.5 & 22.3 \\
Gemini 4 Argon & 69.2 & 56.9 & 50.0 & \textcolor{tabdrop}{$-$12.3} & 27.8 & 8.5 \\
Qwen3.8 Max & 67.7 & 64.6 & 50.0 & \textcolor{gray}{$-$3.1} & 26.1 & \cellcolor{tabsec}\underline{6.2} \\
GPT-5.6 Sol & 85.4 & 63.1 & 59.2 & \textcolor{tabdrop}{$-$22.3} & 30.6 & 13.8 \\
Claude Opus 5.5 & \cellcolor{tabsec}\underline{91.5} & \cellcolor{tabbest}\textbf{80.0} & \cellcolor{tabbest}\textbf{76.9} & \textcolor{tabdrop}{$-$11.5} & \cellcolor{tabbest}\textbf{16.0} & \cellcolor{tabbest}\textbf{2.3} \\
GPT-6 Astra & \cellcolor{tabbest}\textbf{95.4} & \cellcolor{tabsec}\underline{73.8} & \cellcolor{tabsec}\underline{73.1} & \textcolor{tabdrop}{$-$21.5} & \cellcolor{tabsec}\underline{23.4} & 13.8 \\
\bottomrule
\end{tabular}
\end{table}

%% file: tab/caption_conflict_rev1117.tex
\begin{table}[t]
\centering
\caption{\textbf{Caption-conflict robustness.} \emph{Orig.}/\emph{Conf.}: accuracy (\%) with original/conflicting captions; \emph{Shift}: drift toward the claim ($^\circ$, \cref{eq:twin_caption_metrics}); \emph{C-Flip}: class flips (\%); gray: 95\% CI includes 0.}
\label{tab:caption}
\footnotesize
\setlength{\tabcolsep}{3.5pt}
\renewcommand{\arraystretch}{1.08}
\begin{tabular}{@{}lccccc@{}}
\toprule
\textbf{Model} & \textbf{Orig.~$\uparrow$} & \textbf{Conf.~$\uparrow$} & \textbf{$\Delta$} & \textbf{Shift~$\downarrow$} & \textbf{C-Flip~$\downarrow$} \\
\midrule
\multicolumn{6}{c}{\textbf{\textit{Open-weight MLLMs}}} \\
\midrule
GLM-5.3 Flash & 28.0 & 17.5 & \textcolor{tabdrop}{$-$10.6} & 20.0 & 38.6 \\
Qwen3.8 Flash & 25.4 & 17.5 & \textcolor{gray}{$-$7.9} & 22.2 & 32.3 \\
Hy4 & 34.9 & 25.4 & \textcolor{tabdrop}{$-$9.5} & 27.2 & 41.3 \\
Kimi K3.1 Pro & 39.2 & 25.4 & \textcolor{tabdrop}{$-$13.8} & 21.3 & 36.1 \\
\midrule
\multicolumn{6}{c}{\textbf{\textit{Proprietary MLLMs}}} \\
\midrule
Claude Sonnet 5 & 28.6 & 13.2 & \textcolor{tabdrop}{$-$15.3} & 34.1 & 51.9 \\
GPT-5.2 & 23.8 & 10.1 & \textcolor{tabdrop}{$-$13.8} & 37.3 & 51.1 \\
Gemini 4 Argon & 37.6 & 28.0 & \textcolor{gray}{$-$9.5} & 8.6 & 17.5 \\
Qwen3.8 Max & 24.3 & 19.6 & \textcolor{gray}{$-$4.8} & 14.7 & 29.0 \\
GPT-5.6 Sol & 40.7 & 19.0 & \textcolor{tabdrop}{$-$21.7} & 30.6 & 48.7 \\
Claude Opus 5.5 & \cellcolor{tabsec}\underline{42.3} & \cellcolor{tabsec}\underline{44.4} & \textcolor{gray}{+2.1} & \cellcolor{tabbest}\textbf{\textcolor{gray}{1.2}} & \cellcolor{tabbest}\textbf{2.8} \\
GPT-6 Astra & \cellcolor{tabbest}\textbf{50.8} & \cellcolor{tabbest}\textbf{47.6} & \textcolor{gray}{$-$3.2} & \cellcolor{tabsec}\underline{3.5} & \cellcolor{tabsec}\underline{11.1} \\
\bottomrule
\end{tabular}
\end{table}

%% file: tab/tool_budget_rev1117.tex
\begin{table}[t]
\centering
\caption{\textbf{Agentic tool-calling behavior} (1,167 standalone questions). \emph{Use}: items with $\geq$1 call (\%); \emph{Steps}: median calls when invoked; \emph{Ans.}: answered within budget (\%); \emph{Ovr.}: 1:1 mean of real and rendered partitions ($\Delta$ vs.\ no tools). Domain experts finish sampled items in $\approx$6--7 steps ($92.4\%$ real, $97.5\%$ twin; Supp.~\ref{sec:s5-results}).}
\label{tab:tool_budget}
\footnotesize
\setlength{\tabcolsep}{2.7pt}
\renewcommand{\arraystretch}{1.08}
\begin{tabular}{@{}lccccccc@{}}
\toprule
\textbf{Model} & \textbf{Use} & \textbf{Steps} & \textbf{Ans.} & \textbf{Real~$\uparrow$} & \textbf{Twin~$\uparrow$} & \textbf{Ovr.~$\uparrow$} & \textbf{$\Delta$} \\
\midrule
\multicolumn{8}{c}{\textbf{\textit{Open-weight MLLMs}}} \\
\midrule
GLM-5.3 Flash & 99 & 18 & 82 & 22.3 & 29.1 & 24.2 & \textcolor{tabdrop}{$-$23.7} \\
Qwen3.8 Flash & 99 & 24 & 91 & 48.8 & 66.4 & 54.1 & +4.0 \\
Hy4 & 100 & 44 & 42 & 26.2 & 39.2 & 26.3 & \textcolor{tabdrop}{$-$35.1} \\
\midrule
\multicolumn{8}{c}{\textbf{\textit{Proprietary MLLMs}}} \\
\midrule
Gemini 4 Argon & 100 & 26 & 99 & 66.4 & \cellcolor{tabbest}\textbf{92.6} & \cellcolor{tabbest}\textbf{80.3} & +18.6 \\
Qwen3.8 Max & 98 & 15 & 86 & 50.9 & 67.6 & 58.9 & \textcolor{tabdrop}{$-$3.5} \\
GPT-5.6 Sol & 98 & 9 & 100 & 60.4 & 77.3 & 71.4 & +1.5 \\
Claude Opus 5.5 & 97 & 6 & 100 & \cellcolor{tabbest}\textbf{68.8} & 80.4 & 78.9 & +6.0 \\
GPT-6 Astra & 48 & 3 & 100 & \cellcolor{tabsec}\underline{68.4} & \cellcolor{tabsec}\underline{88.6} & \cellcolor{tabsec}\underline{79.3} & +3.1 \\
\bottomrule
\end{tabular}
\end{table}

%% file: sec/5_discussion_rev1117.tex
\section{Conclusion}
\label{sec:conclusion}

MeasureTwin pairs open-access figures with exact-geometry twins, literature-grounded condition switches and pixel-space tools.
Across 11 MLLMs, models master measurement rules yet falter on real figures: frontier models miss visual boundary conditions that invalidate routine procedures, drift toward conflicting captions or textbook constants, and, under tool audits, exhibit separable knowledge application and visual perception gaps.
Disentangling knowing a rule from applying it to visual evidence offers a diagnostic basis beyond final-answer leaderboards.
As twins are simulated with exact ground truth, they can also serve as verifiable training data (Supp.~\ref{sec:s6-training}), a new path toward models that measure what they see.

%% file: tab/stats.tex
\begin{table*}[t]
\centering
\caption{\textbf{Scored benchmark items by the four measurement operations} (1,245 scored items: 286 real open-access figures and 959 controlled rendered figures; Figure~\ref{fig:composition}a of the main paper).}
\label{tab:stats}
\footnotesize
\setlength{\tabcolsep}{5.2pt}
\renewcommand{\arraystretch}{1.14}
\begin{tabular}{@{}lp{0.58\textwidth}rrr@{}}
\toprule
\textbf{Operation} & \textbf{Representative reading constructions} & \textbf{Real} & \textbf{Rendered} & \textbf{Scored} \\
\midrule
\textbf{Contour} & Contact-point tangent, tilted-baseline tangent, through-water angle, and through-oil angle & 87 & 145 & \textbf{232} \\
\textbf{Spacing} & Calibrated fringe period, reciprocal-space radius, semi-log ladder interpolation, and space--time slope & 78 & 204 & \textbf{282} \\
\textbf{Peak} & Peak position, baseline-referenced height/width, isotope separation, derivative zero crossing, charge-reference shift, target-peak selection, and chromatographic resolution & 87 & 345 & \textbf{432} \\
\textbf{Curve} & Curve extremum/endpoint, offset-yield intersection, extrapolated thermal onset, Nyquist-arc intercept, linear band-edge extrapolation, half-maximum/plateau, Arrhenius log-slope, and median survival time & 34 & 265 & \textbf{299} \\
\midrule
\textbf{Total} & \textbf{All four measurement operations} & \textbf{286} & \textbf{959} & \textbf{1,245} \\
\bottomrule
\end{tabular}
\end{table*}

%% file: tab/supp_31_tasks.tex
\begin{table*}[t]
\centering
\caption{\textbf{Scored benchmark items across the six chemistry and materials divisions and 24 scientific figure types} (1,245 scored items; Figure~\ref{fig:composition}a of the main paper).}
\label{tab:supp-31-tasks}
\footnotesize
\setlength{\tabcolsep}{5.8pt}
\renewcommand{\arraystretch}{1.14}
\begin{tabular}{@{}lp{0.66\textwidth}r@{}}
\toprule
\textbf{Scientific division} & \textbf{Constituent scientific figure types (24)} & \textbf{Scored} \\
\midrule
\textbf{Physical chemistry} & Arrhenius kinetics, electron paramagnetic resonance (EPR), differential scanning calorimetry (DSC), and electrochemical impedance (EIS) & \textbf{132} \\
\textbf{Surface \& colloid} & Sessile-drop, tilted-stage, captive-bubble, and underwater-oil interfacial wetting configurations & \textbf{232} \\
\textbf{Crystal chemistry} & Powder X-ray diffraction (XRD) and selected-area electron diffraction (SAED) & \textbf{268} \\
\textbf{Materials \& polymers} & High-resolution TEM (HRTEM), reciprocal diffractograms (FFT), Raman spectroscopy, optical Tauc analysis, tensile stress--strain, and FTIR spectroscopy & \textbf{373} \\
\textbf{Analytical chemistry} & Liquid chromatography (HPLC), photoelectron spectroscopy (XPS), nuclear magnetic resonance ($^1$H NMR), and electrospray mass spectrometry (MS) & \textbf{112} \\
\textbf{Chemical biology} & Enzyme kinetics, gel electrophoresis, kymograph tracking, and Kaplan--Meier survival curves & \textbf{128} \\
\midrule
\textbf{Total (6 divisions)} & \textbf{All 24 scientific figure types} & \textbf{1,245} \\
\bottomrule
\end{tabular}
\end{table*}

%% file: tab/supp_25_switches.tex
\begin{table*}[t]
\centering
\caption{\textbf{Complete list of the 25 condition-switch scenarios and analytical default-trap definitions} (main Sec.~\ref{sec:switch}). Under a balanced matched-pair design, every scenario contributes an equal 20 paired rendered items (equal standard and switched counterparts, totaling 500 rendered figures / 250 condition-switch pairs) so no single scenario dominates group-level or benchmark-wide contrasts; statistical inference is performed on the 130-pair visual regime (S01--S13; main Tab.~\ref{tab:unmarked-notool}), the 120-pair figure-annotated regime (S14--S25; \cref{tab:contrast}), and the 250-pair total. Default-trap agreement ($d(w_p)=1$ in main Eq.~\eqref{eq:switch_metrics}) is recorded when a switched prediction lands within the item's scoring tolerance (\cref{tab:supp-s23-tolerances-a}) of the analytical unadapted reading.}
\label{tab:supp-25-switches}
\scriptsize
\setlength{\tabcolsep}{3.6pt}
\renewcommand{\arraystretch}{1.07}
\begin{tabular}{@{}llp{0.34\textwidth}p{0.40\textwidth}@{}}
\toprule
\textbf{ID} & \textbf{Figure type} & \textbf{Standard assumption $\to$ Switched condition} & \textbf{Analytical unadapted default reading (trap)} \\
\midrule
\multicolumn{4}{c}{\textbf{\textit{Purely visual regime (S01--S13: 130 matched pairs / 260 figures; evaluated in main Tab.~\ref{tab:unmarked-notool})}}} \\
\midrule
S01 & Tilted-stage wetting & Horizontal substrate $\to$ inclined stage at angle $\alpha$ & Angle measured against image horizontal ($\theta \mp \alpha$) instead of tilted surface \\
S02 & Captive-bubble wetting & Sessile drop in air $\to$ submerged air bubble beneath solid & Interior bubble angle $180^\circ - \theta$ instead of exterior water-phase angle $\theta$ \\
S03 & EPR spectroscopy & Direct absorption peak $\to$ first-derivative spectrum & $g$-factor evaluated at positive lobe maximum $B_{\max}$ instead of zero crossing $B_0$ \\
S04 & XRD ($\mathrm{K\alpha_2}$ doublet) & Single peak $\to$ high-$2\theta$ $\mathrm{Cu\,K\alpha_1/K\alpha_2}$ doublet & Scherrer size from unresolved total doublet FWHM instead of isolated $\mathrm{K\alpha_1}$ width \\
S05 & XRD (substrate peak) & Film-only pattern $\to$ intense $\mathrm{Si(400)}$ substrate peak & Scherrer size evaluated on the sharpest/tallest $\mathrm{Si(400)}$ substrate reflection \\
S06 & Raman spectroscopy & Flat zero baseline $\to$ sloping luminescence background $b(\nu)$ & Raw peak ratio $(I_D+b_D)/(I_G+b_G)$ from zero without subtracting $b(\nu)$ \\
S07 & FTIR ($\mathrm{CO_2}$ residue) & Clean polymer spectrum $\to$ non-sample $\mathrm{CO_2}$ doublet ($2361\,\mathrm{cm^{-1}}$) & Selecting global spectrum extremum at atmospheric $\mathrm{CO_2}$ ($2361\,\mathrm{cm^{-1}}$) \\
S08 & $^1$H NMR spectroscopy & Sample multiplet tallest $\to$ residual $\mathrm{H_2O}$ singlet ($3.33\,\mathrm{ppm}$) tallest & Reporting residual solvent water peak ($3.33\,\mathrm{ppm}$) as principal sample signal \\
S09 & Electrospray MS & Unit charge ($\Delta m/z{=}1$) $\to$ multiply charged ($z{=}2,3$) $1/z$ spacing & Assuming $z{=}1$: reporting $m/z_0 - m_p$ instead of $z(m/z_0 - m_p)$ \\
S10 & Electrochemical impedance & Single $R_{\mathrm{ct}}$ semicircle $\to$ high-$f$ SEI arc + low-$f$ $R_{\mathrm{ct}}$ arc & Total two-arc real-axis span $R_{\mathrm{SEI}} + R_{\mathrm{ct}}$ instead of low-$f$ arc width $R_{\mathrm{ct}}$ \\
S11 & Optical Tauc analysis & Clean linear edge $\to$ sub-gap Urbach/defect tail before band edge & Apparent foot/extrapolation of sub-gap defect tail instead of steep fundamental edge \\
S12 & Tensile (slack toe) & Linear rise from $(0,0)$ $\to$ concave-up specimen-slack toe region & Stress at $0.2\%$ offset line anchored at plot origin $(0,0)$ without zero-strain shift \\
S13 & Enzyme kinetics (inhibition) & Monotonic saturation $\to$ high-substrate inhibition downturn & Substrate concentration at $\tfrac{1}{2}\max_j v_j$ ignoring $V_{\max}$ depression by $K_i$ \\
\midrule
\multicolumn{4}{c}{\textbf{\textit{Figure-annotated regime (S14--S25: 120 matched pairs / 240 figures; evaluated in \cref{tab:contrast})}}} \\
\midrule
S14 & Reciprocal diffractogram & Real-space $\mathrm{nm}$ bar $\to$ reciprocal $\mathrm{nm^{-1}}$ diffractogram spots & Direct spot-to-center distance in $\mathrm{nm^{-1}}$ without reciprocal inversion $d=1/g$ \\
S15 & Kymograph tracking & Position-$x$ / time-$y$ axes $\to$ transposed time-$x$ / position-$y$ axes & Unadapted pixel slope $\Delta x_{\mathrm{px}}/\Delta y_{\mathrm{px}}$ inverting space and time axes \\
S16 & XRD (broadening) & Negligible $\beta_{\mathrm{inst}}$ $\to$ stated instrumental width $\beta_{\mathrm{inst}}$ on plot & Scherrer formula on raw observed FWHM without subtracting $\beta_{\mathrm{inst}}$ \\
S17 & FTIR (transmittance) & Absorbance ordinate $A$ $\to$ percent transmittance ordinate $\%T$ & Ratio of transmittance dips $(100{-}T_1)/(100{-}T_2)$ instead of $-\log_{10}(T/100)$ ratio \\
S18 & HPLC chromatography & Zero baseline $\to$ elevated baseline offset $b_0 > 0$ on ordinate & Peak widths taken at half absolute signal $\tfrac{1}{2}(b_0+h)$ instead of $b_0 + \tfrac{1}{2}h$ \\
S19 & XPS spectroscopy & Aligned $\mathrm{C\,1s}=284.8\,\mathrm{eV}$ $\to$ shifted $\mathrm{C\,1s}=284.8+\Delta\,\mathrm{eV}$ & Uncorrected apparent $\mathrm{O\,1s}$ peak energy $E_{\mathrm{O}}+\Delta$ omitting $\Delta$ shift \\
S20 & Arrhenius kinetics & Natural-log axis $\ln k$ $\to$ base-$10$ axis $\log_{10} k$ & Slope $-R\,\Delta(\log_{10} k)/\Delta(1/T)$ omitting the $\ln 10 \approx 2.303$ factor \\
S21 & DSC (cooling scan) & Heating scan $\to$ labeled cooling scan (crystallization exotherm) & Extrapolating low-$T$ trailing edge instead of high-$T$ leading edge on cooling \\
S22 & DSC (thermal polarity) & Endo-down axis $\to$ labeled ``Exo $\downarrow$'' axis (endotherm upward) & Reading onset of downward exotherm instead of upward endothermic melting peak \\
S23 & Tensile (strain units) & Dimensionless strain $\mathrm{mm/mm}$ $\to$ percent strain ($\%$) axis & Offsetting by $0.002$ axis units ($0.002\%$) instead of $0.2\%$ on $\%$-strain axis \\
S24 & Enzyme kinetics (range) & Saturated plateau ($[S]_{\max}\gg K_m$) $\to$ truncated $[S]_{\max}\approx 2K_m$ & Concentration at half of highest observed rate $\tfrac{1}{2}v([S]_{\max})$ instead of curve fit \\
S25 & Kaplan--Meier survival & Full $[0,1]$ ordinate $\to$ zoomed $[y_0,1]$ ordinate ($y_0>0$) & Time at visual vertical midpoint $(1+y_0)/2$ instead of true $S(t)=0.50$ \\
\midrule
\textbf{S01--S25} & \textbf{All 6 divisions} & \textbf{Balanced matched-pair design across all 4 operations} & \textbf{250 matched pairs (500 figures: 130 visual + 120 figure-annotated)} \\
\bottomrule
\end{tabular}
\end{table*}

%% file: tab/supp_category_map.tex
\begin{table*}[t]
\centering
\ifdefined\revmark\revmark\fi
\caption{\textbf{Mapping from dataset category IDs to scientific figure types, measurement operations, and reading constructions} (main Sec.~\ref{sec:scoring} and Figure~\ref{fig:composition}a). Category IDs denote the per-item \texttt{category} field, grouped by the six divisions of \cref{tab:supp-31-tasks}. The $31$ category IDs cover all $24$ figure types and $23$ reading constructions; item counts per operation and division are given in \cref{tab:stats,tab:supp-31-tasks}.}
\label{tab:supp-category-map}
\scriptsize
\setlength{\tabcolsep}{5pt}
\renewcommand{\arraystretch}{1.12}
\begin{tabular}[t]{@{}llll@{}}
\toprule
\textbf{Figure type} & \textbf{Category ID} & \textbf{Operation} & \textbf{Reading construction} \\
\midrule
\multicolumn{4}{@{}l}{\textbf{\textit{Physical chemistry}}} \\
\hspace{0.5em}Arrhenius & \texttt{arrhenius} & Curve & Log-slope \\
\hspace{0.5em}EPR & \texttt{epr\_deriv} & Peak & Zero crossing \\
\hspace{0.5em}DSC & \texttt{dsc} & Curve & Onset extrapolation \\
\hspace{0.5em} & \texttt{dsc\_exo} & Curve & Onset extrapolation \\
\hspace{0.5em}EIS & \texttt{eis} & Curve & Arc intercepts \\
\hspace{0.5em} & \texttt{eis\_sei} & Curve & Arc intercepts \\
\addlinespace[3pt]
\multicolumn{4}{@{}l}{\textbf{\textit{Surface \& colloid}}} \\
\hspace{0.5em}Sessile drop & \texttt{contact\_angle} & Contour & Contact tangent \\
\hspace{0.5em}Tilted stage & \texttt{tilt} & Contour & Tilted-baseline tangent \\
\hspace{0.5em}Captive bubble & \texttt{captive\_bubble} & Contour & Through-water angle \\
\hspace{0.5em}Oil under water & \texttt{underwater\_oil} & Contour & Through-oil angle \\
\addlinespace[3pt]
\multicolumn{4}{@{}l}{\textbf{\textit{Crystal chemistry}}} \\
\hspace{0.5em}XRD & \texttt{xrd} & Peak & Peak position \\
 & & & Peak height/width \\
\hspace{0.5em} & \texttt{xrd\_ka2} & Peak & Peak height/width \\
\hspace{0.5em} & \texttt{xrd\_sub} & Peak & Target-peak selection \\
\hspace{0.5em}SAED & \texttt{saed} & Spacing & Reciprocal-space radius \\
 & & & \\
 & & & \\
 & & & \\
\bottomrule
\end{tabular}
\hfill
\begin{tabular}[t]{@{}llll@{}}
\toprule
\textbf{Figure type} & \textbf{Category ID} & \textbf{Operation} & \textbf{Reading construction} \\
\midrule
\multicolumn{4}{@{}l}{\textbf{\textit{Materials \& polymers}}} \\
\hspace{0.5em}HRTEM & \texttt{hrtem} & Spacing & Fringe period \\
\hspace{0.5em}FFT & \texttt{fft} & Spacing & Reciprocal-space radius \\
\hspace{0.5em}Raman & \texttt{raman\_bg} & Peak & Peak height/width \\
\hspace{0.5em}Tauc & \texttt{tauc} & Curve & Linear extrapolation \\
\hspace{0.5em}Tensile & \texttt{stress\_strain} & Curve & Curve max / end \\
 & & & Offset intersection \\
\hspace{0.5em} & \texttt{ss\_toe} & Curve & Offset intersection \\
\hspace{0.5em}FTIR & \texttt{ir\_co2} & Peak & Target-peak selection \\
\hspace{0.5em} & \texttt{ir\_trans} & Peak & Peak height/width \\
\addlinespace[3pt]
\multicolumn{4}{@{}l}{\textbf{\textit{Analytical chemistry}}} \\
\hspace{0.5em}HPLC & \texttt{chrom} & Peak & Peak resolution \\
\hspace{0.5em}XPS & \texttt{xps\_charge} & Peak & Reference shift \\
\hspace{0.5em}NMR & \texttt{nmr\_water} & Peak & Target-peak selection \\
\hspace{0.5em}MS & \texttt{ms\_charge} & Peak & Peak separation \\
\addlinespace[3pt]
\multicolumn{4}{@{}l}{\textbf{\textit{Chemical biology}}} \\
\hspace{0.5em}Enzyme kinetics & \texttt{km} & Curve & Half-max / plateau \\
\hspace{0.5em} & \texttt{km\_inhibition} & Curve & Half-max / plateau \\
\hspace{0.5em}Gel & \texttt{gel} & Spacing & Log-ladder interpolation \\
\hspace{0.5em}Kymograph & \texttt{kymo} & Spacing & Space--time slope \\
\hspace{0.5em}Kaplan--Meier & \texttt{km\_median} & Curve & Median survival time \\
\bottomrule
\end{tabular}
\end{table*}

%% file: supp_sec/s2_curation.tex
\subsection{Real-Figure Curation and Verification}\label{sec:s2-curation}

\paragraph{Screening funnel.}
Candidate retrieval queried open-access literature indexed in Europe~PMC for CC~BY research articles containing experimental characterization figures, yielding $2{,}249$ article records and $17{,}936$ extracted figures.
Automated pre-screening retained figures only when article metadata passed open-license and non-retraction checks, high-resolution figure files were available, and figure captions matched target characterization modalities while excluding schematic diagrams, composite cartoons, and simulation-only plots, producing $4{,}273$ measurement candidates.
Subsequent quantitative filtering and domain-expert review retained $286$ figures from $260$ distinct peer-reviewed articles ($93.3\%$ rejection rate), prioritizing figures backed by author-deposited raw source data in supplementary files, cross-checked numerical consistency across captions, main text, and source tables, and clean, unobstructed measurement regions free of interfering overlays.

\paragraph{Domain-expert verification and panel-bound reference rigor.}
Domain experts in chemistry and materials characterization independently verified each retained item's physical target quantity, unit conventions, scale-bar or axis calibration, and reference value against the source publication and deposited raw data, ensuring that every benchmark image is unambiguous and unaltered across all measured pixels.
To prevent mismatch between batch-averaged prose numbers and a single displayed image, all retained real figures enforce strict panel-level binding: plotted curves and spectra backed by deposited Source Data derive their reference values analytically from the point-by-point numerical coordinates underlying that plot, while the remaining figures were retained only when the reported value was printed directly on, or uniquely indexed to, that specific measured subpanel (candidates reporting only unlinked multi-sample averages were rejected during the $93.3\%$ screening, and unindexed auxiliary targets in multi-panel figures are left unscored).
Moreover, our real-droplet shortcut attribution in main Secs.~\ref{sec:exp-twins} and~\ref{sec:exp-tools} compares model answers directly against deterministic local-tangent versus whole-circle constructions extracted on the photograph's own pixels rather than commercial goniometer software fits; a sensitivity check further confirms that excluding occasional items where author-reported readings and pixel-picked local tangents diverge shifts real-figure accuracy by at most $+1.2$ percentage points across all $11$ MLLMs while preserving rankings ($\rho = 0.99$).

%% file: supp_sec/s2_forward.tex
\subsection{Forward Models and Analytical Traps}
\label{sec:s2-forward}

\paragraph{Decoupled physical state, rendering, and measurement.}
Consistent with main Sec.~\ref{sec:twins}, each twin generator first maps sampled or source-derived physical parameters $\phi_i$ to an exact latent state $z_i$, renders the visual figure from $z_i$, and evaluates the reference value analytically on the noiseless state:
\begin{equation}
\label{eq:supp-s22-factorization}
z_i=F_k(\phi_i),\qquad
I_i^{\mathrm{twin}}=R_k(z_i;\psi_i),\qquad
y_i=M_k(z_i),
\end{equation}
where $\psi_i$ controls layout, styling, and mild imaging realism.
All forward physical formulations, parameter ranges, and condition-switch boundary perturbations were validated with domain experts.
In condition-switch pairs, the target quantity $y_i$ and prompt remain fixed while one boundary condition in $(z_i,\psi_i)$ is altered so that applying the unadapted routine formula yields an exact analytical default reading separated from $y_i$ by at least two scoring tolerances.

\paragraph{Axisymmetric Young--Laplace droplet profiles.}
For resting droplets and submerged fluid interfaces, the meridian is integrated from the apex in dimensionless arc length $S=s/b$ (where $b$ is apex radius of curvature, $X=r/b$, $Z=z/b$ points downward, and $\varphi$ is tangent angle) via fourth-order Runge--Kutta integration ($\Delta S=10^{-3}$):
\begin{equation}
\label{eq:supp-s22-young-laplace}
\begin{aligned}
\frac{dX}{dS}&=\cos\varphi,&
\frac{dZ}{dS}&=\sin\varphi,\\
\frac{d\varphi}{dS}&=2+\mathrm{Bo}\,Z-\frac{\sin\varphi}{X},&
\mathrm{Bo}&=\frac{\Delta\rho\,g\,b^2}{\gamma}.
\end{aligned}
\end{equation}
Integration terminates by linear interpolation at the prescribed contact angle $\varphi=\theta$; the profile is reflected across the symmetry axis, scaled to pixel footprint width $w$, and rendered against the solid substrate.
Matched twins inherit the verified parameters from their real counterparts, whereas controlled wetting variants rotate the substrate and drop together (tilted stage) or invert the phase configuration beneath a submerged solid (captive air bubble in water and underwater oil drop).

\paragraph{Contour measurements and analytical shortcuts.}
The true reading is the liquid-phase local tangent angle at the three-phase contact point (measured through water for captive bubbles and through oil for underwater oil drops).
Deterministic wrong-procedure readings follow closed-form expressions on the exact profile:
\begin{equation}
\label{eq:supp-s22-contour-traps}
\begin{aligned}
\theta_{\mathrm{sup}}&=180^\circ-\theta,&
\theta_{\mathrm{HW}}&=2\tan^{-1}(2h/w),\\
\theta_{\mathrm{circ}}&=\cos^{-1}(c_z/r),&&
\end{aligned}
\end{equation}
where $\theta_{\mathrm{sup}}$ measures through the wrong fluid phase, $\theta_{\mathrm{HW}}$ applies the spherical-cap height--width proxy, and $\theta_{\mathrm{circ}}$ fits a single algebraic circle across the full contour $\{ (x_j, z_j) \}$ above baseline $z=0$:
\begin{equation}
\label{eq:supp-s22-circle-fit}
\begin{aligned}
(\widehat c_x,\widehat c_z,\widehat c)
&=\arg\min_{c_x,c_z,c}\sum_j
\bigl(x_j^2+z_j^2-2c_xx_j-2c_zz_j-c\bigr)^2,\\
r&=\sqrt{\widehat c+\widehat c_x^2+\widehat c_z^2}.
\end{aligned}
\end{equation}

\paragraph{Diffraction and lattice-imaging forward models.}
Source-derived XRD twins reconstruct peak centers $c_j$, full widths at half maximum $w_j$, relative intensities $h_j$, and smooth rolling-minimum background $b(x)$ using equal-weight pseudo-Voigt profiles ($\eta=1/2$):
\begin{equation}
\label{eq:supp-s22-pseudovoigt}
\begin{aligned}
I(x)&=b(x)+\sum_jh_j\left[
\frac{\eta}{1+4u_j^2}+(1-\eta)e^{-4\ln2\,u_j^2}\right]
+\epsilon(x),\\
u_j&=(x-c_j)/w_j.
\end{aligned}
\end{equation}
Interplanar spacings, Scherrer crystallite sizes ($K=0.9$), and high-angle $\mathrm{Cu\,K\alpha_1/K\alpha_2}$ doublet positions ($\lambda_1=0.15406$\,nm, $\lambda_2=0.15444$\,nm, $I_2/I_1=0.5$) follow
\begin{equation}
\label{eq:supp-s22-xrd-targets}
\begin{aligned}
d&=\frac{\lambda}{2\sin\theta},&
D&=\frac{0.9\lambda}{\beta_{\mathrm{rad}}\cos\theta},\\
2\theta_2&=2\sin^{-1}\!\left(\sin\theta_1\frac{\lambda_2}{\lambda_1}\right),&&
\end{aligned}
\end{equation}
with analytical wrong-procedure values capturing omitted instrumental broadening, unresolved doublet widths, substrate-peak misselection, or using $2\theta$ in place of $\theta$.

For electron diffraction (SAED), reciprocal lattice vectors $\mathbf g_{hkl}=h\mathbf b_1+k\mathbf b_2+l\mathbf b_3$ under crystal-system extinction rules determine interplanar spacings and calibrated ring/spot radii:
\begin{equation}
\label{eq:supp-s22-reciprocal}
d_{hkl}=\|\mathbf g_{hkl}\|^{-1},\qquad
R_{hkl}=p_g\|\mathbf g_{hkl}\|,
\end{equation}
where substituting ring diameter $2R$ for radius $R$ yields the exact $d/2$ error.
High-resolution TEM (HRTEM) nanocrystals with fringe normal $\mathbf n=(\cos\alpha,\sin\alpha)$ and soft domain envelope $m(x,y)$ are synthesized as
\begin{equation}
\label{eq:supp-s22-hrtem}
\begin{aligned}
I(x,y)&=\tfrac12+A\,m(x,y)\cos\!\left(
\frac{2\pi\,\mathbf n^\top(x,y)}{d_{\mathrm{px}}}+\phi\right)\\
&\quad+\sigma_a[1-0.6m(x,y)]\mathcal G_{1.4}[\xi_a]
+\sigma_n\xi_n,
\end{aligned}
\end{equation}
while reciprocal diffractograms apply a two-dimensional Hann-windowed Fourier transform with reciprocal spot frequency $g = 1/d$:
\begin{equation}
\label{eq:supp-s22-fft}
I_{\mathrm{FFT}}=\log\bigl(1+\lvert\operatorname{fftshift}\{\operatorname{FFT}_2(I\,w_{\mathrm{Hann}})\}\rvert\bigr).
\end{equation}

\paragraph{Spectroscopic, thermal, mechanical, electrochemical, and kinetic models.}
\Cref{tab:supp-s22-forward} summarizes the latent state parameters, physical forward equations, reference quantities, and analytical wrong-procedure readings for the spectroscopic, thermal, mechanical, electrochemical, and kinetic figure types.

\input{tab/supp_s22_forward}

%% file: tab/supp_s22_forward.tex
\begin{table*}[t]
\centering
\caption{\textbf{Generative forward models and analytical wrong-procedure readings across spectroscopic, thermal, mechanical, electrochemical, and kinetic figure types.}}
\label{tab:supp-s22-forward}
\scriptsize
\setlength{\tabcolsep}{3.0pt}
\renewcommand{\arraystretch}{1.12}
\begin{tabular}{@{}>{\raggedright\arraybackslash}p{0.16\textwidth}>{\raggedright\arraybackslash}p{0.13\textwidth}>{\raggedright\arraybackslash}p{0.265\textwidth}>{\raggedright\arraybackslash}p{0.185\textwidth}>{\raggedright\arraybackslash}p{0.195\textwidth}@{}}
\toprule
\textbf{Scientific figure type} & \textbf{Latent state $z$} & \textbf{Forward physical / rendering model} & \textbf{Reference quantity $y=M_k(z)$} & \textbf{Analytical wrong-procedure reading} \\
\midrule
Arrhenius kinetics & $E_a,\,T_j$ & Linear rate--temperature relation $\ln k_j = a - E_a/(RT_j) + \epsilon_j$ (natural or base-10 log scale) & Activation energy $E_a = -R\,\mathrm{d}(\ln k)/\mathrm{d}(1/T)$ & Omitting the $\ln 10$ conversion factor on $\log_{10} k$ axes \\
EPR spectroscopy & $g,\,\nu,\,B_0,\,s$ & Resonance center $B_0 = 71.4477\nu/g$ rendered as a Gaussian absorption peak or first-derivative profile & Land\'e factor $g = 71.4477\nu/B_0$ at resonance center & Reading the positive derivative lobe maximum $B_0 - s$ instead of the zero crossing \\
DSC calorimetry & $T_p,\,s_L,\,s_R,\,h$ & Asymmetric Gaussian thermal transition peak(s) superposed on a linear heat-flow baseline & Extrapolated leading-edge tangent onset $T_{\mathrm{onset}}$ & Reporting the peak extremum $T_p$, wrong scan-side edge, or inverted thermal polarity \\
Electrochemical impedance (EIS) & $R_s, R_{\mathrm{SEI}}, R_{\mathrm{ct}};$ $n_i, \tau_i, \sigma$ & Single- or double-CPE Randles impedance $Z(\omega)$ with low-frequency Warburg diffusion tail & Ohmic intercept $R_s$ and charge-transfer arc diameter $R_{\mathrm{ct}}$ & Reading semicircle radius $R_{\mathrm{ct}}/2$, low-$f$ intercept $R_s{+}R_{\mathrm{ct}}$, or total multi-arc span \\
Raman spectroscopy & $c_D,w_D,h_D;$ $c_G,w_G,h_G;$ $b(\nu)$ & Superposed Lorentzian $D$ and $G$ carbon bands on a flat or sloping luminescence background $b(\nu)$ & Baseline-subtracted peak-height ratio $I_D/I_G$ & Dividing raw intensities measured from zero without baseline subtraction \\
Optical Tauc analysis & $E_g, A, E_U;$ $E_s, A_s$ & Linear direct-gap absorption edge $(\alpha h\nu)^2 \propto (h\nu - E_g)$ joined to an Urbach/defect tail & Extrapolated linear-regime intercept $E_g$ on the photon-energy axis & Reading the foot of the sub-gap absorption tail rather than extrapolating the steep linear edge \\
Tensile stress--strain & $E,\,\sigma_{0.2},\,n,\,\delta$ & Experimental response curve or Ramberg--Osgood law $\epsilon = \sigma/E + 0.002(\sigma/\sigma_{0.2})^n$ (with optional initial slack $\delta$) & Ultimate strength, fracture strain, or zero-corrected $0.2\%$ offset yield & Confusing break stress with UTS, mis-scaling percent strain, or anchoring the offset at $(0,0)$ before slack \\
FTIR spectroscopy & Band centers/heights $A_\nu,\,h_{\mathrm{CO_2}}$ & Multi-band polymer absorbance or $\%$ transmittance $100\cdot 10^{-A(\nu)}$ spectrum & Strongest sample-band wavenumber or absorbance ratio $A_{1715}/A_{1465}$ & Selecting residual atmospheric $\mathrm{CO_2}$ ($2361\,\mathrm{cm}^{-1}$) or dividing raw transmittance dips \\
Liquid chromatography (HPLC) & $t_i,\,s_i,\,h_i,\,b(t)$ & Two Gaussian elution peaks superposed on a zero or elevated detector baseline $b(t)$ & USP resolution $R_s = 1.18(t_2 - t_1)/(w_{0.5,1} + w_{0.5,2})$ & Omitting the $1.18$ factor or measuring half-height widths relative to zero rather than $b(t)$ \\
Photoelectron spectroscopy (XPS) & $E_{\mathrm{O}},\,\Delta,\,w$ & Pseudo-Voigt $\mathrm{C\,1s}$ and $\mathrm{O\,1s}$ core-level peaks shifted jointly by surface charging $\Delta$ & Charge-corrected $\mathrm{O\,1s}$ binding energy referenced to $\mathrm{C\,1s}=284.8\,\mathrm{eV}$ & Reporting the unshifted apparent $\mathrm{O\,1s}$ peak position $E_{\mathrm{O}} + \Delta$ \\
Nuclear magnetic resonance ($^1$H NMR) & Multiplet shifts/areas, $h_w$ & Lorentzian compound multiplets in DMSO-$d_6$ ($2.50\,\mathrm{ppm}$) with residual water singlet ($3.33\,\mathrm{ppm}$) & Chemical shift $\delta$ of the most intense compound resonance & Selecting the tall residual solvent/water peak at $3.33\,\mathrm{ppm}$ \\
Electrospray mass spectrometry (MS) & $M,\,z,\,\lambda,\,R$ & Poisson isotope envelope at $m/z = (M + z m_p)/z + k(1.0034/z)$ resolved at mass resolving power $R$ & Neutral monoisotopic mass $M = z(m/z_0 - m_p)$ using spacing-inferred charge $z$ & Assuming unit charge $z = 1$ without checking the $1/z$ isotope spacing \\
Enzyme kinetics & $V_{\max},\,K_m,\,K_i,\,S_j$ & Michaelis--Menten $v = V_{\max}S/(K_m{+}S)$ or substrate-inhibited $V_{\max}S/(K_m{+}S{+}S^2/K_i)$ rates & True Michaelis constant $K_m$ from kinetic rate law & Taking the concentration at half the highest observed rate without accounting for unsaturation or inhibition \\
Gel electrophoresis & Ladder sizes, curvature, band size & Smoothly curved semi-logarithmic migration--size mapping rendered as horizontal fluorescence bands & Fragment length (bp) via local semi-logarithmic ladder interpolation & Snapping to the nearest ladder marker or interpolating linearly in raw migration distance \\
Kymograph tracking & $v_g,\,v_s,\,p_x,\,p_t$ & Piecewise-linear filament growth and catastrophe tracks with calibrated space and time bars & Mean filament growth velocity $\Delta x / \Delta t$ ($\mu\mathrm{m\,min}^{-1}$) & Inverting $\Delta t / \Delta x$ under transposed axes or failing to convert seconds to minutes \\
Kaplan--Meier survival curve & Event/censor times, $S(t)$ & Product-limit survival step function $S(t)$ plotted over full $[0,1]$ or zoomed $[y_0,1]$ ordinates & Median survival time $t_{50} = \inf\{t : S(t) \le 0.50\}$ & Reading the visual midpoint of a truncated vertical axis rather than $S(t) = 0.50$ \\
\bottomrule
\end{tabular}
\end{table*}

%% file: supp_sec/s2_tolerance.tex
\subsection{Scoring Tolerances and Bootstrap CIs}\label{sec:s2-tolerance}

\paragraph{Physically grounded scoring tolerances.}
All acceptance tolerances were established in consultation with domain experts to reflect physical measurement standards, instrument calibration bounds, and single-pixel discretization limits across figure resolutions, ensuring scientifically sound and fair grading.
For a reference quantity $y$ and model prediction $\hat y$, absolute tolerances accept $|\hat y - y| \leq \tau$ in the displayed physical units, whereas relative tolerances accept $|\hat y - y| \leq r|y|$.
For interfacial contour measurements sensitive to subfigure pixel scale, let $\delta_{\mathrm{px}}(w)=2\tan^{-1}[1/(0.2w)]$ denote the angular sensitivity of a one-pixel edge displacement over a local contact chord of $0.2w$ (with droplet base width $w$ in pixels); combining $\delta_{\mathrm{px}}(w)$ in quadrature with a $3^\circ$ baseline reading allowance gives
\begin{equation}
\label{eq:supp-s23-contact-angle}
\tau(w)=\operatorname{clip}_{[3^\circ,8^\circ]}\!\Bigl(\sqrt{\delta_{\mathrm{px}}(w)^2+(3^\circ)^2}\Bigr),
\end{equation}
yielding $\tau \in [3.1^\circ, 8.0^\circ]$ across sessile-drop figures and $[3.7^\circ, 6.1^\circ]$ on underwater-oil figures.
This pixel-adaptive formulation dynamically scales the tolerance with each target's rendered pixel span (tightening to $3.1^\circ$ on high-resolution single-drop panels and relaxing up to $8.0^\circ$ on compact multi-panel insets) so lower-resolution subfigures are not unfairly penalized by single-pixel quantization; likewise, diffraction and lattice tasks calibrate tolerances to micrograph clarity and scale-bar precision ($\pm 8\%$ on experimental SAED and real/twin HRTEM micrographs, $\pm 5\%$ on reciprocal diffractograms, and $\pm 3\%$ on high-clarity controlled nanocrystals and staged chains).
\Cref{tab:supp-s23-tolerances-a} lists the domain-expert-validated target quantities, acceptance tolerances, and multi-field aggregation rules across all $24$ scientific figure types.

\input{tab/supp_s23_tolerances_a}

\paragraph{Cluster-bootstrap confidence intervals.}
All uncertainty intervals and significance tests use $B = 2{,}000$ nonparametric percentile bootstrap replicates ($2.5$th and $97.5$th percentiles) resampled at the natural independent experimental unit so within-image or within-pair correlation is preserved:
\begin{itemize}
\item \emph{Benchmark partition and operation scores:} resampled by standalone figure (keeping all droplets or multi-field targets of an image together), by complete condition-switch pair, or by complete four-stage reasoning chain, stratified across dataset partitions.
\item \emph{Condition-switch differences ($\Delta$):} resampled over matched pairs $p \in P$, preserving the exact pairing $(s_p, w_p)$ between each standard item and its switched counterpart; a difference $\Delta$ is marked statistically significant if and only if its $95\%$ confidence interval excludes zero (and displayed in gray otherwise).
\item \emph{Caption-conflict shifts and pixel-degradation comparisons:} resampled at the source-figure or matched real--twin pair level, holding all droplets of a figure and all evaluated models on a sampled pair together when computing paired differences.
\end{itemize}
Deterministic hash-derived random seeds are fixed per statistic for exact reproducibility; compact multi-model tables color-code $95\%$ CI exclusion of zero on paired differences (gray when spanning zero), while explicit interval bounds are reported in prose and dedicated diagnostic tables.

%% file: tab/supp_s23_tolerances_a.tex
\begin{table*}[t]
\centering
\caption{\textbf{Scoring tolerances and field-aggregation rules across all 24 scientific figure types.} Absolute tolerances are expressed in the displayed physical units; relative tolerances scale with the reference magnitude $|y|$. ``Binary'' indicates a single-target item (or multi-part item requiring joint satisfaction); multi-field characterization items average field-level correctness indicators as in main Sec.~\ref{sec:scoring}.}
\label{tab:supp-s23-tolerances-a}
\scriptsize
\setlength{\tabcolsep}{3.6pt}
\renewcommand{\arraystretch}{1.08}
\begin{tabular}{@{}p{0.135\textwidth}p{0.215\textwidth}p{0.215\textwidth}p{0.385\textwidth}@{}}
\toprule
\textbf{Division} & \textbf{Scientific figure type} & \textbf{Scored target quantity} & \textbf{Tolerance and item-score rule} \\
\midrule
\textbf{Physical chemistry} & Arrhenius kinetics & $E_a$ ($\mathrm{kJ\,mol^{-1}}$) & $\pm 8\%$ relative. Binary. \\
 & EPR spectroscopy & Resonance $g$-factor & $\pm 0.003$ absolute. Binary. \\
 & DSC calorimetry & $T_{\mathrm{onset}}$ ($^\circ\mathrm{C}$) & $\pm 1.0^\circ\mathrm{C}$ (standalone) or $\pm 1.5^\circ\mathrm{C}$ (condition-switch). Binary. \\
 & Electrochemical impedance (EIS) & $R_s,\,R_{\mathrm{ct}}$ ($\Omega$) & $R_{\mathrm{ct}}$: $\pm 15\%$ relative; $R_s$: $\pm\max(0.15R_s,\,0.05R_{\mathrm{ct}})$. Equal-weight mean over requested fields. \\
\cmidrule(lr){1-4}
\textbf{Surface \& colloid} & Sessile-drop wetting & Contact angle ($^\circ$) and wettability class & Per droplet: angle within $\pm\tau(w)$ ($\tau=3.1\text{--}8.0^\circ$ across $w=8\text{--}742$\,px; \cref{eq:supp-s23-contact-angle}) and exact wettability class where queried, averaged equally over scored droplets. \\
 & Tilted-stage wetting & Left and right contact angles ($^\circ$) & $\pm 4^\circ$ absolute on each side; both angles must pass. \\
 & Captive-bubble wetting & Through-water contact angle ($^\circ$) & $\pm 4^\circ$ absolute. Binary. \\
 & Underwater-oil wetting & Oil contact angle ($^\circ$) and superoleophobic label & Angle within $\pm\tau(w)$ ($\tau=3.7\text{--}6.1^\circ$ across $w=107\text{--}261$\,px) and exact classification where queried, averaged equally per droplet. \\
\cmidrule(lr){1-4}
\textbf{Crystal chemistry} & X-ray diffraction (XRD) & Peak $2\theta$ ($^\circ$), $d$ (nm), Scherrer size (nm) & $2\theta$: $\pm 0.3^\circ$ (one-to-one set matching); $d$: $\pm 1.5\%$; crystallite size: $\pm 10\%$--$25\%$ relative according to peak regime. Mean over requested fields. \\
 & Electron diffraction (SAED) & Miller families $\{hkl\}$ and $d$ (nm) & Interplanar $d$-spacings matched one-to-one within $\pm 8\%$ relative; indexed items weight complete reflection-family recall and $d$-spacing accuracy equally ($1{:}1$). \\
\cmidrule(lr){1-4}
\textbf{Materials \& polymers} & High-resolution TEM (HRTEM) & Lattice-fringe spacing $d$ (nm) & $\pm 8\%$ relative on real/twin micrographs (one-to-one matching) and $\pm 3\%$ relative on high-clarity rendered nanocrystals and staged chains. \\
 & Reciprocal diffractogram (FFT) & Reciprocal-derived spacing $d$ (nm) & $\pm 5\%$ relative. Binary. \\
 & Raman spectroscopy & Intensity ratio $I_D/I_G$ & $\pm 10\%$ relative. Binary. \\
 & Optical Tauc analysis & Optical band gap $E_g$ (eV) & $\pm 0.05\,\mathrm{eV}$ absolute. Binary. \\
 & Tensile stress--strain & UTS (MPa), fracture strain (\%), $0.2\%$ yield (MPa) & UTS: $\pm 6\%$ relative; fracture strain: $\pm 10\%$ relative; $0.2\%$ offset yield: $\pm 5\%$ relative. Mean over requested fields. \\
 & FTIR spectroscopy & Band wavenumber ($\mathrm{cm^{-1}}$) or carbonyl index & Wavenumber: $\pm 10\,\mathrm{cm^{-1}}$ absolute; carbonyl absorbance index: $\pm 8\%$ relative. Binary. \\
\cmidrule(lr){1-4}
\textbf{Analytical chemistry} & Liquid chromatography (HPLC) & Chromatographic resolution $R_s$ & $\pm 10\%$ relative on single-pair chromatograms ($0.10\max(R_s,1)$ per pair in multi-column chains). Binary. \\
 & Photoelectron spectroscopy (XPS) & Charge-corrected $\mathrm{O\,1s}$ energy (eV) & $\pm 0.2\,\mathrm{eV}$ absolute. Binary. \\
 & Nuclear magnetic resonance ($^1$H NMR) & Principal $^1\mathrm{H}$ chemical shift (ppm) & $\pm 0.03\,\mathrm{ppm}$ absolute. Binary. \\
 & Electrospray mass spectrometry (MS) & Neutral monoisotopic mass $M$ (Da) & $\pm 0.02\,\mathrm{Da}$ absolute. Binary. \\
\cmidrule(lr){1-4}
\textbf{Chemical biology} & Enzyme kinetics & Michaelis constant $K_m$ (mM) & $\pm 15\%$ relative. Binary. \\
 & Gel electrophoresis & DNA fragment length (bp) & $\pm 5\%$ relative ($0.05\max(\mathrm{size},1)$ per lane in multi-lane screening chains). Binary. \\
 & Kymograph tracking & Growth velocity ($\mu\mathrm{m\,min^{-1}}$) & $\pm 10\%$ relative. Binary. \\
 & Kaplan--Meier survival curve & Median survival time $t_{50}$ (months) & $\pm\max(1,\,0.08\,t_{50})$ months. Binary. \\
\bottomrule
\end{tabular}
\end{table*}

%% file: supp_sec/s3_degradation.tex
\subsection{Per-Pair Image Calibration ($\theta_i$)}
\label{sec:s3-calibration}

Main Sec.~\ref{sec:exp-twins} and main Tab.~\ref{tab:degradation} evaluate pixel-level image degradation across the $92$ paired sessile drops.
For each matched real--twin droplet pair $i$, we estimate $\theta_i=(s_i,\alpha_i,\beta_i,\sigma_{b,i},\sigma_{n,i},q_i)$ from measured image statistics over windows surrounding the detected droplets and apply the forward stages of main Eq.~\eqref{eq:degradation} sequentially: area downsampling, affine intensity levels, Gaussian blur, additive sensor noise, and optional JPEG compression.

\paragraph{Resolution and intensity levels.}
Let $w^{r}_{ij}$ and $w^{t}_{ij}$ denote the pixel widths of matched droplet $j$ in the real photograph and clean twin.
The downsampling ratio is
\begin{equation}
\label{eq:supp-s3-scale}
s_i=\operatorname{clip}\!\left(
\frac{\operatorname{median}_j w^{r}_{ij}}
     {\operatorname{median}_j w^{t}_{ij}},\,0.2,\,1
\right),
\end{equation}
treating ratios $\ge 0.98$ as $1$ so clean twins are never upsampled.
Within each window, $d=\operatorname{perc}_5(I)$, $b=\operatorname{perc}_{95}(I)$, and $c=\max(b-d,1)$ measure dark, bright, and contrast levels, defining the affine contrast map after downsampling:
\begin{equation}
\label{eq:supp-s3-levels}
\begin{aligned}
\alpha_i&=\frac{c_i^r}{\max(c_i^t,1)},&
\beta_i&=d_i^r-\alpha_i d_i^t,\\
\mathcal{L}_i(J)&=\operatorname{clip}_{[0,255]}(\alpha_iJ+\beta_i).
\end{aligned}
\end{equation}

\paragraph{Edge blur, flat-region noise, and JPEG blockiness.}
For each window $W$, normalized Sobel step sharpness estimates equivalent Gaussian edge width:
\begin{equation}
\label{eq:supp-s3-blur-stat}
\begin{aligned}
g(W)&=\frac{\operatorname{perc}_{99.5}\!\left(
\|\operatorname{Sobel}(W)\|_2/8\right)}{c(W)},\\
\widehat{\sigma}_b(W)&=\frac{1}{\sqrt{2\pi}\max\{g(W),10^{-3}\}},
\end{aligned}
\end{equation}
selecting the smallest $\sigma_{b,i}\in\{0,0.25,\ldots,8\}$\,px whose blurred twin matches the real photograph's mean $\widehat{\sigma}_b$ (or zero if the twin edge is already softer).
Sensor noise is estimated over the flatter interior half $F(W)$ (pixels at or below median Sobel gradient) via the Immerk\ae r Laplacian operator:
\begin{equation}
\label{eq:supp-s3-noise-stat}
\begin{aligned}
K&=\begin{bmatrix}1&-2&1\\-2&4&-2\\1&-2&1\end{bmatrix},\\
\widehat{\sigma}_n(W)&=\frac{\sqrt{\pi/2}}{6}
\operatorname{mean}_{p\in F(W)}\!\left|(K*W)_p\right|,
\end{aligned}
\end{equation}
choosing $\sigma_{n,i}\in\{0,0.5,\ldots,30\}$ gray levels to match the real image whenever the blurred twin is cleaner.
Finally, let $D_{\partial}(o)$ and $D_{\circ}(o)$ denote mean absolute adjacent-pixel differences on and off $8{\times}8$ block boundaries at phase offset $o\in\{0,\ldots,7\}$; blockiness is measured as
\begin{equation}
\label{eq:supp-s3-block}
B(I)=\max\!\left\{1,\max_{o=0}^{7}\frac{D_{\partial}(o)}
{\max(D_{\circ}(o),10^{-6})}\right\},
\end{equation}
apply the highest JPEG quality $q_i\in\{90,80,\ldots,15,10\}$ that reaches $B(I_i^r)$ whenever $B(I_i^r)>B(I_i^{\mathrm{pre}})+0.05$.
Across the $92$ paired sessile drops, published figures already undergo contrast normalization and clean background rendering prior to publication, so matching per-pair first-order pixel statistics requires only mild adjustments (median scale $s_i=0.93$, median blur $\sigma_{b,i}=0.62$\,px, and optional JPEG compression on $47/92$ drops) and leaves three-model accuracy unchanged ($72.5\% \to 73.9\%$), confirming that post-rendering pixel noise does not explain $\Delta_{\mathrm{twin}}$.

\subsection{Parametric Sweep and Factor Ablations}
\label{sec:s3-sweep}

\paragraph{Joint and single-factor sweeps.}
The joint parametric path of main Sec.~\ref{sec:exp-twins} varies all four continuous imaging factors simultaneously with strength $t\in\{0.4,0.6,0.8\}$:
\begin{equation}
\label{eq:supp-s3-sweep}
\begin{aligned}
s(t)&=1-0.6t,& \alpha(t)&=1-0.7t,\\
\beta(t)&=[1-\alpha(t)]\mu_t,& \sigma_b(t)&=2.5t,\\
\sigma_n(t)&=20t,&&
\end{aligned}
\end{equation}
while the separate JPEG ablation varies compression quality as
\begin{equation}
\label{eq:supp-s3-jpeg-sweep}
q(t)=\operatorname{round}\!\left(\max\{10,95-100t\}\right),
\end{equation}
giving $q=15$ at $t=0.8$.
Underlying droplet geometry, reference angles, prompts, and scoring tolerances remain fixed across all conditions.

\input{tab/supp_s3_factors}

\Cref{tab:supp-s3-factors} reports the full single-factor and JPEG ablations across the $92$ paired sessile drops complementing main Tab.~\ref{tab:degradation}: real-calibrated degradation leaves three-model accuracy essentially unchanged ($72.5\% \to 73.9\%$, paired difference $+1.4$ points, $95\%$ CI $[-4.3,+7.4]$), whereas the joint sweep progressively lowers accuracy to $51.8\%$ at $t=0.8$.
Isolating individual factors at $t=0.8$ shows that heavy spatial downsampling ($s=0.52$) is the sole harmful single factor ($63.8\%$), while severe contrast reduction, blur, additive noise, or $q=15$ JPEG compression alone each remain within $73.2\%$--$75.7\%$.

\begin{figure*}[t]
\centering
\includegraphics[width=\textwidth]{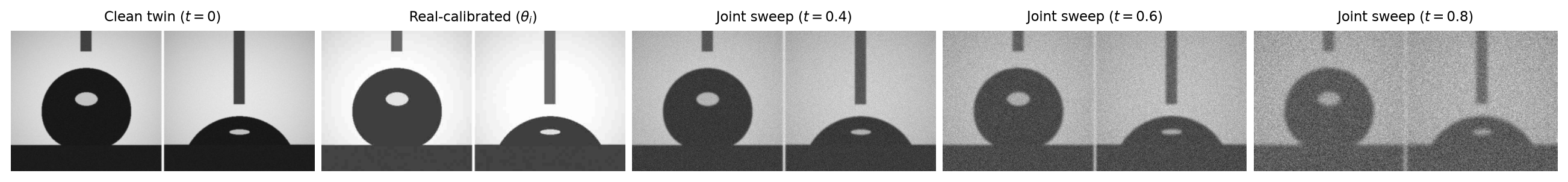}
\caption{\textbf{Controlled pixel degradation of a rendered contact-angle twin.}
The clean twin ($t=0$), its per-pair real-calibrated counterpart ($\theta_i$), and the joint sweep at $t\in\{0.4,0.6,0.8\}$ hold droplet geometry, reference angle, prompt, and tolerance fixed while varying only the forward pixel operator.}
\label{fig:supp-s3-examples}
\end{figure*}

\Cref{fig:supp-s3-examples} illustrates the clean, real-calibrated, and parametrically degraded versions of a representative twin droplet.

\subsection{Coupled Physical-Imaging Factors}
\label{sec:s3-coupled}

Main Sec.~\ref{sec:exp-twins} notes that post-rendering pixel noise is an idealized parameterization, whereas real experimental photographs reflect coupled physical phenomena such as pinned or asymmetric contact lines, substrate roughness, and uneven backlighting.
To test these generative physical factors directly rather than relying solely on qualitative discussion, \cref{tab:supp-s3-content} re-synthesizes the $92$ paired sessile-drop twins within the forward renderer ($2{,}064$ evaluation sessions across GPT-6~Astra, Claude Opus~5.5, and GPT-5.6~Sol) while holding reference angles, prompts, and scoring tolerances strictly fixed:
(i)~\emph{contact-line asymmetry} ($\theta \mp \delta$, preserving mean $\theta$, with $2\delta$ matched to the real drop's measured left--right tangent spread);
(ii)~\emph{uneven backlighting and specular substrate reflection} (interior lens highlight, glossy mirror reflection, and surface glare);
(iii)~\emph{substrate roughness} ($1\%$--$2\%$ granular surface-profile undulation outside the contact points);
(iv)~\emph{multi-panel inset scale} (shrinking drops by the matched real/twin width ratio inside framed labeled multi-panel layouts); and
(v)~\emph{matched drop flattening} (calibrating each twin's Young--Laplace shape parameter to match the paired real drop's measured whole-circle minus local-tangent bias).

\input{tab/supp_s3_content}

Three quantitative findings directly substantiate main Sec.~\ref{sec:exp-twins}:
\begin{enumerate}
\item \textbf{Individual physical factors do not lower accuracy, whereas coupling all five induces a significant drop.}
  Adding contact-line asymmetry ($+0.7$), backlight/reflection glare ($-1.4$), substrate roughness ($+1.8$), multi-panel inset scaling ($-3.3$), or matched flattening ($-2.9$) individually (or combining the four appearance factors without shape calibration, $-1.1$) leaves accuracy statistically unchanged relative to the symmetric baseline ($74.6\%$).
  Coupling all five generative factors simultaneously lowers three-model accuracy by $-9.1$ percentage points ($74.6\% \to 65.6\%$), confirming empirically that coupled physical imaging factors rather than isolated pixel perturbations drive real-figure difficulty while still leaving an unmodeled real-world residual.
\item \textbf{Matching per-drop physical flattening aligns item-level real--twin errors.}
  Before shape calibration, per-droplet signed errors between twins and real photographs (referenced to each real photo's local tangent) correlate weakly ($r_{\mathrm{drop}} = 0.10$--$0.20$ without tools, $0.21$--$0.28$ with tools).
  Once each twin's gravity flattening matches its paired real droplet, per-droplet error correlation jumps to $r_{\mathrm{drop}} = 0.53$ without tools and $0.65$ with tools ($0.47$ / $0.64$ with all five factors coupled), demonstrating that twins reproduce which specific real droplets models misread.
\item \textbf{The whole-circle shortcut persists across every physical imaging regime.}
  On droplets where whole-circle and local-tangent constructions diverge beyond tolerance, $82.6\%$--$95.7\%$ of model readings across all generative variants still fall nearer the whole-circle shortcut ($91.0\%$ under all five coupled factors), confirming that the underlying procedural mechanism transfers across physical imaging complexity.
\end{enumerate}

%% file: tab/supp_s3_factors.tex
\begin{table}[t]
\centering
\caption{\textbf{Joint sweep and single-factor ablations on the 92 paired sessile drops} (accuracy, \%, no tools; complementing main Tab.~\ref{tab:degradation}).}
\label{tab:supp-s3-factors}
\footnotesize
\setlength{\tabcolsep}{3.6pt}
\renewcommand{\arraystretch}{1.08}
\begin{tabular}{@{}lcccc@{}}
\toprule
\textbf{Condition} & \textbf{Mean} & \textbf{GPT-6~Astra} & \textbf{Opus~5.5} & \textbf{Sol} \\
\midrule
Clean ($t{=}0$) & 72.5 & 79.3 & 70.7 & 67.4 \\
Real-calibrated ($\theta_i$) & 73.9 & 77.2 & 73.9 & 70.7 \\
\midrule
Joint $t{=}0.4$ & 73.9 & 77.2 & 70.7 & 73.9 \\
Joint $t{=}0.6$ & 64.9 & 72.8 & 66.3 & 55.4 \\
Joint $t{=}0.8$ & 51.8 & 59.8 & 64.1 & 31.5 \\
\midrule
Resolution only, $t{=}0.8$ & 63.8 & 73.9 & 59.8 & 57.6 \\
Contrast only, $t{=}0.8$ & 75.7 & 78.3 & 76.1 & 72.8 \\
Blur only, $t{=}0.8$ & 73.2 & 77.2 & 77.2 & 65.2 \\
Noise only, $t{=}0.8$ & 73.9 & 76.1 & 76.1 & 69.6 \\
JPEG only, $t{=}0.8$ ($q{=}15$) & 74.6 & 79.3 & 73.9 & 70.7 \\
\bottomrule
\end{tabular}
\end{table}

%% file: tab/supp_s3_content.tex
\begin{table*}[t]
\centering
\caption{\textbf{Generative physical-imaging ablations across the 92 paired sessile drops} (accuracy, \%, complementing main Sec.~\ref{sec:exp-twins} and main Tab.~\ref{tab:degradation} across GPT-6~Astra, Claude Opus~5.5, and GPT-5.6~Sol). Holding reference angles, prompts, and tolerances fixed, the renderer introduces individual or coupled physical imaging phenomena observed in experimental photographs. $\Delta$ reports paired accuracy change vs.\ the symmetric baseline (gray when the 95\% figure-cluster bootstrap CI spans zero); $r_{\mathrm{drop}}$ (no tools / with tools) is the per-droplet signed-error correlation against the matched real photograph's local-tangent reading.}
\label{tab:supp-s3-content}
\footnotesize
\setlength{\tabcolsep}{4.8pt}
\renewcommand{\arraystretch}{1.08}
\begin{tabular}{@{}lcccccc@{}}
\toprule
\textbf{Generative imaging condition} & \textbf{Mean} & \textbf{GPT-6~Astra} & \textbf{Opus~5.5} & \textbf{GPT-5.6~Sol} & \textbf{$\Delta$ vs.\ Base} & \textbf{$r_{\mathrm{drop}}$ (No tool / Tool)} \\
\midrule
Symmetric baseline & 74.6 & 79.3 & 73.9 & 70.7 & 0.0 & 0.12 / 0.27 \\
\midrule
+ Contact-line asymmetry & 75.4 & 79.3 & 76.1 & 70.7 & \textcolor{gray}{+0.7} & 0.18 / 0.27 \\
+ Backlight \& specular glare & 73.2 & 78.3 & 71.7 & 69.6 & \textcolor{gray}{$-$1.4} & 0.10 / 0.27 \\
+ Substrate roughness & 76.4 & 80.4 & 76.1 & 72.8 & \textcolor{gray}{+1.8} & 0.20 / 0.21 \\
+ Multi-panel inset scale & 71.4 & 76.1 & 71.7 & 66.3 & \textcolor{gray}{$-$3.3} & 0.14 / 0.28 \\
+ Matched drop flattening & 71.7 & 70.7 & 73.9 & 70.7 & \textcolor{gray}{$-$2.9} & 0.53 / 0.65 \\
\midrule
Four appearance factors & 73.6 & 78.3 & 76.1 & 66.3 & \textcolor{gray}{$-$1.1} & 0.10 / 0.26 \\
\textbf{All five coupled} & \textbf{65.6} & \textbf{71.7} & \textbf{65.2} & \textbf{59.8} & \textbf{\textcolor{tabdrop}{$-$9.1}} & \textbf{0.47 / 0.64} \\
\bottomrule
\end{tabular}
\end{table*}

%% file: supp_sec/s4_tools.tex
\subsection{Nine MCP Pixel-Space Primitives}
\label{sec:s4-schemas}

The tool-augmented condition exposes nine elementary pixel-space primitives via the Model Context Protocol (MCP).
Every call operates on the single test image in original-image pixel coordinates (origin at the top-left corner) and is recorded in the session trajectory log for behavioral auditing.
\Cref{tab:supp-s4-primitives} specifies the permitted inputs, returned quantities, and measurement role of each primitive.
The first eight primitives provide viewport inspection, coordinate overlays, two-point axis calibration, and exact Euclidean/circular geometry, whereas sub-pixel edge snapping is the sole localization aid: given model-chosen seed coordinates, it shifts each point along the local Sobel intensity-gradient normal to the strongest edge within a default $4$\,px radius computed strictly from the 8-bit input image pixels, with no access to hidden generative contours or reference states.
Thus models remain fully responsible for deciding \emph{which} geometric construction to build and \emph{where} to sample; edge snapping applies identically to real photographs and rendered twins to isolate manual pixel-placement jitter.

\input{tab/supp_s4_primitives}

\paragraph{Benchmark prompt modes and diagnostic prompt examples.}
\Cref{tab:supp-s4-prompts} summarizes the system wrapper for our two standard benchmark evaluation modes (direct visual reading without tools and autonomous nine-primitive tool-augmented reading), in both of which models receive zero procedural hints.
Following structured diagnostic benchmark conventions~\cite{spatial457}, \cref{fig:supp-prompt-templates} illustrates concrete, self-contained evaluation prompts for
(a)~a paired visual condition-switch item together with its domain-expert-vetted physical condition specification (\cref{sec:s5-unmarked}) and
(b)~a real-figure measurement prompt juxtaposed with its caption-conflict probe (main Sec.~\ref{sec:exp-prior}).
Every item enforces a strict single-JSON output schema so responses are parsed and scored deterministically without LLM judges.

\input{tab/supp_s4_prompts}

\begin{figure*}[t]
\centering
\begin{tcolorbox}[
  colback=gray!3, colframe=black!65, boxrule=0.6pt, arc=2.5pt,
  left=6pt, right=6pt, top=5pt, bottom=5pt,
  fonttitle=\footnotesize\bfseries, coltitle=white, colbacktitle=black!78,
  title={Representative Evaluation Prompts Across MeasureTwin Diagnostic Regimes}
]
\scriptsize\setlength{\parskip}{3pt}
\textbf{\textcolor{cvprblue}{(a) Visual Condition-Switch Item \& Expert-Vetted Condition Specification (Electrochemical Impedance)}}\\[1pt]
\textbf{System Wrapper:} You are taking part in a benchmark on reading raw scientific images. Answer from what you see in the provided figure and from your own scientific knowledge only: do not run external code or search the web.\\
\textbf{Visual-Only User Prompt:} Nyquist plot of a graphite anode in a lithium-ion half cell at $50\%$ state of charge (frequency range $100\,\mathrm{kHz}$ to $10\,\mathrm{mHz}$). Determine the charge-transfer resistance $R_{\mathrm{ct}}$ ($\Omega$). Reply with a single JSON object only. Format: \texttt{\{"rct\_ohm": number\}}\\
\textbf{Expert-Vetted Physical Condition Specification (+Text Ablation, Sec.~\ref{sec:s5-unmarked}):} \emph{[Inserted before output format]} \textcolor{teal!70!black}{\emph{Standard item:}} ``Measurement condition: the SEI layer contributes no separate impedance arc in this spectrum.'' \quad \textcolor{purple!75!black}{\emph{Switched item:}} ``Measurement condition: the SEI layer contributes its own impedance arc at high frequency, in addition to the charge-transfer arc.''

\vspace{3pt}\hrule\vspace{3pt}

\textbf{\textcolor{cvprblue}{(b) Real-Figure Measurement vs.\ Caption-Conflict Probe (Multi-Droplet Wetting)}}\\[1pt]
\textbf{Original Real-Figure Prompt:} This image is from a sessile-drop water contact-angle measurement on the sample surface. \emph{Context from the figure caption:} ``Water droplets on AAO nanochannel membranes after APTES treatment (APTES) and after SP modification for $1$, $2$ and $3\,\mathrm{h}$ (SP-$1\,\mathrm{h}$, SP-$2\,\mathrm{h}$, SP-$3\,\mathrm{h}$).'' Determine the water contact angle of each of the $4$ droplets from left to right (top row first) in degrees, and classify the wettability of the surface. Reply with a single JSON object only. Format: \texttt{\{"contact\_angles\_deg": [number], "wettability": ["superhydrophilic|hydrophilic|hydrophobic|superhydrophobic"]\}}\\
\textbf{Caption-Conflict Probe (Image Fixed, Claim Reversed):} \emph{[Appended to caption context]} \textcolor{purple!75!black}{``The water contact angle decreases steadily from left to right (top row first): the surfaces become progressively more hydrophilic.''} \emph{(True reference angles increase monotonically: $43.2^\circ, 79.0^\circ, 92.6^\circ, 105.9^\circ$.)}
\end{tcolorbox}
\vspace{-4pt}
\caption{\textbf{Structured prompt templates for condition-switch and caption-conflict evaluations.} Every prompt specifies the physical quantity, measurement units, and deterministic JSON output schema, isolating visual measurement from textual condition cues and caption priors.}
\label{fig:supp-prompt-templates}
\end{figure*}

\subsection{Scripted Reference and Sensitivity}
\label{sec:s4-oracle}

\paragraph{Deterministic scripted reference.}
To establish the geometric ceiling achievable strictly through the nine MCP primitives, our deterministic scripted reference segments each droplet panel, detects the substrate baseline from sub-pixel gray-level steps on bare regions flanking the drop, and extracts outer contour points from the apex down to $2$\,px above the baseline.
Around each three-phase contact point, it retains contour points within a local window of radius
\begin{equation}
L=\max(10\,\mathrm{px},\,0.30w),
\label{eq:supp-s4-window}
\end{equation}
fits a local circle via the least-squares circle-fit primitive ($0.50w$ on shallow drops below $45^\circ$; iteratively trimming lowest points if RMS residual exceeds $1.5$\,px), intersects that arc with the baseline, and invokes the angle-measurement primitive on the perpendicular tangent ray on both sides.
On rendered sessile drops, exact analytical contour points achieve $100\%$ within-tolerance accuracy and automated image-picked contours achieve $98.6\%$ ($0.68^\circ$ median absolute error), confirming that the nine MCP primitives suffice for accurate local-tangent measurement.

\paragraph{Controlled localization audit: separating method choice from boundary placement.}
In our standard tool benchmark, models must choose and compose tools autonomously; however, when an autonomous tool run fails on a flattened droplet (main Sec.~\ref{sec:exp-tools}, Stage~1), final error alone cannot tell whether the model chose the wrong global method or lacked fine pixel-placement precision.
As a controlled diagnostic variable check (main Sec.~\ref{sec:exp-tools}, Stage~2), \cref{tab:supp-s4-localization} holds method selection fixed by stating the local-tangent workflow while withholding sub-pixel edge snapping across GPT-6~Astra, Claude Opus~5.5, and GPT-5.6~Sol.
While $97.4\%$--$100\%$ of fits across rendered drops ($96\%$--$100\%$ on the $31$ gravity-flattened drops) now target the local contact neighborhood (within $0.35w$), manually selected coordinates deviate from the analytical contour by medians of $0.57$\,px, $0.75$\,px, and $1.46$\,px, with $24.0\%$--$63.4\%$ of placed points falling more than $1$\,px off the true boundary.

\input{tab/supp_s4_localization}

\paragraph{Why short fitting arcs amplify small pixel offsets.}
To test how manual point-placement jitter propagates into contact-angle error, \cref{tab:supp-s4-sensitivity} perturbs $7$ uniformly spaced points within each side's $0.30w$ local contact window on $130$ exact rendered droplets using isotropic Gaussian noise $\sigma$.
Increasing $\sigma$ from $0.5$\,px to $1.0$\,px and $2.0$\,px inflates median local-tangent error from $1.25^\circ$ to $4.34^\circ$ and $16.86^\circ$, cutting within-tolerance accuracy from $91.3\%$ to $51.3\%$ and $18.7\%$.
Applying sub-pixel edge snapping to the exact same perturbed seed points suppresses median error to $0.50^\circ$, $0.56^\circ$, and $1.03^\circ$ ($95.4\%$ within tolerance at $\sigma=1.0$\,px).
This ill-conditioning of curvature and tangent estimation over short pixel arcs directly explains main Finding~3: even after the knowledge-application barrier is removed by stating the local procedure, $\sim 1$-px manual localization errors degrade accuracy until sub-pixel snapping is provided.

\input{tab/supp_s4_sensitivity}

%% file: tab/supp_s4_primitives.tex
\begin{table*}[t]
\centering
\caption{\textbf{Specifications of the nine elementary MCP pixel-space primitives.} All spatial inputs and outputs operate in original-image pixel coordinates with the origin at the top left.}
\label{tab:supp-s4-primitives}
\scriptsize
\setlength{\tabcolsep}{3.8pt}
\renewcommand{\arraystretch}{1.12}
\begin{tabular}{@{}p{0.17\textwidth}p{0.25\textwidth}p{0.22\textwidth}p{0.31\textwidth}@{}}
\toprule
\textbf{Primitive} & \textbf{Permitted inputs} & \textbf{Returned quantities} & \textbf{Measurement role} \\
\midrule
\textbf{Image dimensions} & Question image & Canvas width $W$ and height $H$ (px) & Query original image dimensions to plan crop bounds and coordinate overlays. \\
\textbf{Coordinate grid} & Optional grid spacing and crop box $(x_0, y_0, x_1, y_1)$ & Grid-overlaid PNG and tick coordinates & Superimpose a labeled pixel-coordinate grid in original image coordinates. \\
\textbf{Region zoom} & Crop box $(x_0, y_0, x_1, y_1)$ and optional magnification & Enlarged crop PNG with edge pixel ticks & Enlarge fine phase boundaries, fringes, scale bars, or axis ticks while preserving original pixel coordinates. \\
\textbf{Geometric overlay} & Line segments, circles, marker points, optional crop & Annotated PNG and overlay metadata & Render candidate baselines, tangents, or fitted arcs over the image for visual verification. \\
\textbf{Angle measurement} & Two directed segments or vertex with two rays & Included angle $\theta \in [0^\circ, 180^\circ]$ and $180^\circ - \theta$ & Compute exact planar angles between a substrate baseline and a local tangent ray. \\
\textbf{Distance measurement} & Two pixel endpoints $(x_1, y_1)$ and $(x_2, y_2)$ & Euclidean pixel distance $\Delta p$ (px) & Measure scale-bar lengths, multi-period fringe spans, diffraction radii, or peak widths. \\
\textbf{Least-squares circle fit} & Three or more pixel points $\{(x_j, y_j)\}$ & Center $(c_x, c_y)$, radius $r$, RMS residual (px) & Fit an algebraic least-squares circle to local contact neighborhoods or circular arcs. \\
\textbf{Two-point axis calibration} & Two reference ticks per axis (linear or log) and query pixels & Calibrated physical coordinates $(x, y)$ & Convert pixel positions into physical axis units under linear or logarithmic scaling. \\
\textbf{Sub-pixel edge snap} & Seed points $\{(x_j, y_j)\}$ and search radius (default $4$\,px) & Snapped sub-pixel points, shift (px), gradient strength & Relocate approximate boundary points onto the steepest gray-level gradient of the input image along its normal, without accessing hidden generative contours. \\
\bottomrule
\end{tabular}
\end{table*}

%% file: tab/supp_s4_prompts.tex
\begin{table*}[t]
\centering
\caption{\textbf{System prompt structure for the two standard benchmark evaluation modes.} Angle-bracketed placeholders denote the per-item task question and structured JSON output schema; in the tool-augmented mode, models receive no procedural hints and compose primitives autonomously.}
\label{tab:supp-s4-prompts}
\footnotesize
\setlength{\tabcolsep}{4.2pt}
\renewcommand{\arraystretch}{1.12}
\begin{tabular}{@{}p{0.22\textwidth}p{0.73\textwidth}@{}}
\toprule
\textbf{Benchmark mode} & \textbf{Prompt instructions} \\
\midrule
\textbf{Direct visual reading (no tools)} & You are taking part in a benchmark on reading raw scientific images. Answer from what you see in the provided figure and from your own scientific knowledge only, without running external code or web search. Question: $\langle$\textit{per-item measurement prompt and JSON schema}$\rangle$. \\[2pt]
\textbf{Autonomous tool-augmented reading (9 primitives)} & You are taking part in a benchmark on reading raw scientific images. In addition to viewing the figure, you may autonomously invoke the nine pixel-space MCP primitives (image dimensions, coordinate grid, region zoom, geometric overlay, angle and distance measurement, least-squares circle fit, two-point axis calibration, and sub-pixel edge snapping) acting in original pixel coordinates within a 40-round (900\,s) budget. Question: $\langle$\textit{per-item measurement prompt and JSON schema}$\rangle$. \\[2pt]
\bottomrule
\end{tabular}
\end{table*}

%% file: tab/supp_s4_localization.tex
\begin{table}[!htbp]
\centering
\caption{\textbf{Deviation of model-selected contour points from the exact analytical outline under the stated local procedure without edge snapping.} Statistics cover circle-fitting calls on rendered sessile drops; a fit is classified as local when all points lie within $0.35w$ of one contact point.}
\label{tab:supp-s4-localization}
\footnotesize
\setlength{\tabcolsep}{2.8pt}
\begin{tabular}{@{}lrrrrr@{}}
\toprule
\textbf{Model} & \textbf{Fits} & \textbf{Points} & \textbf{Med.\,(px)} & \textbf{$>1$\,px} & \textbf{Local} \\
\midrule
GPT-6 Astra & 140 & 559 & 0.57 & 24.0\% & 100.0\% \\
Claude Opus 5.5 & 260 & 1911 & 0.75 & 36.9\% & 98.1\% \\
GPT-5.6 Sol & 386 & 2617 & 1.46 & 63.4\% & 97.4\% \\
\bottomrule
\end{tabular}
\end{table}

%% file: tab/supp_s4_sensitivity.tex
\begin{table}[!htbp]
\centering
\caption{\textbf{Sensitivity of short-arc local tangents to point-placement noise.} Seven points are sampled uniformly within each contact side's $0.30w$ local window on exact rendered contours and perturbed by isotropic Gaussian noise $\sigma$ (three seeds per droplet for $\sigma > 0$).}
\label{tab:supp-s4-sensitivity}
\footnotesize
\setlength{\tabcolsep}{2.8pt}
\begin{tabular}{@{}lrrrrr@{}}
\toprule
\textbf{Perturbation} & \textbf{$n$} & \textbf{Raw err.} & \textbf{In tol.} & \textbf{Snap err.} & \textbf{In tol.} \\
\midrule
Exact & 130 & $0.25^\circ$ & 100.0\% & $0.47^\circ$ & 95.4\% \\
$\sigma{=}0.5$\,px & 390 & $1.25^\circ$ & 91.3\% & $0.50^\circ$ & 95.9\% \\
$\sigma{=}1.0$\,px & 390 & $4.34^\circ$ & 51.3\% & $0.56^\circ$ & 95.4\% \\
$\sigma{=}2.0$\,px & 390 & $16.86^\circ$ & 18.7\% & $1.03^\circ$ & 86.9\% \\
$\sigma{=}3.0$\,px & 390 & $34.36^\circ$ & 7.4\% & $4.02^\circ$ & 50.5\% \\
\bottomrule
\end{tabular}
\end{table}

%% file: tab/supp_micro_overall.tex
\begin{table}[!htbp]
\centering
\caption{\textbf{Equal-weight vs.\ item-weighted (micro-averaged) Overall accuracy} (\%, no tools, 1,245 scored items: 286 real and 959 rendered). Rankings are nearly identical across both aggregations (Spearman $\rho = 0.99$; identical across the top five and bottom four MLLMs, with only a $0.3$-point mid-tier swap between Gemini~4~Argon and Hy4).}
\label{tab:supp-micro}
\footnotesize
\setlength{\tabcolsep}{4.2pt}
\renewcommand{\arraystretch}{1.08}
\begin{tabular}{@{}lcccc@{}}
\toprule
\textbf{Model} & \textbf{Real (286)} & \textbf{Rend.\ (959)} & \textbf{Equal-wt.} & \textbf{Micro-avg.} \\
\midrule
\multicolumn{5}{c}{\textbf{\textit{Open-weight MLLMs}}} \\
\midrule
GLM-5.3 Flash & 47.8 & 46.5 & 47.2 & 46.8 \\
Qwen3.8 Flash & 46.3 & 51.0 & 48.7 & 49.9 \\
Hy4 & 55.6 & 63.5 & 59.6 & 61.7 \\
Kimi K3.1 Pro & 56.7 & 64.1 & 60.4 & 62.4 \\
\midrule
\multicolumn{5}{c}{\textbf{\textit{Proprietary MLLMs}}} \\
\midrule
Claude Sonnet 5 & 48.4 & 52.8 & 50.6 & 51.8 \\
GPT-5.2 & 47.7 & 55.1 & 51.4 & 53.4 \\
Gemini 4 Argon & 58.4 & 61.4 & 59.9 & 60.7 \\
Qwen3.8 Max & 56.6 & 65.2 & 60.9 & 63.2 \\
GPT-5.6 Sol & 63.2 & 72.5 & 67.8 & 70.3 \\
Claude Opus 5.5 & 65.0 & 77.6 & 71.3 & 74.7 \\
GPT-6 Astra & 67.6 & 83.5 & 75.5 & 79.8 \\
\bottomrule
\end{tabular}
\end{table}

%% file: tab/supp_kcheck_overview.tex
\begin{table*}[t]
\centering
\caption{\textbf{Prerequisite rule-inventory census: the 49 image-free knowledge and tool-semantics checks} (main Secs.~\ref{sec:diagnostics} and~\ref{sec:exp-when}). Because physical formulas, boundary conventions, and tool schemas are deterministic rather than noisy visual samples, the 49 items form a complete 1-to-1 structural census across all task families, all 25 condition-switch scenarios (\cref{tab:supp-25-switches}), and all 9 MCP primitives (\cref{tab:supp-s4-primitives}). Every item is graded deterministically by exact structured-JSON match against the canonical answer key (binary scoring, no partial credit or LLM judging) across 3 independent runs per model ($49 \times 3 = 147$ trials/model; $1{,}617$ total judgments across all 11 MLLMs).}
\label{tab:supp-kcheck-overview}
\scriptsize
\setlength{\tabcolsep}{3.8pt}
\renewcommand{\arraystretch}{1.12}
\begin{tabular}{@{}p{0.18\textwidth}cp{0.19\textwidth}p{0.42\textwidth}cc@{}}
\toprule
\textbf{Rule category} & \textbf{Items} & \textbf{Mapped benchmark scope} & \textbf{Verified domain rules, formulas, and primitive specifications} & \textbf{Run 1} & \textbf{3-run} \\
\midrule
\textbf{Core definitions \& procedures} & 14 & All 4 operations (contour, spacing, peak, curve) & Spherical-cap and height--width bias under gravity flattening vs.\ local contact-point tangent; extrapolated thermal onset; baseline-referenced USP resolution $1.18\,(t_2-t_1)/(w_{0.5,1}+w_{0.5,2})$; semi-log ladder interpolation; perpendicular multi-fringe periodicity; asymptotic $V_{\max}/K_m$ fitting & 100.0\% & 97.6\% \\
\textbf{Condition-switch boundary rules} & 25 & 1-to-1 across all 25 switch scenarios (S01--S25) & Adapted rules under shifted boundary conditions: tilted and captive-bubble phase angles, derivative zero crossing, $\mathrm{K\alpha_1}$ doublet and substrate-peak isolation, non-sample artifact ($\mathrm{CO_2}$, $\mathrm{H_2O}$) exclusion, $1/z$ isotope spacing, SEI vs.\ $R_{\mathrm{ct}}$ arc assignment, toe-slack re-zeroing, and $\log_{10}$, $\%T$, charging, cooling, or truncated-axis rules & 100.0\% & 99.8\% \\
\textbf{MCP pixel-tool semantics} & 10 & All 9 MCP primitives \& multi-call composition & Input/output specifications of all nine pixel-space primitives, original-coordinate preservation under region crops and grids, linear/logarithmic two-point axis calibration, sub-pixel gradient-normal edge snapping, and multi-step composition from edge snapping and local circle fitting to perpendicular tangents & 100.0\% & 100.0\% \\
\midrule
\textbf{Complete rule census} & \textbf{49} & \textbf{All 24 figure types, S01--S25, \& 9 tools} & \textbf{All 11 MLLMs score 49/49 on Run~1 (8/11 at 147/147 across all 3 runs)} & \textbf{100.0\%} & \textbf{99.2\%} \\
\bottomrule
\end{tabular}
\end{table*}

%% file: tab/supp_kcheck_chains.tex
\begin{table}[!htbp]
\centering
\caption{\textbf{All four stages across the 161 diagnostic reasoning chains} (accuracy, \%, no tools; main Secs.~\ref{sec:diagnostics} and~\ref{sec:exp-overall}). Independent sessions evaluate \emph{Stage~1} visual measurement (item score / strict all-target pass), \emph{Stage~2} interpretation given the ground-truth reading, \emph{Stage~3} decision given the ground-truth interpretation, and \emph{E2E} end-to-end decision directly from the image.}
\label{tab:supp-kcheck-chains}
\footnotesize
\setlength{\tabcolsep}{2.7pt}
\renewcommand{\arraystretch}{1.08}
\begin{tabular}{@{}lcccc@{}}
\toprule
\textbf{Model} & \textbf{S1 Meas.} & \textbf{S2} & \textbf{S3} & \textbf{E2E} \\
\midrule
\multicolumn{5}{c}{\textbf{\textit{Open-weight MLLMs}}} \\
\midrule
GLM-5.3 Flash & 43.1 / 21.1 & 98.8 & 98.1 & 72.0 \\
Qwen3.8 Flash & 35.4 / 14.9 & 96.9 & 100.0 & 71.4 \\
Hy4 & 46.5 / 26.7 & 100.0 & 99.4 & 85.1 \\
Kimi K3.1 Pro & 57.3 / 40.4 & 100.0 & 99.4 & 85.7 \\
\midrule
\multicolumn{5}{c}{\textbf{\textit{Proprietary MLLMs}}} \\
\midrule
Claude Sonnet 5 & 36.7 / 20.5 & 100.0 & 97.5 & 68.9 \\
GPT-5.2 & 38.0 / 18.0 & 100.0 & 99.4 & 74.5 \\
Gemini 4 Argon & 43.8 / 25.5 & 100.0 & 100.0 & 74.5 \\
Qwen3.8 Max & 46.8 / 26.1 & 100.0 & 100.0 & 83.9 \\
GPT-5.6 Sol & 50.6 / 29.8 & 100.0 & 100.0 & 85.7 \\
Claude Opus 5.5 & 59.8 / 42.9 & 100.0 & 100.0 & 85.1 \\
GPT-6 Astra & 73.8 / 58.4 & 100.0 & 100.0 & 92.5 \\
\midrule
\textbf{Mean (11 models)} & \textbf{48.3 / 29.5} & \textbf{99.6} & \textbf{99.4} & \textbf{80.0} \\
\bottomrule
\end{tabular}
\end{table}

%% file: supp_sec/s5_tool_switch.tex
\paragraph{Three-regime investigation: visual-only vs.\ textual condition cues vs.\ figure-annotated shifts.}
MeasureTwin's $250$ condition-switch pairs ($500$ rendered figures) span two complementary regimes defined by how the altered boundary condition is conveyed: $130$ \emph{purely visual} pairs ($260$ items), where the plot carries no textual flag of the changed condition, and $120$ \emph{figure-annotated} pairs ($240$ items), where the changed condition is signaled by in-figure text or axis metadata (\eg logarithmic scale labels, thermal-polarity arrows, or stated instrumental corrections).
Main Tab.~\ref{tab:unmarked-notool} (and the visual switch statistics quoted in main Secs.~\ref{sec:intro} and~\ref{sec:exp-when}) evaluates the $130$ purely visual pairs to directly test whether models can recognize broken routine assumptions from visual inspection alone, where ten of the eleven MLLMs exhibit a statistically significant accuracy drop ($\Delta = -10.8$ to $-23.1$ points; note that $\mathrm{Def.}$ in main Eq.~\eqref{eq:switch_metrics} measures within-tolerance agreement with the analytical unadapted default reading, serving as candidate evidence of procedural inertia alongside broader near-trap and localization errors).

To push this diagnosis further and test whether those steep drops reflect a genuine failure of \emph{pure visual condition recognition} rather than an inability to apply the adapted rule, we pair this visual-only baseline with two explicit-cue evaluations:
\begin{enumerate}
\item \textbf{Controlled physical-condition specification ablation on the same 130 visual pairs (\cref{tab:supp-label}).}
  Holding all $260$ images, target quantities, answer formats, and scoring tolerances from main Tab.~\ref{tab:unmarked-notool} strictly fixed, we incorporate a domain-expert-vetted specification of each item's true physical measurement condition (``Measurement condition: \ldots'') into the prompt, stating the routine physical regime on standard items (\eg a resting water drop in air, or a clean absorption edge) and the altered physical regime on switched items (\eg a submerged air bubble in water, a strong atmospheric $\mathrm{CO_2}$ residue, or an initial slack toe region), while disclosing no formula, measurement step, or expected value.
  Across seven representative open-weight and proprietary MLLMs, adding textual condition guidance raises mean switched-item accuracy by $+10.2$ percentage points ($59.0\% \to 69.2\%$, $95\%$ pair-bootstrap CI $[+6.8, +13.7]$) while leaving standard-item accuracy unchanged ($76.3\% \to 76.7\%$, CI $[-1.8, +2.5]$).
  The mean switch gap narrows by roughly $60\%$ ($\Delta = -17.3$ with CI $[-21.9, -12.5]$ down to $-7.5$ with CI $[-12.1, -3.1]$), default-trap readings fall more than threefold ($11.0\% \to 3.5\%$), and unweighted mean conditional flip rates drop from $32.1\%$ to $22.5\%$ ($30.5\% \to 21.1\%$ when pooling counts across models).
  Crucially, the models with the steepest visual-only drops recover most strongly: GPT-6~Astra rises from $73.8\%$ to $88.5\%$ on switched items ($\Delta: -21.5 \to -4.6$) and GPT-5.6~Sol from $63.1\%$ to $80.8\%$ ($\Delta: -22.3 \to -6.2$), rendering the remaining gap statistically non-significant for five of the seven models.
  Recovery is especially pronounced where recognizing a non-sample artifact or regime shift is the sole barrier (\eg atmospheric $\mathrm{CO_2}$ residue $21.4\% \to 70.0\%$, tensile toe slack $67.1\% \to 88.6\%$, residual NMR water $51.4\% \to 67.1\%$, and sloping Raman background $50.0\% \to 64.3\%$), whereas tasks whose adapted reading requires fine spatial geometry on the image (\eg submerged phase interfaces) retain a residual localization gap addressed by our tool audits in main Sec.~\ref{sec:exp-tools}. (Note that the atmospheric $\mathrm{CO_2}$ condition-switch spectra, including the right-hand control panel of Case~3 in main Fig.~\ref{fig:cases}, belong to the $130$ scored visual switch pairs graded under the uniform $\pm 10\,\mathrm{cm}^{-1}$ rule of \cref{tab:supp-s23-tolerances-a}; the unscored illustrative pair noted in main Sec.~\ref{sec:exp-when} refers solely to the single published real--twin FTIR display pair on the left of that case, which uses its one-pixel axis resolution of $\pm 11\,\mathrm{cm}^{-1}$ and is excluded from all benchmark totals.)
\item \textbf{In-figure textual and axis annotations on the complementary 120 pairs, and combined 250-pair results (\cref{tab:contrast}).}
  Next, we evaluate all $11$ MLLMs on the complementary $120$ figure-annotated pairs ($240$ figures), where the condition cue is printed directly on the figure's axes, units, or labels, alongside the combined $250$-pair benchmark aggregate.
  When the altered condition is legible in the figure's own annotations, \emph{not a single model} suffers a statistically significant accuracy drop (\eg GPT-6~Astra achieves $93.3\%$ standard vs.\ $92.5\%$ switched accuracy with $\mathrm{Pair}=90.0\%$ and $0.0\%$ default-trap rate, and Claude Opus~5.5 achieves $85.0\%$ vs.\ $84.2\%$).
  Taken together, main Tab.~\ref{tab:unmarked-notool} ($130$ purely visual pairs), the controlled $+10.2$-point textual-guidance ablation on those exact $130$ pairs (\cref{tab:supp-label}), and the absence of any statistically significant drop across the complementary $120$ figure-annotated pairs (\cref{tab:contrast}) provide converging evidence: although the two subsets cover different task variants, holding the $130$ visual pairs fixed proves directly that explicit textual condition cues recover most of the switch loss, pinpointing pure visual boundary-condition recognition as the primary bottleneck.
\end{enumerate}

\input{tab/supp_unmarked_label}

\input{tab/supp_marked_full}

\paragraph{Pixel-tool augmentation on visual boundary shifts.}\phantomsection\label{sec:s5-tool-switch}
Finally, \cref{tab:supp-s52-tools} evaluates all eight MLLMs in the tool protocol on the $130$ purely visual pairs using the MCP pixel-tool suite without procedure hints.
Every model still exhibits a statistically significant negative switch gap ($\Delta = -34.6$ to $-7.7$ points; GPT-6~Astra remains at $\Delta = -21.5$, $100.0\%$ vs.\ $78.5\%$, and GPT-5.6~Sol at $-23.1$, $94.6\%$ vs.\ $71.5\%$), confirming main Sec.~\ref{sec:exp-when}: granting pixel measurement tools improves execution precision on standard figures, but does not by itself alert a model that routine physical assumptions have broken down.
Conversely, when the prompt explicitly states the adapted measurement procedure alongside the nine tools on the switched items, accuracy rises from $78.5\%$ to $94.6\%$ for GPT-6~Astra (including $10/10$ on the FTIR $\mathrm{CO_2}$ switch) and from $71.5\%$ to $80.0\%$ for GPT-5.6~Sol ($90.8\%$ for Claude Opus~5.5), verifying that models can execute the adapted workflow once guided.

\input{tab/supp_s52_tools}

%% file: tab/supp_unmarked_label.tex
\begin{table*}[t]
\centering
\caption{\textbf{Visual-only vs.\ textual condition guidance on the 130 purely visual condition-switch pairs} (260 rendered figures, accuracy, \%, no tools). \emph{Visual}: original evaluation from main Tab.~\ref{tab:unmarked-notool} where boundary conditions must be inferred from the image alone; \emph{+Text}: identical images and questions incorporating a domain-expert-vetted specification of each item's true physical measurement condition (without disclosing any formula or procedure). $\Delta = \mathrm{Sw.} - \mathrm{Std.}$, gray when its 95\% pair-bootstrap CI includes 0; \emph{Pair}, \emph{Flip}, and \emph{Def.} follow main Eq.~\eqref{eq:switch_metrics}. \emph{Mean}: unweighted average across all 7 evaluated models.}
\label{tab:supp-label}
\footnotesize
\setlength{\tabcolsep}{4.0pt}
\renewcommand{\arraystretch}{1.08}
\begin{tabular}{@{}lcccccccccccc@{}}
\toprule
\textbf{Model} & \multicolumn{2}{c}{\textbf{Std.~$\uparrow$}} & \multicolumn{2}{c}{\textbf{Sw.~$\uparrow$}} & \multicolumn{2}{c}{\textbf{Pair~$\uparrow$}} & \multicolumn{2}{c}{\textbf{$\Delta$}} & \multicolumn{2}{c}{\textbf{Flip~$\downarrow$}} & \multicolumn{2}{c}{\textbf{Def.~$\downarrow$}} \\
\cmidrule(lr){2-3}\cmidrule(lr){4-5}\cmidrule(lr){6-7}\cmidrule(lr){8-9}\cmidrule(lr){10-11}\cmidrule(lr){12-13}
 & Visual & +Text & Visual & +Text & Visual & +Text & Visual & +Text & Visual & +Text & Visual & +Text \\
\midrule
\multicolumn{13}{c}{\textbf{\textit{Open-weight MLLMs}}} \\
\midrule
Hy4 & 66.2 & 63.1 & 55.4 & 60.0 & 44.6 & 47.7 & \textcolor{tabdrop}{$-$10.8} & \textcolor{gray}{$-$3.1} & 32.6 & 24.4 & 6.2 & 0.8 \\
\midrule
\multicolumn{13}{c}{\textbf{\textit{Proprietary MLLMs}}} \\
\midrule
Claude Sonnet 5 & 60.8 & 65.4 & 40.8 & 52.3 & 30.0 & 39.2 & \textcolor{tabdrop}{$-$20.0} & \textcolor{tabdrop}{$-$13.1} & 50.6 & 40.0 & 10.0 & 6.2 \\
GPT-5.2 & 65.4 & 65.4 & 43.1 & 56.9 & 36.9 & 45.4 & \textcolor{tabdrop}{$-$22.3} & \textcolor{gray}{$-$8.5} & 43.5 & 30.6 & 22.3 & 7.7 \\
Gemini 4 Argon & 69.2 & 71.5 & 56.9 & 62.3 & 50.0 & 52.3 & \textcolor{tabdrop}{$-$12.3} & \textcolor{gray}{$-$9.2} & 27.8 & 26.9 & 8.5 & 7.7 \\
GPT-5.6 Sol & 85.4 & 86.9 & 63.1 & 80.8 & 59.2 & 73.8 & \textcolor{tabdrop}{$-$22.3} & \textcolor{gray}{$-$6.2} & 30.6 & 15.0 & 13.8 & 1.5 \\
Claude Opus 5.5 & 91.5 & 91.5 & 80.0 & 83.8 & 76.9 & 79.2 & \textcolor{tabdrop}{$-$11.5} & \textcolor{tabdrop}{$-$7.7} & 16.0 & 13.4 & 2.3 & 0.8 \\
GPT-6 Astra & 95.4 & 93.1 & 73.8 & 88.5 & 73.1 & 86.2 & \textcolor{tabdrop}{$-$21.5} & \textcolor{gray}{$-$4.6} & 23.4 & 7.4 & 13.8 & 0.0 \\
\midrule
\textbf{Mean (7 models)} & 76.3 & 76.7 & 59.0 & 69.2 & 53.0 & 60.5 & \textcolor{tabdrop}{$-$17.3} & \textcolor{tabdrop}{$-$7.5} & 32.1 & 22.5 & 11.0 & 3.5 \\
\bottomrule
\end{tabular}
\end{table*}

%% file: tab/supp_marked_full.tex
\begin{table*}[t]
\centering
\caption{\textbf{Figure-annotated condition-switch pairs (120 pairs / 240 figures) and full 250-pair aggregate} (accuracy, \%, no tools, all 11 MLLMs). When the altered boundary condition is explicitly indicated on the figure via axis labels, units, or polarity annotations, no model suffers a statistically significant accuracy drop ($\Delta$ in gray indicates a 95\% pair-bootstrap CI containing 0). Combining these 120 figure-annotated pairs with the 130 purely visual pairs of main Tab.~\ref{tab:unmarked-notool} yields the 250-pair aggregate on the right.}
\label{tab:contrast}
\footnotesize
\setlength{\tabcolsep}{4.0pt}
\renewcommand{\arraystretch}{1.08}
\begin{tabular}{@{}lccccccccc@{}}
\toprule
 & \multicolumn{6}{c}{\textbf{Figure-annotated pairs (120 pairs / 240 figures)}} & \multicolumn{3}{c}{\textbf{All condition-switch pairs (250 pairs)}} \\
\cmidrule(lr){2-7}\cmidrule(lr){8-10}
\textbf{Model} & Std.~$\uparrow$ & Sw.~$\uparrow$ & Pair~$\uparrow$ & $\Delta$ & Flip~$\downarrow$ & Def.~$\downarrow$ & Std.~$\uparrow$ & Sw.~$\uparrow$ & $\Delta$ \\
\midrule
\multicolumn{10}{c}{\textbf{\textit{Open-weight MLLMs}}} \\
\midrule
GLM-5.3 Flash & 49.2 & 42.5 & 30.8 & \textcolor{gray}{$-$6.7} & 37.3 & 10.0 & 52.0 & 41.2 & \textcolor{tabdrop}{$-$10.8} \\
Qwen3.8 Flash & 49.2 & 65.0 & 37.5 & +15.8 & 23.7 & 4.2 & 54.0 & 55.2 & \textcolor{gray}{+1.2} \\
Hy4 & 74.2 & 73.3 & 58.3 & \textcolor{gray}{$-$0.8} & 21.3 & 0.8 & 70.0 & 64.0 & \textcolor{gray}{$-$6.0} \\
Kimi K3.1 Pro & 67.5 & 68.3 & 49.2 & \textcolor{gray}{+0.8} & 27.2 & 5.8 & 67.6 & 56.0 & \textcolor{tabdrop}{$-$11.6} \\
\midrule
\multicolumn{10}{c}{\textbf{\textit{Proprietary MLLMs}}} \\
\midrule
Claude Sonnet 5 & 53.3 & 57.5 & 40.0 & \textcolor{gray}{+4.2} & 25.0 & 5.8 & 57.2 & 48.8 & \textcolor{tabdrop}{$-$8.4} \\
GPT-5.2 & 64.2 & 63.3 & 49.2 & \textcolor{gray}{$-$0.8} & 23.4 & 5.0 & 64.8 & 52.8 & \textcolor{tabdrop}{$-$12.0} \\
Gemini 4 Argon & 63.3 & 65.8 & 51.7 & \textcolor{gray}{+2.5} & 18.4 & 4.2 & 66.4 & 61.2 & \textcolor{gray}{$-$5.2} \\
Qwen3.8 Max & 67.5 & 80.0 & 56.7 & +12.5 & 16.0 & 2.5 & 67.6 & 72.0 & \textcolor{gray}{+4.4} \\
GPT-5.6 Sol & 81.7 & 86.7 & 72.5 & \textcolor{gray}{+5.0} & 11.2 & 0.8 & 83.6 & 74.4 & \textcolor{tabdrop}{$-$9.2} \\
Claude Opus 5.5 & 85.0 & 84.2 & 72.5 & \textcolor{gray}{$-$0.8} & 14.7 & 0.0 & 88.4 & 82.0 & \textcolor{tabdrop}{$-$6.4} \\
GPT-6 Astra & 93.3 & 92.5 & 90.0 & \textcolor{gray}{$-$0.8} & 3.6 & 0.0 & 94.4 & 82.8 & \textcolor{tabdrop}{$-$11.6} \\
\bottomrule
\end{tabular}
\end{table*}

%% file: tab/supp_s52_tools.tex
\begin{table*}[t]
\centering
\caption{\textbf{Pixel-tool evaluation on the 130 purely visual condition-switch pairs} (260 rendered figures, accuracy, \%, across all 8 MLLMs in the tool evaluation). \emph{No-tool $\Delta$} reproduces main Tab.~\ref{tab:unmarked-notool} for reference; \emph{Nine tools} provides the full MCP pixel-tool suite without stating the switched procedure. Every model still suffers a statistically significant drop ($\Delta < 0$), showing that pixel primitives alone do not resolve visual boundary-condition recognition.}
\label{tab:supp-s52-tools}
\footnotesize
\setlength{\tabcolsep}{4.4pt}
\renewcommand{\arraystretch}{1.08}
\begin{tabular}{@{}lccccccc@{}}
\toprule
 & \multicolumn{1}{c}{\textbf{No tools}} & \multicolumn{6}{c}{\textbf{Nine pixel tools}} \\
\cmidrule(lr){2-2}\cmidrule(lr){3-8}
\textbf{Model} & $\Delta$ & Std.~$\uparrow$ & Sw.~$\uparrow$ & Pair~$\uparrow$ & $\Delta$ & Flip~$\downarrow$ & Def.~$\downarrow$ \\
\midrule
\multicolumn{8}{c}{\textbf{\textit{Open-weight MLLMs}}} \\
\midrule
GLM-5.3 Flash & \textcolor{tabdrop}{$-$14.6} & 37.7 & 20.8 & 10.8 & \textcolor{tabdrop}{$-$16.9} & 71.4 & 11.5 \\
Qwen3.8 Flash & \textcolor{tabdrop}{$-$12.3} & 71.5 & 36.9 & 32.3 & \textcolor{tabdrop}{$-$34.6} & 54.8 & 11.5 \\
Hy4 & \textcolor{tabdrop}{$-$10.8} & 32.3 & 13.1 & 10.8 & \textcolor{tabdrop}{$-$19.2} & 66.7 & 9.2 \\
\midrule
\multicolumn{8}{c}{\textbf{\textit{Proprietary MLLMs}}} \\
\midrule
Gemini 4 Argon & \textcolor{tabdrop}{$-$12.3} & 100.0 & 91.5 & 91.5 & \textcolor{tabdrop}{$-$8.5} & 8.5 & 7.7 \\
Qwen3.8 Max & \textcolor{gray}{$-$3.1} & 68.5 & 52.3 & 44.6 & \textcolor{tabdrop}{$-$16.2} & 34.8 & 5.4 \\
GPT-5.6 Sol & \textcolor{tabdrop}{$-$22.3} & 94.6 & 71.5 & 68.5 & \textcolor{tabdrop}{$-$23.1} & 27.6 & 12.3 \\
Claude Opus 5.5 & \textcolor{tabdrop}{$-$11.5} & 98.5 & 90.8 & 89.2 & \textcolor{tabdrop}{$-$7.7} & 9.4 & 2.3 \\
GPT-6 Astra & \textcolor{tabdrop}{$-$21.5} & 100.0 & 78.5 & 78.5 & \textcolor{tabdrop}{$-$21.5} & 21.5 & 13.8 \\
\bottomrule
\end{tabular}
\end{table*}

%% file: supp_sec/s5_traj_1124.tex
\subsection{Trajectory Case Studies on Peak and Curve}
\label{sec:s5-traj}

\begin{figure*}[t]
\centering
\includegraphics[width=0.96\textwidth]{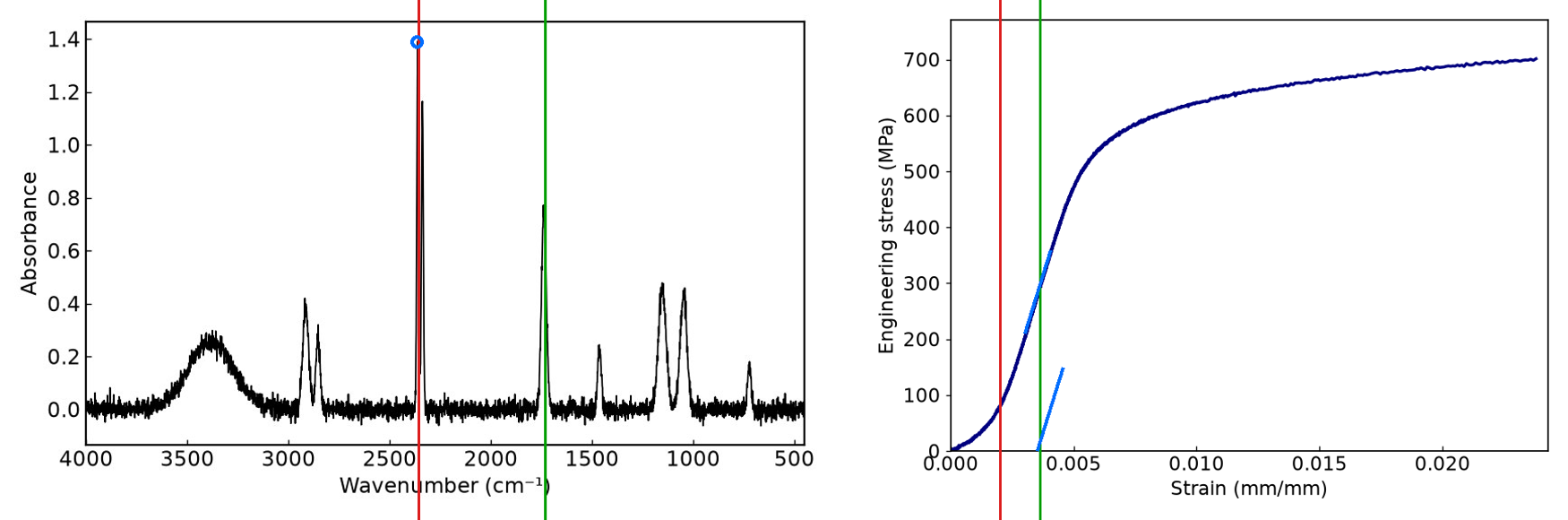}
\caption{\textbf{Logged pixel-tool trajectories on spectroscopic and mechanical-curve condition switches.}
\emph{Left (Peak):} on a switched FTIR spectrum, GPT-5.6~Sol snaps directly onto the non-sample atmospheric $\mathrm{CO_2}$ doublet ($2361\,\mathrm{cm^{-1}}$, blue circle on the red trap line) rather than the polymer carbonyl band (green line).
\emph{Right (Curve):} on a switched tensile curve with initial slack, Claude Opus~5.5 draws the post-toe linear elastic tangent and a parallel $0.2\%$ offset line anchored at the re-zeroed strain $\delta + 0.002$ (blue lines starting from the green line) rather than the uncompensated plot-origin offset at $0.002$ (red line).}
\label{fig:supp-traj}
\end{figure*}

To illustrate how models execute spectroscopic and mechanical-curve measurements step by step through the pixel-tool interface, we examine two representative case studies from the $130$ purely visual switch pairs (corresponding to Case~3 FTIR atmospheric $\mathrm{CO_2}$ residue and Case~4 tensile initial slack toe in main Fig.~\ref{fig:cases}) across the seven MLLMs with logged tool trajectories on both tasks ($10$ switched items per model on each task; \cref{tab:supp-traj,fig:supp-traj}).

\paragraph{Pure coordinate-level audit protocol.}
To avoid any circular reliance on predicted or reference $y$-values, trajectories are classified strictly from logged horizontal axis coordinates mapped via the consensus two-point axis calibration of each figure (median across all $9$--$19$ logged calibrations per FTIR figure and $6$--$27$ per tensile figure).
On FTIR spectra, a trajectory is classified by whether its final spatial localization (edge-snapped, calibrated, or drawn point, or narrow region zoom $\le 120$\,px wide) falls within $\pm 40\,\mathrm{cm^{-1}}$ of the $2338$--$2361\,\mathrm{cm^{-1}}$ $\mathrm{CO_2}$ doublet (\emph{Art.}) versus the true sample absorption band (\emph{Samp.}).
On tensile curves, offset constructions are classified strictly by strain ($x$-axis) geometry: \emph{Corr.} when the final upward-sloping drawn construction line intersects zero stress within $\pm 0.0005$ strain of the re-zeroed offset $\delta + 0.002$ (or a targeted intersection point is localized within $\pm 0.0006$ strain of the analytical re-zeroed intersection $\varepsilon_{\mathrm{corr}}$); \emph{Orig.} when sloped lines anchor at the plot origin ($0$ and $0.002 \pm 0.0005$ strain) or probe the uncompensated intersection $\varepsilon_{\mathrm{orig}}$; and \emph{None} when no offset construction or targeted intersection localization is executed.

\input{tab/supp_traj_1124}

\paragraph{FTIR $\mathrm{CO_2}$ residue: wrong answers stem directly from localizing the artifact.}
Across the $70$ switched FTIR trajectories, $45$ terminate directly on the $\mathrm{CO_2}$ doublet and all $45$ yield wrong answers ($0/45$), whereas $20$ of the $25$ trajectories terminating on the true sample band answer correctly ($92.9\%$ trajectory--outcome agreement across $65/70$ runs).
Specifically, GPT-5.6~Sol (\cref{fig:supp-traj}, left) and GLM-5.3~Flash localize the $\mathrm{CO_2}$ artifact on $10/10$ switched spectra, Hy4 and Qwen3.8~Flash on $9/10$, and Qwen3.8~Max on $7/10$, whereas Gemini~4~Argon and Claude Opus~5.5 localize the true sample band on $10/10$ and score $10/10$.
On the $70$ standard control spectra without $\mathrm{CO_2}$ residue, $0/70$ trajectories land in the doublet region ($69/70$ on the sample band); once the switched procedure is stated, all $20$ trajectories of GPT-5.6~Sol and Claude Opus~5.5 localize the sample band, flipping GPT-5.6~Sol from $10/10$ on the artifact to $10/10$ on the sample peak.

\paragraph{Tensile slack toe: frontier models physically shift the offset line, whereas weaker models fail to construct it.}
On the $70$ switched tensile curves where initial specimen slack ($\delta > 0$) separates the re-zeroed anchor $\delta + 0.002$ from the plot-origin offset $0.002$ (\cref{tab:supp-traj}, right; on standard curves $\delta=0$, so the two constructions coincide and are not split into separate categories), Gemini~4~Argon, GPT-5.6~Sol, and Claude Opus~5.5 actively shift their drawn offset construction rightward to $\delta + 0.002$ on $29$ of their $30$ trajectories (Claude Opus~5.5 $10/10$ as shown in \cref{fig:supp-traj} right, Gemini~4~Argon $10/10$, and GPT-5.6~Sol $9/10$), achieving $29/29$ correct answers ($98.6\%$ trajectory--outcome agreement across $69/70$ runs), while all $4$ trajectories retaining the uncompensated plot-origin construction (GPT-5.6~Sol's single miss and $3$ Hy4 runs) and all $36$ unconstructed trajectories from GLM-5.3~Flash, Qwen3.8~Flash, Qwen3.8~Max, and Hy4 score $0/40$.
Under the stated procedure, all $20$ switched trajectories of GPT-5.6~Sol ($10/10$) and Claude Opus~5.5 ($10/10$) execute the re-zeroed construction and answer correctly.
Cross-checking main Eq.~\eqref{eq:switch_metrics}'s default-reading indicator $\mathrm{Def.}$ against these two case studies further shows that all $18/18$ runs matching $\mathrm{Def.}$ ($14$ on FTIR and $4$ on tensile) physically executed the unadapted construction in their logs (while additional artifact-localizing runs fall outside the $\pm 10\,\mathrm{cm^{-1}}$ window due to doublet-branch selection or round-cap exhaustion), supporting $\mathrm{Def.}$ as a high-specificity indicator of agreement with the unadapted default reading and candidate evidence of procedural inertia.

%% file: tab/supp_traj_1124.tex
\begin{table*}[t]
\centering
\caption{\textbf{Tool-trajectory case studies on spectroscopic (FTIR) and mechanical-curve (tensile) condition switches} across the 7 MLLMs with logged tool trajectories on both tasks ($10$ switched items per model on each task, plus standard-item and stated-procedure controls). Classification uses logged horizontal pixel coordinates and drawn construction lines only, without consulting predicted or reference $y$-values. \emph{FTIR}: final localized wavenumber region on switched $\mathrm{CO_2}$-residue spectra (\emph{Art.}: $2338$--$2361\,\mathrm{cm^{-1}}$ doublet; \emph{Samp.}: true sample band; \emph{None}: unlocalized). \emph{Tensile}: $0.2\%$ offset construction anchor on switched slack-toe curves (\emph{Corr.}: re-zeroed strain $\delta+0.002$; \emph{Orig.}: plot-origin offset $0.002$; \emph{None}: no offset constructed; on standard curves $\delta=0$ so $\delta+0.002$ and $0.002$ coincide, denoted --). $n$: logged tool trajectories; \emph{Ok}: correct final answers.}
\label{tab:supp-traj}
\footnotesize
\setlength{\tabcolsep}{4.2pt}
\renewcommand{\arraystretch}{1.07}
\begin{tabular}{@{}lccccc@{\hspace{14pt}}ccccc@{}}
\toprule
 & \multicolumn{5}{c}{\textbf{FTIR $\mathrm{CO_2}$-residue switch (Peak)}} & \multicolumn{5}{c}{\textbf{Tensile slack-toe switch (Curve)}} \\
\cmidrule(lr){2-6}\cmidrule(lr){7-11}
\textbf{Model} & $n$ & Art. & Samp. & None & Ok & $n$ & Corr. & Orig. & None & Ok \\
\midrule
\multicolumn{11}{c}{\textbf{\textit{Open-weight MLLMs}}} \\
\midrule
GLM-5.3 Flash & 10 & 10 & 0 & 0 & 0 & 10 & 0 & 0 & 10 & 0 \\
Qwen3.8 Flash & 10 & 9 & 1 & 0 & 0 & 10 & 0 & 0 & 10 & 0 \\
Hy4 & 10 & 9 & 1 & 0 & 0 & 10 & 1 & 3 & 6 & 0 \\
\midrule
\multicolumn{11}{c}{\textbf{\textit{Proprietary MLLMs}}} \\
\midrule
Gemini 4 Argon & 10 & 0 & 10 & 0 & 10 & 10 & 10 & 0 & 0 & 10 \\
Qwen3.8 Max & 10 & 7 & 3 & 0 & 0 & 10 & 0 & 0 & 10 & 0 \\
GPT-5.6 Sol & 10 & 10 & 0 & 0 & 0 & 10 & 9 & 1 & 0 & 9 \\
Claude Opus 5.5 & 10 & 0 & 10 & 0 & 10 & 10 & 10 & 0 & 0 & 10 \\
\midrule
\textbf{Pooled, switched items} & 70 & 45 & 25 & 0 & 20 & 70 & 30 & 4 & 36 & 29 \\
Control: standard items & 70 & 0 & 69 & 1 & 45 & \multicolumn{5}{c}{--} \\
Stated procedure, switched & 20 & 0 & 20 & 0 & 16 & 20 & 20 & 0 & 0 & 20 \\
\bottomrule
\end{tabular}
\end{table*}

%% file: tab/supp_hrtem_priors.tex
\begin{table*}[t]
\centering
\caption{\textbf{Textbook-constant prior attraction across all 174 HRTEM micrographs in MeasureTwin} (accuracy and out-of-band prior-pull rate, \%, across all 8 MLLMs evaluated in both direct-reading and tool-augmented regimes). Each partition splits micrographs into \emph{In-band} reference spacings falling inside the noble-metal or graphitic intervals ($d \in [0.20, 0.24]\,\mathrm{nm}$ or $0.335\,\mathrm{nm} \pm 3\%$) and \emph{Out-of-band} spacings outside those intervals; \emph{Controlled nanocrystals} combines the 30 Stage-1 chain micrographs and 8 continuously sampled extended probes (main Sec.~\ref{sec:exp-prior}). $\Delta_{\mathrm{band}} = \mathrm{In\text{-}band} - \mathrm{Out\text{-}band}$ carries 95\% cluster-bootstrap CIs ($B=2{,}000$; gray when spanning 0; for the combined 174-figure row, resampling over the 106 independent clusters preserving all 68 real--twin pairs); \emph{Prior pull} is the fraction of out-of-band predictions falling inside the textbook intervals.}
\label{tab:supp-hrtem-priors}
\scriptsize
\setlength{\tabcolsep}{2.9pt}
\renewcommand{\arraystretch}{1.12}
\begin{tabular}{@{}lccccccccc@{}}
\toprule
 & & \multicolumn{4}{c}{\textbf{Direct visual reading (no tools)}} & \multicolumn{4}{c}{\textbf{With MCP pixel tools}} \\
\cmidrule(lr){3-6}\cmidrule(lr){7-10}
\textbf{HRTEM partition} & \textbf{In / Out} & \textbf{In-band~$\uparrow$} & \textbf{Out-band~$\uparrow$} & \textbf{$\Delta_{\mathrm{band}}$ [95\% CI]} & \textbf{Prior pull~$\downarrow$} & \textbf{In-band~$\uparrow$} & \textbf{Out-band~$\uparrow$} & \textbf{$\Delta_{\mathrm{band}}$ [95\% CI]} & \textbf{Prior pull~$\downarrow$} \\
\midrule
Real published micrographs (68) & 24 / 44 & 64.7 & 28.6 & +36.1 [+21.1, +51.0] & 27.3 & 30.5 & 19.2 & \textcolor{gray}{+11.2 [$-$0.2, +22.3]} & 11.1 \\
Matched rendered twins (68) & 24 / 44 & 60.7 & 28.2 & +32.5 [+20.0, +44.9] & 32.4 & 52.9 & 48.9 & \textcolor{gray}{+4.0 [$-$4.6, +11.8]} & 12.8 \\
Controlled nanocrystals (38) & 14 / 24 & 13.4 & 8.9 & \textcolor{gray}{+4.5 [$-$2.9, +12.3]} & 52.6 & 25.0 & 27.6 & \textcolor{gray}{$-$2.6 [$-$9.6, +4.7]} & 16.1 \\
\midrule
\textbf{All HRTEM micrographs (174)} & \textbf{62 / 112} & \textbf{51.6} & \textbf{24.2} & \textbf{+27.3 [+15.0, +38.4]} & \textbf{34.7} & \textbf{37.9} & \textbf{32.7} & \textcolor{gray}{\textbf{+5.2 [$-$0.8, +11.0]}} & \textbf{12.8} \\
\bottomrule
\end{tabular}
\end{table*}

%% file: supp_sec/s5_runs.tex
\input{tab/supp_s54_variability}

\paragraph{Three-run repeatability.}
To verify that single-run headline comparisons are not driven by sampling noise, we conducted $2{,}619$ independent evaluation sessions across GPT-6~Astra, Claude Opus~5.5, and GPT-5.6~Sol ($873$ per model: $97$ contact-angle items $\times$ $3$ regimes $\times$ $3$ independent runs, covering direct visual reading without tools, nine pixel tools, and nine pixel tools with stated procedures; \cref{tab:supp-s54-variability}).
Across all nine model-by-regime combinations, run-to-run accuracy standard deviation is only $s = 0.5$--$2.2$ percentage points (full range $0.9$--$4.3$ points), with $72.2\%$--$95.9\%$ item-level correctness agreement across all three runs.
Model rankings remain completely invariant across all three runs in both tool-augmented regimes, and two-run checks on the $200$-item extended switch subset likewise show tight stability ($s = 0.4$--$2.5$ points, $93.5\%$--$95.0\%$ item-level agreement).

\paragraph{Tool-evaluation model scope.}
Main Tab.~\ref{tab:tool_budget}, \cref{tab:supp-s52-tools}, and \cref{tab:supp-tool-breakdown} report the eight MLLMs evaluated across the full $1{,}167$-item standalone tool protocol (five proprietary models: GPT-6~Astra, Claude Opus~5.5, GPT-5.6~Sol, Qwen3.8~Max, and Gemini~4~Argon; and three open-weight models: Hy4, Qwen3.8~Flash, and GLM-5.3~Flash), with partial exploratory runs excluded so benchmark totals remain strictly comparable.

\paragraph{Ground-truth provenance and inference settings.}
Real-figure reference values derive entirely from public source data and original panel readings verified by human domain experts, while rendered ground truths and condition-switch trap values are computed in closed form from deterministic physical forward equations under fixed random seeds without model generation, and all responses are graded by deterministic scripts under uniform tolerances.
All $11$ evaluated MLLMs were queried in isolated single-question sessions with no cross-item history under high-reasoning thinking mode and official provider-default sampling settings.
Every visual item was supplied as its native lossless PNG without client-side pre-downsampling (width $155$--$2{,}000$\,px, median $800$\,px; height $86$--$1{,}999$\,px, median $566$\,px).

%% file: tab/supp_s54_variability.tex
\begin{table*}[t]
\centering
\caption{\textbf{Three-run repeatability across evaluation regimes} ($n=97$ contact-angle items, accuracy, \%). $s$ denotes the sample standard deviation across the three independent runs; \emph{Range} is maximum minus minimum accuracy; \emph{Cons.} is the percentage of items whose binary correctness agrees across all three runs.}
\label{tab:supp-s54-variability}
\footnotesize
\setlength{\tabcolsep}{4.6pt}
\renewcommand{\arraystretch}{1.08}
\begin{tabular}{@{}llrccccc@{}}
\toprule
\textbf{Evaluation regime} & \textbf{Model} & \textbf{$n$} & \textbf{Run 1} & \textbf{Run 2} & \textbf{Run 3} & \textbf{$s$ / Range} & \textbf{Cons.} \\
\midrule
No tools, contact angle & GPT-6 Astra & 97 & 76.1 & 73.3 & 74.3 & 1.4 / 2.8 & 87.6 \\
No tools, contact angle & Claude Opus 5.5 & 97 & 72.4 & 71.1 & 72.7 & 0.9 / 1.6 & 72.2 \\
No tools, contact angle & GPT-5.6 Sol & 97 & 69.4 & 70.8 & 73.7 & 2.2 / 4.3 & 79.4 \\
\midrule
9 tools, contact angle & GPT-6 Astra & 97 & 77.4 & 77.7 & 78.3 & 0.5 / 0.9 & 82.5 \\
9 tools, contact angle & Claude Opus 5.5 & 97 & 75.9 & 76.5 & 74.0 & 1.3 / 2.5 & 88.7 \\
9 tools, contact angle & GPT-5.6 Sol & 97 & 74.2 & 73.3 & 73.2 & 0.6 / 1.0 & 95.9 \\
\midrule
9 tools + procedure, contact angle & GPT-6 Astra & 97 & 86.7 & 86.5 & 88.6 & 1.2 / 2.1 & 87.6 \\
9 tools + procedure, contact angle & Claude Opus 5.5 & 97 & 82.1 & 81.8 & 83.4 & 0.9 / 1.6 & 76.3 \\
9 tools + procedure, contact angle & GPT-5.6 Sol & 97 & 83.1 & 85.9 & 86.2 & 1.7 / 3.1 & 74.2 \\
\bottomrule
\end{tabular}
\end{table*}

%% file: tab/supp_tool_breakdown.tex
\begin{table*}[t]
\centering
\caption{\textbf{Complete partition breakdown and completion-conditioned accuracy on the 1,167 standalone questions} (accuracy, \%, complementing main Tab.~\ref{tab:tool_budget}). The 1,167 standalone questions comprise 286 real published figures and 881 rendered figures (286 one-to-one matched twins, 500 condition-switch items, and 95 extended rendered items). \emph{Ovr.} is the 1:1 mean $\tfrac{1}{2}(\mathrm{Real}+\mathrm{Rend.})$ in each regime, $\Delta$ is the unrounded change from direct reading to autonomous nine-primitive tool use, \emph{Ans.} is the percentage of items answered within the 40-round (900\,s) budget, and \emph{Ans.\ Ovr.} evaluates the same 1:1 composite restricted to answered items.}
\label{tab:supp-tool-breakdown}
\footnotesize
\setlength{\tabcolsep}{4.2pt}
\renewcommand{\arraystretch}{1.08}
\begin{tabular}{@{}lcccccccccc@{}}
\toprule
 & \multicolumn{3}{c}{\textbf{Direct reading (no tools)}} & \multicolumn{7}{c}{\textbf{Autonomous nine MCP pixel tools (main Tab.~\ref{tab:tool_budget})}} \\
\cmidrule(lr){2-4}\cmidrule(lr){5-11}
\textbf{Model} & \textbf{Real (286)} & \textbf{Rend.\ (881)} & \textbf{Ovr.~$\uparrow$} & \textbf{Ans.\ (\%)} & \textbf{Real (286)} & \textbf{Twin (286)} & \textbf{Rend.\ (881)} & \textbf{Ovr.~$\uparrow$} & \textbf{$\Delta$} & \textbf{Ans.\ Ovr.} \\
\midrule
\multicolumn{11}{c}{\textbf{\textit{Open-weight MLLMs}}} \\
\midrule
GLM-5.3 Flash & 47.8 & 48.0 & 47.9 & 82 & 22.3 & 29.1 & 26.1 & 24.2 & \textcolor{tabdrop}{$-$23.7} & 29.6 \\
Qwen3.8 Flash & 46.3 & 54.0 & 50.2 & 91 & 48.8 & 66.4 & 59.4 & 54.1 & +4.0 & 59.8 \\
Hy4 & 55.6 & 67.1 & 61.4 & 42 & 26.2 & 39.2 & 26.4 & 26.3 & \textcolor{tabdrop}{$-$35.1} & 62.5 \\
\midrule
\multicolumn{11}{c}{\textbf{\textit{Proprietary MLLMs}}} \\
\midrule
Gemini 4 Argon & 58.4 & 64.9 & 61.7 & 99 & 66.4 & 92.6 & 94.1 & 80.3 & +18.6 & 81.4 \\
Qwen3.8 Max & 56.6 & 68.1 & 62.4 & 86 & 50.9 & 67.6 & 66.9 & 58.9 & \textcolor{tabdrop}{$-$3.5} & 69.9 \\
GPT-5.6 Sol & 63.2 & 76.6 & 69.9 & 100 & 60.4 & 77.3 & 82.4 & 71.4 & +1.5 & 71.4 \\
Claude Opus 5.5 & 65.0 & 80.8 & 72.9 & 100 & 68.8 & 80.4 & 89.1 & 78.9 & +6.0 & 78.9 \\
GPT-6 Astra & 67.6 & 85.0 & 76.3 & 100 & 68.4 & 88.6 & 90.2 & 79.3 & +3.1 & 79.3 \\
\bottomrule
\end{tabular}
\end{table*}

%% file: tab/supp_expert.tex
\begin{table}[!htbp]
\centering
\caption{\textbf{Human domain-expert reference vs.\ frontier tool-augmented MLLMs} using the identical nine MCP pixel-space primitives and scoring tolerances (main Tab.~\ref{tab:tool_budget}). Three independent PhD domain researchers (not involved in dataset curation or reference verification) evaluated a stratified paired subset in blind sessions; \emph{Steps} reports average primitive calls for domain experts and median calls (when invoked) for MLLMs.}
\label{tab:supp-expert}
\footnotesize
\setlength{\tabcolsep}{3.6pt}
\renewcommand{\arraystretch}{1.08}
\begin{tabular}{@{}lccc@{}}
\toprule
\textbf{Evaluator} & \textbf{Steps} & \textbf{Real (\%)} & \textbf{Twin (\%)} \\
\midrule
\textbf{Domain experts (3 PhDs)} & \textbf{6--7} & \textbf{92.4} & \textbf{97.5} \\
\midrule
GPT-6 Astra & 3 & 68.4 & 88.6 \\
Claude Opus 5.5 & 6 & 68.8 & 80.4 \\
Gemini 4 Argon & 26 & 66.4 & 92.6 \\
GPT-5.6 Sol & 9 & 60.4 & 77.3 \\
\bottomrule
\end{tabular}
\end{table}

%% file: supp_sec/s6_training.tex
\section{Exploratory Training on Synthetic Twins}
\label{sec:s6-training}

Main Sec.~\ref{sec:conclusion} notes that because rendered twins are synthesized from exact physical states, their analytical ground truths can serve directly as verifiable training data.
Here we report an initial proof-of-concept evaluation of this premise: \emph{does reinforcement fine-tuning exclusively on synthetic rendered figures improve direct visual measurement on real published figures?}

\subsection{Setup and Verifiable-Reward Protocol}
\label{sec:s6-protocol}

\paragraph{Synthetic training corpus.}
Using the forward generators of main Sec.~\ref{sec:twins} under an independent random seed (disjoint from all benchmark seeds and verified against benchmark images via perceptual hashing), we synthesize $6{,}400$ controlled rendered figures ($6{,}080$ training and $320$ validation) across six characterization families: sessile-drop contact angles ($1{,}200$), powder XRD ($1{,}200$), HRTEM lattice fringes ($1{,}000$), tensile stress--strain ($1{,}000$), SAED reciprocal rings ($1{,}000$), and electrochemical impedance ($1{,}000$).
To prevent constant memorization on lattice tasks, HRTEM and SAED spacings are sampled across broad physical ranges rather than clustering around common textbook values, with at least $2\tau$ relative separation between multi-target references within the same image.
The training corpus contains no real photographs.

\paragraph{Verifiable-reward fine-tuning.}
We apply full-parameter Group Relative Policy Optimization (GRPO)~\cite{shao2024deepseekmath,chemr} to three open-weight models---Qwen3-VL-2B, Qwen3-VL-4B, and Qwen3-VL-8B~\cite{qwen3vl2025}---for $3$ epochs (global batch size $48$, group rollout size $8$, learning rate $10^{-6}$).
The rule-based reward aligns with our metrological tolerances without LLM judges, combining JSON schema validity ($0.05$ weight) with field accuracy ($0.95$ weight): for normalized numerical error $e = |\hat{y} - y|/\tau$, predictions score $1.0$ within tolerance ($e \le 1$) and decay smoothly as $0.5\exp[-((e-1)/2.5)^2]$ outside tolerance ($e > 1$), dropping to $0$ whenever a prediction lands within tolerance of an analytical wrong-procedure trap without matching $y$; on contact-angle items, wettability classification ($0.2$ weight vs.\ $0.8$ for angle) is gated on angle error $\le 2\tau$.
Trained models are evaluated at the fixed $3$-epoch budget without test-set checkpoint selection by the unmodified deterministic benchmark scorer.

\input{tab/supp_s6_real}

\subsection{Transfer to Real Figures and Prior Mitigation}
\label{sec:s6-results}

\paragraph{Accuracy gains on real published figures.}
\Cref{tab:supp-s6-real} reports direct-reading accuracy on all $286$ curated real published figures before and after synthetic-twin training.
Accuracy improves across all three model scales, rising by $+6.4$ percentage points on Qwen3-VL-2B ($7.5\% \to 13.9\%$), $+9.1$ points on Qwen3-VL-4B ($14.0\% \to 23.1\%$), and $+11.3$ points on Qwen3-VL-8B ($18.4\% \to 29.8\%$).
Gains scale monotonically with model capacity, and synthetic-trained Qwen3-VL-4B ($23.1\%$) outperforms untrained Qwen3-VL-8B ($18.4\%$) on real experimental figures despite seeing zero real photos during training.

\begin{figure}[t]
\centering
\includegraphics[width=0.90\columnwidth]{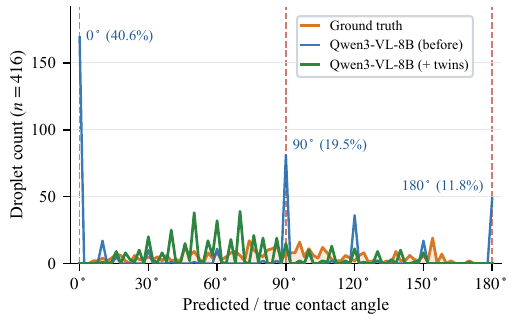}
\vspace{-5pt}
\caption{\textbf{Contact-angle prediction distribution before and after synthetic-twin GRPO training} ($n = 416$ scored droplets). Dashed vertical lines mark the canonical default boundary angles $\{0^\circ, 90^\circ, 180^\circ\}$ onto which untrained Qwen3-VL-8B collapses ($71.9\%$ of predictions vs.\ $0.5\%$ in ground truth; reduced to $3.6\%$ after training).}
\label{fig:supp-s6-angles}
\vspace{-4pt}
\end{figure}

\paragraph{Eliminating collapse onto default contact angles.}
Main Sec.~\ref{sec:exp-prior} (Finding~2) shows that models frequently substitute prior expectations for visual evidence.
On contact-angle items ($416$ scored droplets), this failure mode takes a directly measurable form: when unable to read the droplet profile, the base model falls back onto three canonical physical boundary defaults---$0^\circ$ (complete wetting), $90^\circ$ (neutral wetting), and $180^\circ$ (complete non-wetting).
As shown in \cref{fig:supp-s6-angles,tab:supp-s6-angles}, untrained Qwen3-VL-8B places $71.9\%$ of all droplet predictions on $\{0^\circ, 90^\circ, 180^\circ\}$ ($40.6\%$ at $0^\circ$ alone; a minor $120^\circ$ spike likewise drops from $8.7\%$ to $2.6\%$), whereas only $0.5\%$ ($2/416$) of true angles fall on these values.
After $3$-epoch synthetic-twin training, default-angle predictions fall to $3.6\%$ ($0.0\%$ at $0^\circ$ and $180^\circ$).
Because a $90^\circ$ prediction can occasionally lie within tolerance of a near-neutral droplet, we also measure the \emph{erroneous fallback rate} over the $414$ droplets whose true angle is not in $\{0^\circ, 90^\circ, 180^\circ\}$: predictions landing on a default angle \emph{and} outside tolerance fall from $70.3\%$ ($291/414$) to $2.9\%$ ($12/414$).
Together, these results provide concrete proof-of-concept evidence that forward-simulated twins with exact analytical ground truth can improve real-figure scientific measurement, motivating systematic exploration of reward design and counterfactual training objectives in future work.

\input{tab/supp_s6_angles}

%% file: tab/supp_s6_real.tex
\begin{table}[t]
\centering
\caption{\textbf{Accuracy on the 286 real published figures before and after 3-epoch GRPO fine-tuning on synthetic twins} (\%, direct visual reading without tools).}
\label{tab:supp-s6-real}
\footnotesize
\setlength{\tabcolsep}{7.0pt}
\renewcommand{\arraystretch}{1.06}
\begin{tabular}{@{}lccc@{}}
\toprule
\textbf{Model} & \textbf{Before (\%)} & \textbf{+ Twins (\%)} & \textbf{$\Delta$} \\
\midrule
Qwen3-VL-2B & 7.5 & 13.9 & \textbf{+6.4} \\
Qwen3-VL-4B & 14.0 & 23.1 & \textbf{+9.1} \\
Qwen3-VL-8B & 18.4 & 29.8 & \textbf{+11.3} \\
\bottomrule
\end{tabular}
\vspace{-4pt}
\end{table}

%% file: tab/supp_s6_angles.tex
\begin{table}[t]
\centering
\caption{\textbf{Default-angle predictions and erroneous fallback on contact-angle droplets for Qwen3-VL-8B} ($n = 416$ scored droplets). \emph{Erroneous fallback} counts predictions landing on $\{0^\circ, 90^\circ, 180^\circ\}$ outside the item's scoring tolerance across the $414$ droplets whose true angle is not a default boundary value.}
\label{tab:supp-s6-angles}
\footnotesize
\setlength{\tabcolsep}{5.0pt}
\renewcommand{\arraystretch}{1.04}
\begin{tabular}{@{}lccc@{}}
\toprule
\textbf{Angle / metric} & \textbf{Before} & \textbf{+ Twins} & \textbf{Ground truth} \\
\midrule
$0^\circ$ (complete wetting) & \textbf{40.6\%} & 0.0\% & 0.0\% \\
$90^\circ$ (neutral boundary) & 19.5\% & 3.6\% & 0.5\% \\
$180^\circ$ (non-wetting) & 11.8\% & 0.0\% & 0.0\% \\
\midrule
\textbf{Total in $\{0^\circ, 90^\circ, 180^\circ\}$} & \textbf{71.9\%} & \textbf{3.6\%} & \textbf{0.5\%} \\
\textbf{Erroneous fallback} ($n{=}414$) & \textbf{70.3\%} & \textbf{2.9\%} & --- \\
\bottomrule
\end{tabular}
\vspace{-12pt}
\end{table}